\documentclass[11pt]{article}

\usepackage[preprint]{acl}

\usepackage{times}
\usepackage{latexsym}

\usepackage[T1]{fontenc}
\usepackage{siunitx}
\usepackage{multirow}
\usepackage[utf8]{inputenc}

\usepackage{microtype}

\usepackage{inconsolata}

\usepackage{graphicx}
\usepackage{booktabs}
\usepackage{adjustbox}
\usepackage{amsmath}
\usepackage{xcolor}
\definecolor{darkgreen}{RGB}{0,100,0}

\newcommand{\dataset}[1]{\textsc{AVE-Bench}}

\title{The Quality–Efficiency Frontier in Authorship Verification: \\ When Are LLMs Worth the Cost?}

\author{
Gagan Bhatia\textsuperscript{1}, 
Yamen Ajjour\textsuperscript{1}, 
Lotta Kiefer\textsuperscript{1},
Christoph Leiter\textsuperscript{1}, \\
\textbf{Elena Schmidt},
\textbf{Steffen Eger\textsuperscript{1}}\\
\textsuperscript{1}University of Technology Nuremberg (UTN) \\
\texttt{(gagan.bhatia,yamen.ajjour,steffen.eger)@utn.de}
}

\begin{document}
\maketitle
\begin{abstract}


Authorship verification (AV) plays a central role in trust and safety applications, where high-stakes decisions and large volumes of text demand both accuracy and efficiency. 
Yet AV research has focused primarily on predictive quality, leaving unanswered whether the improvements offered by large language models (LLMs) justify their training and inference costs. 
We address this gap by introducing TrainAVUE and InferAVUE, two measures that relate retained F1 gains to measured time and memory. 
We compare 10 LLMs with 11 non-LLM methods and evaluate 19 training configurations and 17 inference-efficiency techniques on five LLMs across two English and two German benchmarks. 
Fine-tuned LLMs outperform the strongest non-LLM methods by 10--19 F1 points; QLoRA can reduce training memory by 55\% at comparable F1, while token pruning can reduce inference latency by 38\% while retaining 97.8\% of F1. 
However, these gains come at different costs: on long documents, the first improvement over non-LLM methods requires 7.4--9.3$\times$ higher latency for only 0.02--0.03 additional F1. 
Our findings show that LLM-based AV offers more favorable quality--efficiency trade-offs on short texts, while non-LLM methods remain competitive for longer inputs.
\footnote{We will release the code upon acceptance.}
\end{abstract}


\section{Introduction}
\label{sec:introduction}

Rooted in a long tradition of stylometric research in the humanities, authorship verification (AV) asks whether two texts were written by the same author~\citep{stamatatos:2009}.
AV plays a central role in trust and safety applications, where it often has to analyze long documents~\citep{kestemont2020pan} or operate at scale~\citep{narayanan:2012}. 
These applications demand both accuracy and efficiency in terms of training time, inference latency, and memory usage. Errors in high-stakes settings such as forensic investigations can have serious consequences, while long documents, large-scale processing, and limited hardware constrain computational resources. LLM-based methods now define the state of the art in AV and outperform non-LLM methods~\citep{boenninghoff:2019,riverasoto:2021} in quality~\citep{huang-etal-2024-large,kiefer2026gerav,ma2025crossnews}. However, their higher computational cost raises the question of whether these quality gains justify the additional resources required for training and inference.


LLM-efficiency research offers many possible interventions to reduce resources, including parameter-efficient fine-tuning \citep{hu:2022,dettmers:2023}, memory-efficient optimization \citep{zhao:2024}, quantization \citep{frantar2023gptq,xiao2023smoothquant}, and pruning \citep{sun2023wanda,le2025probepruning}. How these techniques trade off efficiency and quality for AV remains unstudied. This paper closes this gap by first asking whether LLM-based methods for AV justify the additional cost in comparison to non-LLM methods. To this end, we conduct an \textit{LLM-vs-non-LLM experiment} that compares zero-shot as well as fine-tuned LLM-based methods equipped with the best efficiency techniques to the most competitive non-LLM baselines. We then conduct an \textit{efficiency-technique experiment} that compares training and inference efficiency techniques for LLM-based methods against not using efficiency techniques, revealing which techniques work best for LLM-based AV. 
To assess these trade-offs, we introduce two measures: \textbf{TrainAVUE} and \textbf{InferAVUE}. TrainAVUE measures the F1 improvement retained by a training efficiency technique relative to full fine-tuning, accounting for training time and memory. InferAVUE measures how much of a fine-tuned model's F1 advantage over the strongest non-LLM method is preserved by an inference efficiency technique, accounting for inference latency and memory.


Our evaluation covers two English and two German AV benchmarks~\citep{kestemont2020pan,ma2025crossnews,kiefer2026gerav,kiefer2026writingstyledriftsbenchmarking}. We compare ten LLMs spanning 0.6B--32B parameters with eleven non-LLM methods and evaluate 19 training configurations and 17 inference-efficiency techniques on five LLMs. We measure training wall-clock time, inference latency, and device memory on fixed hardware, and examine how training and inference efficiency techniques impact F1 scores.



Our contributions are the following:

\textbf{(i)} we \textbf{benchmark} zero-shot and fine-tuned LLMs against
strong non-LLM AV methods across four benchmarks, covering LLMs
ranging from 0.6B to 32B parameters on our \dataset{} benchmarks;
\textbf{(ii)} we \textbf{evaluate} 19 training-efficiency techniques
(including full fine-tuning) and 17 inference-efficiency techniques
using quality, time, and memory rather than nominal
compression alone;
\textbf{(iii)} we \textbf{introduce} TrainAVUE and InferAVUE
to assess the trade-off between retained AV quality and
measured training or inference cost.

Empirically, fine-tuned LLMs outperform the strongest non-LLM methods by 10--19 F1 points across all four benchmarks. Our experiments show that efficiency techniques reduce the associated cost: QLoRA can reduce peak training memory by about 55\% while maintaining comparable F1, and token pruning can reduce inference latency by about 38\% while retaining 97.8\% of F1. However, these gains are not equally worthwhile across settings. On short texts, LLMs provide substantial quality improvements over non-LLM methods at comparatively moderate additional latency, whereas on long inputs, the first improvements require 7.4--9.3$\times$ higher latency for only 0.02--0.03 additional F1. Our results therefore suggest that fine-tuned LLMs are particularly attractive for short-text AV, while non-LLM methods remain competitive for long-input and resource-constrained applications.

\section{Related Work}
\label{sec:related-work}

\paragraph{Authorship verification.}
Authorship verification (AV) determines whether two texts were written by the
same author \citep{stamatatos:2009}. Traditional methods represent writing
style through stylometric features such as character $n$-grams, lexical and syntactic statistics, or compression-based language models \citep{stamatatos:2006,teahan2003ppm}. Such representations can be effective,
but become less reliable when little text is available
\citep{luyckx:2008,narayanan:2012,brocardo:2013}. Neural approaches reduce
dependence on manually specified features by learning document
representations and similarity functions, including AdHominem
\citep{boenninghoff:2019}, Deep Bayes Factor scoring
\citep{boenninghoff2020deepbayes}, and transformer-based representations
\citep{reimers-gurevych-2019-sentence,riverasoto:2021}.
LLMs have subsequently been evaluated directly as authorship models, with task adaptation producing strong AV performance \citep{huang-etal-2024-large,kiefer2026writingstyledriftsbenchmarking,kiefer2026gerav}. 
Recent benchmarks broaden AV to cross-domain and cross-genre settings and to German and distribution-shifted text \citep{kestemont2020pan,ma2025crossnews,kiefer2026gerav,kiefer2026writingstyledriftsbenchmarking}. At the same time, LLM-mediated rewriting can alter stylistic signals \citep{sourati:2026}, adding another challenge for forensic AV. Prior work therefore establishes increasingly capable AV methods, but primarily compares them by predictive quality. We instead establish the first comprehensive analysis of the tradeoff between efficiency and quality of LLM-based and Non-LLM-based AV. 

\noindent\textbf{Efficient LLM training and inference.}
LLM efficiency techniques reduce different components of computational cost.
For training, parameter-efficient approaches avoid updating the complete
model: adapters introduce small trainable modules \citep{houlsby:2019}, while
LoRA represents weight updates with low-rank matrices \citep{hu:2022}.
Subsequent LoRA variants target memory, optimizers, or adapter capacity through
quantized base models, modified low-rank updates, selective parameter updates,
or alternative parameterizations
\citep{dettmers:2023,liu:2024,kalajdzievski2023rslora,meng2024pissa,
zhang2023adalora,kopiczko2024vera,liu2022ia3,pan:2024,khaki:2025}.
Another category of techniques reduces optimizer-state or execution costs through methods such as
GaLore, APOLLO, and fused training kernels
\citep{zhao:2024,zhu:2024,hsu2025ligerkernelefficienttriton}.
Inference techniques likewise target different resources. Quantization reduces
weight or activation precision
\citep{frantar2023gptq,lin2024awq,xiao2023smoothquant,larionov-etal-2024-xcomet}; pruning removes
weights or computation
\citep{sun2023wanda,frantar2023sparsegpt,le2025probepruning}; and other
approaches reduce processed tokens
\citep{chen2024fastv,larionov-eger-2025-promptoptme}, vocabulary size~\cite{zhang2025vocabtailor}, or Key-value-cache memory~\citep{zandieh:2026}. These techniques are 
often evaluated through the quantity they directly modify, such as trainable
parameters, bit width, sparsity, or cache size. However, these quantities do
not necessarily determine end-to-end latency, memory, or retained task
performance. Our work connects two research areas: AV and LLM efficiency by evaluating training
and inference efficiency jointly for AV, measuring actual resource use, and
testing whether inference efficiency depends on how the model was adapted.

\section{\dataset{}}
\label{sec:dataset}


\begin{table}[t]
\centering
\small
\resizebox{\linewidth}{!}{
\begin{tabular}{llrrr}
\toprule
& & \textbf{Size} & \textbf{Median} & \textbf{Longest} \\
\textbf{Benchmark} & \textbf{Lang.} & \textbf{Train / Test} & \textbf{(tokens)} & \textbf{(tokens)} \\
\midrule
PAN2020   & en & 275,565 / 14,311 & 7,799 & 57,577 \\
CrossNews & en &  97,046 / 5,000  &   644 &  1,237 \\
AVShift   & de &  32,380 / 4,068  & 2,720 & 23,483 \\
GerAV     & de &  27,694 / 9,236  &   421 & 20,746 \\
\bottomrule
\end{tabular}}
\caption{
Statistics of the four datasets in \dataset{}. 
}
\label{tab:datasets}
\end{table}

AV results are sensitive to language, domain, genre, and input length. We therefore construct \textsc{AVE-BENCH} from four existing benchmarks: PAN2020 \citep{kestemont2020pan}, CrossNews \citep{ma2025crossnews}, AVShift \citep{kiefer2026writingstyledriftsbenchmarking}, and GerAV \citep{kiefer2026gerav}. 
PAN2020 contains long-form English fanfiction, CrossNews contains English news, AVShift contains German narrative texts, and GerAV contains German Reddit posts.
Together, these datasets allow us to compare efficiency across two languages and substantially different text lengths and domains.
Because longer inputs increase the computational cost of LLM-based AV, we select the longest-input setting available for each benchmark. Specifically, we use the large split of PAN2020, the article--article split of CrossNews, the story split of AVShift, and the profile-based split of GerAV.
Table~\ref{tab:datasets} reports the number of train and test pairs as well as the median and maximum document length in words.
Data allocation, validation splits, and preprocessing are described in Appendix~\ref{app:data}.
The same-author rate ranges from 0.510 to 0.540 across the four datasets, making a macro-F1 of approximately 0.5 a common random reference. Input length varies substantially more.
The median PAN2020 document contains 7,799 words, approximately 18.5 times as many as the median GerAV document with 421 words. PAN2020 and AVShift have the largest median document lengths, at 7,799 and 2,720 words, respectively.
This difference is particularly relevant for our study because the computational cost of LLM training and inference increases with the amount of processed text.

\section{Experimental Setup}
\label{sec:setup}


\subsection{Task and Evaluation Protocol}
\label{sec:task}

\noindent\textbf{Task.}
We formulate AV as a binary \texttt{Yes/No} decision for a pair of texts A and B.
All models receive the same English instruction across datasets.
Holding the instruction fixed isolates differences between models and datasets from differences in prompt formulation.
The complete prompt is given in Appendix~\ref{app:protocol}.



\noindent\textbf{Prediction and quality.}
We compare the model probabilities of \texttt{Yes} and \texttt{No} at the answer position and select the more probable token between them. This makes predictions independent of model-specific output formatting and requires only one forward pass per pair. We report macro-F1 as the primary quality measure \citep{pedregosa2011sklearn}.
Further statistical details are given in Appendix~\ref{app:protocol}.

\subsection{Efficiency metrics}
\label{sec:avue}

We measure efficiency in terms of time and memory. For training, we measure the total wall-clock time required to train a model. For inference, we measure the latency per document pair. For both training and inference, we report GPU memory usage.

\noindent\textbf{Relative inference measures.}
We first report four relative measures to show how an inference efficiency technique changes quality, latency, and memory. Let $f_{\mathrm{ref}}$, $t_{\mathrm{ref}}$, and $m_{\mathrm{ref}}$ denote macro-F1, latency, and peak memory of a fine-tuned model without applying an inference efficiency technique, which we call \textit{standard inference}. Let $f_{\mathrm{base}}$ be the macro-F1 of the best measured non-LLM method on the same benchmark.
For an inference efficiency technique applied on the fine-tuned model with macro-F1 $f$, latency $t$, and memory $m$, we define $Q=f/f_{\mathrm{ref}}$, $F=\max(0,\tfrac{f-f_{\mathrm{base}}}{f_{\mathrm{ref}}-f_{\mathrm{base}}})$, $T=t_{\mathrm{ref}}/t$, and $M=m_{\mathrm{ref}}/m$.
Here, $Q$ is macro-F1 retention, $F$ is the retained macro-F1 advantage over the best non-LLM method, $T$ is speed-up, and $M$ is memory saving. Thus, $Q=1$ means no change in macro-F1, while $F=1$ means the macro-F1 advantage over the non-LLM method is fully retained. Values $T>1$ and $M>1$ mean lower latency and lower memory than standard inference. We report these values separately because an inference efficiency technique can improve one resource without improving the others. We compute $F$ only when $f_{\mathrm{ref}}>f_{\mathrm{base}}$.

\noindent\textbf{InferAVUE.}
InferAVUE measures whether an inference efficiency technique reduces inference cost while preserving the macro-F1 advantage of standard inference over the best measured non-LLM method. For an inference technique $c$, let $F_c$, $T_c$, and $M_c$ denote the corresponding relative measures defined above. We define
\begin{equation}
\mathrm{InferAVUE}_c
=
F_c\sqrt{T_c M_c}.
\label{eq:inferavue}
\end{equation}

The quality term measures how much of the standard-inference model's macro-F1 advantage over the best measured non-LLM method remains after applying the inference efficiency technique. The time and memory terms compare the technique with standard inference of the same model. Applying no inference efficiency technique therefore has InferAVUE $=1$. A value above 1 means that the reduction in latency, memory, or both is large enough to compensate for any loss in the retained macro-F1 advantage.

\noindent\textbf{TrainAVUE.}
TrainAVUE measures whether applying a training efficiency technique gives a better macro-F1--cost trade-off than full fine-tuning. Let $f_0$ be the macro-F1 of the untuned model, $f_r$ the macro-F1 after training with training efficiency technique $r$, and $f_{\mathrm{full}}$ the macro-F1 after full fine-tuning. Let $t_r$ and $\bar{m}_r$ denote wall-clock training time and average device memory per training step, with $t_{\mathrm{full}}$ and $\bar{m}_{\mathrm{full}}$ denoting the corresponding quantities for full fine-tuning.
For Training efficiency measures, we define $F_r=\max(0,\tfrac{f_r-f_0}{f_{\mathrm{full}}-f_0})$, $T_r=t_{\mathrm{full}}/t_r$, and $M_r=\bar{m}_{\mathrm{full}}/\bar{m}_r$. 
We then define
\begin{equation}
\mathrm{TrainAVUE}_r
=
F_r\sqrt{T_r M_r}.
\label{eq:trainavue}
\end{equation}

The quality term measures how much of the macro-F1 gain obtained by full fine-tuning is retained by technique $r$. The time and memory terms compare its training time and memory with full fine-tuning. Not applying a training efficiency technique therefore has a TrainAVUE of $1$. A value above 1 means that the technique saves enough training time, memory, or both to compensate for any smaller macro-F1 gain. We compute TrainAVUE only when full fine-tuning improves over the untuned model.

TrainAVUE and InferAVUE share the same functional form but answer different questions. TrainAVUE compares a training efficiency technique with full fine-tuning, measuring the macro-F1 gain relative to the untuned model. InferAVUE compares an inference efficiency technique with standard inference, measuring the retained macro-F1 advantage over the best measured non-LLM method. Both measures combine retained macro-F1 gain with the geometric mean of time and memory savings, giving equal multiplicative weight to both resource dimensions while keeping the quality term linear. We report the underlying macro-F1, time, memory, and relative measures $Q$, $F$, $T$, and $M$ alongside these metrics so that the source of each efficiency gain remains visible.

\subsection{Models and Reference Methods}
\label{sec:models}

\noindent\textbf{Non-LLM methods.}
We evaluate 11 non-LLM methods, including character- and word-ngram
models \cite{sari-etal-2017-continuous}, stylometric features \cite{przystalski2025stylometryrecognizeshumanllmgenerated}, Prediction by Partial Matching (PPM) \citep{teahan2003ppm}, the feature-difference method of \citet{weerasinghe2020featurediff}, Sentence-BERT variants
\citep{reimers-gurevych-2019-sentence,reimers-gurevych-2020-making},
Siamese MiniLM \citep{wang2020minilm}, and AdHominem
\citep{boenninghoff:2019}. These methods provide task-specific references with
substantially lower computational requirements than the LLMs. As the best
non-LLM method differs by benchmark, InferAVUE uses the best method separately on
each dataset. Appendix~\ref{app:models} gives the full configurations.

\noindent\textbf{LLMs.}
We evaluate ten LLMs, including Qwen3 models at 0.6B, 4B, 8B, and 32B \citep{qwen3}; Llama models at 1B, 3B,
and 8B \citep{grattafiori2024llama3,llama32}; SauerkrautLM-8B
\citep{sauerkrautlm}; and EuroLLM at 9B and 22B
\citep{ramos2026eurollm22btechnicalreport}. SauerkrautLM and EuroLLM are included to test whether stronger German language coverage improves zero-shot performance on AVShift and GerAV. 
The training-efficiency experiments use five models between 0.6B and 8B parameters from the Qwen and Llama families. This subset spans different model scales and architectures while keeping the full training-efficiency sweep computationally feasible. We therefore use the larger model set for the overall quality comparison and the five-model subset for the substantially more expensive efficiency experiments. Exact checkpoints and experimental coverage are listed in Appendix~\ref{app:models}.

\subsection{Efficiency Setups}
\label{sec:efficiency}

\noindent\textbf{Training efficiency.}
We compare 19 training efficiency techniques from four categories that differ substantially in memory use and training time.
\textbf{Parameter-efficient techniques} train a small set of added parameters instead of all weights
\citep{hu2022lora,dettmers2023qlora,liu2024dora}.
\textbf{Optimizer-efficiency techniques} reduce the memory taken by the optimizer states
\citep{zhao:2024,zhu:2024}.
\textbf{Selective layer training} updates only a subset of the layers at a time
\citep{pan:2024}.
\textbf{Compute-oriented techniques} reduce the computation of each training step
\citep{khaki:2025,hsu2025ligerkernelefficienttriton}.
Full fine-tuning serves as the reference.
Training data and epochs are held fixed within each dataset so that cost differences are not caused by different amounts of supervision. 
The 19 configurations and hyperparameters are reported in
Appendix~\ref{app:training}.

\noindent\textbf{Inference efficiency.}
We evaluate 17 inference efficiency techniques from five categories.
\textbf{Quantization} stores the model parameters with fewer bits
\citep{frantar2023gptq,lin2024awq,xiao2023smoothquant}.
\textbf{Pruning} removes neurons that contribute little to the model output
\citep{sun2023wanda,frantar2023sparsegpt,le2025probepruning}.
\textbf{Token reduction} drops input tokens with low attention scores
\citep{chen2024fastv}.
\textbf{Vocabulary trimming} removes tokenizer entries that the target dataset does not use
\citep{zhang2025vocabtailor}.
\textbf{KV-cache methods} reduce the memory needed for the cached keys and values
\citep{zandieh:2026}.
Appendix~\ref{app:inference} gives the complete settings. Exact models, shared training and evaluation settings, per-method hyperparameters, calibration procedures, and non-LLM configurations are reported in Appendix~\ref{app:hyperparameters}.

\section{Results}
\label{sec:results}


We first compare non-LLM methods, zero-shot LLMs, and task-adapted LLMs across all four benchmarks (\S\ref{sec:adaptation-results}).
We then analyze training efficiency (\S\ref{sec:results-training}) and inference efficiency (\S\ref{sec:results-inference}) in detail on PAN2020 and AVShift, the two benchmarks with the largest median document lengths.
Finally, we examine the quality--latency Pareto frontier across all four benchmarks (\S\ref{sec:pareto}).
Throughout, we report predictive quality together with measured time and memory; \textbf{TrainAVUE} and \textbf{InferAVUE} summarize these quantities relative to their corresponding reference methods.

\subsection{Non-LLM baselines, zero-shot LLMs, and adapted LLMs}
\label{sec:adaptation-results}

\begin{table}[t]
\centering
\scriptsize
\setlength{\tabcolsep}{2pt}
\begin{tabular}{lrrrrrrr}
\toprule
\textbf{Method} & \textbf{\begin{tabular}[b]{@{}r@{}}AV\\Shift\end{tabular}} & \textbf{\begin{tabular}[b]{@{}r@{}}Cross\\News\end{tabular}} & \textbf{\begin{tabular}[b]{@{}r@{}}Ger\\AV\end{tabular}} & \textbf{\begin{tabular}[b]{@{}r@{}}PAN\\2020\end{tabular}} & $Q$ & $T$ & $M$ \\
\midrule
SOTA & \textit{.800} & \textit{.880} & \textit{.930} & \textit{.936} & -- & -- & -- \\
\midrule
\multicolumn{8}{l}{\textbf{Non-LLM Methods}} \\
Random & .500 & .515 & .505 & .502 & .66 & \textbf{$>$10$^3$} & \textbf{$>$10$^3$} \\
PPM & .610 & .681 & .633 & .608 & .83 & .54 & 222 \\
Char-cosine & .656 & .750 & .675 & .688 & .90 & 2.11 & 2.72 \\
Char-LR & \textbf{.726} & .647 & .749 & \textbf{.773} & .94 & 2.08 & 1.95 \\
Word-LR & .687 & .611 & .709 & .713 & .89 & 9.82 & 3.04 \\
Stylometry-LR & .662 & .692 & .720 & .766 & .93 & 5.03 & \textbf{$>$10$^3$} \\
Feature-diff & .677 & .689 & .702 & .768 & .93 & 1.96 & 9.07 \\
SBERT-cosine & .567 & .569 & .640 & .578 & .77 & 4.19 & 2.66 \\
SBERT-LR & .587 & .679 & .712 & .584 & .83 & 4.15 & 2.65 \\
Siamese-BERT & .667 & \textbf{.803} & \textbf{.758} & .685 & \textbf{.95} & .94 & .66 \\
AdHominem & .632 & .731 & .694 & .659 & .89 & 10.7 & 2.22 \\

\midrule
\multicolumn{8}{l}{\textbf{Zero-shot LLMs}} \\
EuroLLM-22B-Instruct & .339 & .338 & .391 & .313 & .51 & 1.03 & 1.23 \\
EuroLLM-9B & .360 & .339 & .362 & .318 & .51 & 3.00 & 1.78 \\
SauerkrautLM-8B & .399 & .380 & .549 & .463 & .65 & 3.11 & 2.71 \\
Llama-3.1-8B & .571 & .382 & .636 & .524 & .77 & 2.55 & 1.95 \\
Llama-3.2-1B & .414 & .359 & .337 & .391 & .55 & 8.27 & \textbf{3.52} \\
Llama-3.2-3B & .485 & .333 & .361 & .484 & .60 & 3.92 & 2.42 \\
Qwen3-0.6B & .335 & .375 & .459 & .346 & .55 & \textbf{9.13} & \textbf{3.52} \\
Qwen3-4B & .554 & .391 & .669 & .330 & .69 & 2.91 & 2.40 \\
Qwen3-8B & .495 & .388 & .419 & .324 & .59 & 2.26 & 1.91 \\
Qwen3-32B & \textbf{.702} & \textbf{.621} & \textbf{.815} & \textbf{.593} & \textbf{1.00} & 1.00 & 1.00 \\
\midrule
\multicolumn{8}{l}{\textbf{Closed-source LLM}} \\
GPT-5.6 Sol & \textbf{.886} & \textbf{.823} & \textbf{.879} & \textbf{.977} & \textbf{1.31} & \textbf{.42} & -- \\
\midrule
\multicolumn{8}{l}{\textbf{Trained LLMs}} \\
Qwen3-8B+Liger & .862 & .899 & \textbf{.925} & \textbf{.963} & .99 & .65 & \textbf{1.01} \\
Qwen3-8B+QLoRA & .875 & \textbf{.905} & .922 & .950 & \textbf{1.00} & \textbf{1.63} & .98 \\
Qwen3-8B+DoRA & \textbf{.878} & .894 & .920 & .933 & .99 & \textbf{1.63} & .98 \\
\midrule
\multicolumn{8}{l}{\textbf{Trained + inference-efficient LLMs}} \\
Qwen3-8B+Liger+Depth & .334 & .893 & .336 & \textbf{.965} & .61 & \textbf{1.02} & .79 \\
Qwen3-4B+LoRA+AWQ & .838 & \textbf{.903} & \textbf{.920} & .950 & .99 & 1.00 & \textbf{1.04} \\
Qwen3-8B+LoRA+GPTQ & \textbf{.872} & .902 & .915 & \textbf{.965} & \textbf{1.00} & .85 & .87 \\
\bottomrule
\end{tabular}

\caption{
Macro-F1 across the four authorship-verification benchmarks, with quality retention $Q$, speed-up $T$ and memory saving $M$ (\S\ref{sec:avue}), each the geometric mean of its per-benchmark ratios. On every benchmark a group is measured against its own best system (bold): non-LLM methods against the best non-LLM method, zero-shot LLMs against the best zero-shot LLM, and so on. All Non-LLM Models were trained on the respective datasets. 
Published state of the art on the same splits: PAN2020 \citep{boenninghoff2020deepbayesfactorscoring}, CrossNews \citep{ma2025crossnews}, AVShift \citep{kiefer2026writingstyledriftsbenchmarking}, and GerAV \citep{kiefer2026gerav}. 
}
\label{tab:main-results}
\end{table}

\noindent\textbf{Open-weight zero-shot LLMs do not consistently outperform non-LLM methods.}
Table~\ref{tab:main-results} shows that the best non-LLM methods reach 0.726 F1 on AVShift, 0.803 on CrossNews, 0.758 on GerAV, and 0.773 on PAN2020. The best open-weight zero-shot model, Qwen3-32B, reaches 0.702, 0.621, 0.815, and 0.593 on the same benchmarks respectively. It exceeds the best non-LLM result only on GerAV.
Model size alone does not improve performance on AV. Qwen3-8B performs below Qwen3-4B on all four benchmarks. The evaluated German-focused models also remain below the best non-LLM methods on AVShift and GerAV.

\noindent\textbf{Task finetuning changes the result.}
Table~\ref{tab:main-results} also lists our best trained LLMs along with best trained LLMs with inference efficiency techniques applied. 
After training, the best models reach 0.878 F1 on AVShift, 0.905 on CrossNews, 0.925 on GerAV, and 0.965 on PAN2020. 
These scores exceed the best measured non-LLM result on every benchmark. They also exceed the published SOTA results on AVShift, CrossNews, and PAN2020. GerAV is the only exception, where 0.925 remains below the published 0.930. 
The fine-tuned Qwen3-8B and Qwen3-4B models also exceed GPT-5.6 Sol (Closed model baseline) on CrossNews and GerAV, while GPT-5.6 Sol remains higher on AVShift and PAN2020. 
These results identify task adaptation as the main source of the quality gain for the evaluated open-weight LLMs. Increasing model size does not produce the same consistent improvement.

\begin{figure*}[h]
    \centering
    \includegraphics[width=\textwidth]{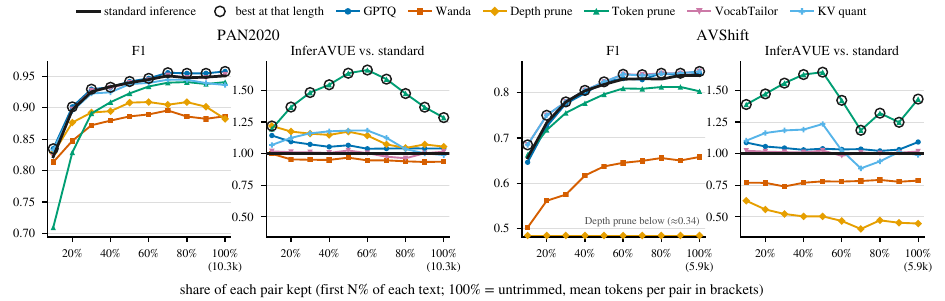}
    \caption{
    Effect of retained input length on macro-F1 and InferAVUE for PAN2020
    and AVShift on Qwen3-4B. Each point retains the first $N\%$ of both texts in the
    pair. A value of 100\% denotes the untrimmed input. 
    }
    \label{fig:length-analysis}
\end{figure*}

\subsection{Training efficiency}
\label{sec:results-training}

\begin{table}[!htp]
\centering
\small
\setlength{\tabcolsep}{2pt}
\resizebox{\linewidth}{!}{
\begin{tabular}{lr@{\hspace{10pt}}rrrr@{\hspace{12pt}}rrrr}
\toprule
& & \multicolumn{4}{c}{\shortstack{\textbf{AVShift}}} & \multicolumn{4}{c}{\shortstack{\textbf{PAN2020}}} \\
\cmidrule(lr){3-6} \cmidrule(lr){7-10}
\textbf{Technique}
& \shortstack{\textbf{Params}\\\textbf{(M)}}
& \shortstack{\textbf{Time}\\\textbf{(h)}}
& \shortstack{\textbf{Mem.}\\\textbf{(GB)}}
& \textbf{F1}
& \shortstack{\textbf{Train}\\\textbf{AVUE}} 
& \shortstack{\textbf{Time}\\\textbf{(h)}}
& \shortstack{\textbf{Mem.}\\\textbf{(GB)}}
& \textbf{F1}
& \shortstack{\textbf{Train}\\\textbf{AVUE}} \\
\midrule
Full FT       & 8190.7 & 1.61 & 35.0 & .85 & 1.00 & 1.74 & 35.1 & .95 & 1.00 \\
\midrule
\multicolumn{10}{l}{\textbf{Parameter-efficient techniques}} \\
LoRA          & 43.7 & 1.81 & 20.7 & .87 & 1.32 & 1.96 & 20.7 & .96 & 1.26 \\
QLoRA         & 43.7 & 2.15 & \textbf{15.8} & \textbf{.88} & \textbf{1.39} & 2.34 & \textbf{15.8} & .95 & 1.29 \\
DoRA          & 45.1 & 3.09 & 22.8 & \textbf{.88} & .97 & 3.36 & 21.8 & .93 & .87 \\
rsLoRA        & 43.7 & 1.79 & 20.7 & .83 & 1.18 & 1.94 & 25.7 & .81 & .96 \\
PiSSA         & 43.7 & 1.79 & 20.7 & .49 & .00 & 1.96 & 20.7 & .65 & .63 \\
AdaLoRA       & 87.3 & 2.37 & 23.8 & .69 & .55 & 2.33 & 22.8 & .64 & .53 \\
TinyLoRA      & 1.0 & 1.52 & 16.4 & .84 & 1.34 & 1.56 & 15.4 & .94 & \textbf{1.41} \\
LoHa          & 87.3 & 2.42 & 21.3 & .74 & .72 & 2.63 & 21.4 & .74 & .95 \\
LoKr          & 1.7 & 2.64 & 20.6 & .84 & 1.00 & 2.87 & 20.6 & .93 & .99 \\
VeRA          & \textbf{.2} & 1.46 & 19.4 & .66 & .67 & 1.56 & 19.4 & .62 & .67 \\
IA$^3$        & .5 & 1.47 & 20.2 & .78 & 1.11 & 1.58 & 20.2 & .87 & 1.22 \\
\midrule
\multicolumn{10}{l}{\textbf{Optimizer-state techniques}} \\
GaLore        & 8190.7 & 1.93 & 40.7 & .66 & .40 & 2.09 & 40.6 & .61 & .38 \\
GaLore-8bit   & 8190.7 & 1.95 & 37.9 & .67 & .44 & 2.09 & 37.4 & .62 & .42 \\
APOLLO        & 8190.7 & 1.63 & 40.6 & .84 & .90 & 1.72 & 40.2 & .94 & .93 \\
APOLLO-Mini   & 8190.7 & 1.64 & 39.5 & .86 & .97 & 1.73 & 39.1 & .89 & .86 \\
\midrule
\multicolumn{10}{l}{\textbf{Selective and compute-efficient techniques}} \\
LISA          & 2016.5 & \textbf{1.43} & 30.6 & .75 & .81 & \textbf{1.49} & 31.7 & .75 & .79 \\
SparseLoRA    & 43.7 & 1.84 & 20.7 & .85 & 1.22 & 1.96 & 20.7 & .90 & 1.14 \\
Liger         & 43.7 & 1.59 & 20.3 & .86 & 1.37 & 1.72 & 19.4 & \textbf{.96} & 1.36 \\
\bottomrule
\end{tabular}}

\caption{
Training efficiency on Qwen3-8B, per benchmark. Trainable parameter count, average
device memory per training step, and wall-clock time measure different components of
training cost.
}
\label{tab:training-efficiency-main}
\end{table}

We report detailed training and inference efficiency on AVShift and PAN2020. These are the two long-input benchmarks in our evaluation. Their median document lengths are 2,720 and 7,799 words, compared with 644 for CrossNews and 421 for GerAV. 
They therefore place the greatest demand on training and inference resources. PAN2020 also shows the largest gain from
task adaptation for Qwen3-8B, increasing from 0.324 to 0.963 F1.
AVShift provides a second long-input setting with a different language and domain, which lets us test whether efficiency results observed on PAN2020 generalize to another long-input benchmark. We retain CrossNews and GerAV in the cross-benchmark quality--efficiency comparisons and Pareto analysis.

\noindent\textbf{Several efficient training techniques reduce memory without reducing F1.}
As seen from Table\ref{tab:training-efficiency-main} on AVShift, full fine-tuning reaches 0.85 F1 and uses 35.0~GB of average device memory. LoRA, QLoRA, and Liger reach 0.87, 0.88, and 0.86 F1 while using 20.7, 15.8, and 20.3~GB. PAN2020 shows the same pattern.
Full fine-tuning reaches 0.95 F1 with 35.1~GB, while LoRA and Liger reach 0.96 with 20.7 and 19.4~GB. QLoRA uses only 15.8~GB on both benchmarks, but its training time increases to 2.15 hours on AVShift and 2.34 hours on PAN2020.

\noindent\textbf{TrainAVUE separates parameter count from measured efficiency.}
QLoRA obtains the highest TrainAVUE on AVShift at 1.39. TinyLoRA obtains the highest score on PAN2020 at 1.41. Liger also remains above the full fine-tuning reference on both datasets, with scores of 1.37 and 1.36. 
LISA achieves the shortest training time on both benchmarks (1.43 and 1.49 hours), but with substantially lower F1 and higher memory usage than LoRA.
In contrast, DoRA reaches the highest AVShift F1 at 0.88 but requires 3.09 hours and obtains a TrainAVUE of 0.97. A small trainable parameter count also does not guarantee a good result. VeRA trains only 0.20M parameters but reaches 0.66 F1 on AVShift and 0.62 on PAN2020. The training results show that parameter count alone is not a sufficient efficiency measure. QLoRA, TinyLoRA, and Liger obtain high TrainAVUE scores because they retain task quality while reducing measured training cost. 
Optimizer-state methods generally do not outperform full fine-tuning, with TrainAVUE below 1 on both benchmarks. Their larger performance deficits on PAN2020 and AVShift compared to CrossNews and GerAV suggest possible sensitivity to long inputs (Appendix~\ref{app:training}).

\begin{figure*}[!htp]
    \centering
    \includegraphics[width=\textwidth]{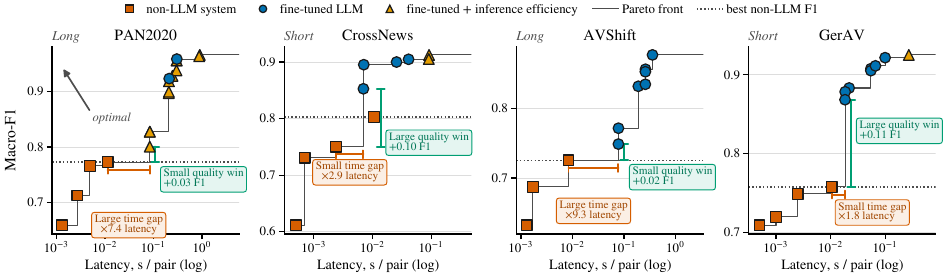}
    \caption{
    Macro-F1 versus inference latency for non-LLM methods, fine-tuned LLMs, and fine-tuned LLMs with inference-efficiency techniques. The dotted line marks the best measured non-LLM F1. The solid line shows the Pareto frontier. A method is on this frontier when no other method has both higher F1 and lower latency.
    }
    \label{fig:pareto_final}
\end{figure*}

\subsection{Inference efficiency and input length}
\label{sec:results-inference}

\begin{table}[t]
\centering
\small
\setlength{\tabcolsep}{2pt}
\resizebox{\linewidth}{!}{
\begin{tabular}{lrrrrr@{\hspace{14pt}}rrrrr}
\toprule
& \multicolumn{5}{c}{\shortstack{\textbf{AVShift}}} & \multicolumn{5}{c}{\shortstack{\textbf{PAN2020}}} \\
\cmidrule(lr){2-6} \cmidrule(lr){7-11}
\textbf{Technique} & \textbf{F1} & $Q$ & $T$ & $M$ & \shortstack{\textbf{Infer}\\\textbf{AVUE}}  & \textbf{F1} & $Q$ & $T$ & $M$ & \shortstack{\textbf{Infer}\\\textbf{AVUE}}  \\
\midrule
Standard inference & .87 & 1.00 & 1.00 & 1.00 & 1.00 & .96 & 1.00 & 1.00 & 1.00 & 1.00 \\
\midrule
\multicolumn{11}{l}{\textbf{Quantization}} \\
 GPTQ & .87 & 1.00 & 1.00 & \textbf{1.11} & \textbf{1.05} & .97 & 1.00 & 1.00 & \textbf{1.08} & 1.06 \\
 AWQ & .86 & .98 & 1.00 & \textbf{1.11} & .95 & .95 & .99 & 1.00 & \textbf{1.08} & .99 \\
 RTN & .87 & .99 & .95 & 1.02 & .95 & .95 & .99 & .80 & 1.03 & .86 \\
 FP8 & .87 & 1.00 & .92 & 1.05 & .96 & .96 & 1.00 & .77 & 1.03 & .87 \\
 SmoothQuant & .87 & 1.00 & .95 & 1.02 & .97 & .96 & 1.00 & .80 & 1.03 & .89 \\
\midrule
\multicolumn{11}{l}{\textbf{Pruning}} \\
 Wanda & .76 & .87 & 1.01 & 1.00 & .24 & .90 & .94 & 1.01 & 1.00 & .69 \\
 SparseGPT & .87 & 1.00 & 1.01 & 1.00 & .99 & .92 & .95 & 1.01 & 1.00 & .77 \\
 Depth pruning & .33 & .38 & 1.23 & 1.07 & .00 & .96 & 1.00 & 1.24 & 1.05 & 1.15 \\
 Width pruning & .76 & .87 & .64 & .96 & .16 & .56 & .59 & .62 & .96 & .00 \\
 Probe Pruning & .34 & .39 & .94 & .98 & .00 & .36 & .38 & .94 & .97 & .00 \\
\midrule
\multicolumn{11}{l}{\textbf{Token reduction}} \\
Token pruning & .84 & .96 & \textbf{1.92} & 1.01 & \textbf{1.05} & .95 & .98 & \textbf{1.90} & .96 & \textbf{1.23} \\
\midrule
\multicolumn{11}{l}{\textbf{Vocabulary}} \\
Vocab trim & .87 & 1.00 & 1.00 & 1.05 & .99 & .96 & 1.00 & 1.00 & .97 & .98 \\
 VocabTailor & .87 & 1.00 & .99 & 1.05 & 1.02 & .96 & 1.00 & .99 & 1.05 & 1.02 \\
\midrule
\multicolumn{11}{l}{\textbf{KV cache}} \\

KV static & .87 & 1.00 & .62 & 1.00 & .79 & .96 & 1.00 & .72 & .93 & .82 \\
KV quantized & .87 & 1.00 & .97 & 1.01 & .99 & .96 & 1.00 & .98 & .95 & .97 \\
KV offloaded & .87 & 1.00 & .89 & .98 & .94 & .96 & 1.00 & .98 & .96 & .97 \\
KV TurboQuant & .82 & .94 & 1.03 & .96 & .62 & .89 & .93 & .78 & .91 & .54 \\
\bottomrule
\end{tabular}}

\caption{
Inference efficiency per benchmark on the Qwen3-8B LoRA fine-tune, the Lora trained
Qwen3-8B checkpoint evaluated under every inference method on both benchmarks.
}
\label{tab:inference-efficiency-main}
\end{table}

We use the same two long-input benchmarks (PAN2020 and AVShift) for the detailed inference analysis. This choice lets us compare all inference techniques under longer input sequences and then vary input length directly in Figure~\ref{fig:length-analysis}.

\noindent\textbf{Different inference techniques reduce different costs.}
Table \ref{tab:inference-efficiency-main} shows that GPTQ retains nearly the exact F1 of standard-inference on AVShift and PAN2020. Its memory-saving ratios ($M$) are 1.11 and 1.08, while its speed ratios ($T$) remain close to 1. 
Token pruning retains 0.96 and 0.98 of F1 ($Q$) and gives $1.92\times$ and $1.90\times$ speed-ups. 
This nearly halves inference latency on both benchmarks, reducing it by approximately 48\% and 47\%, while retaining most of the original F1. GPTQ and token pruning both obtain InferAVUE above 1 on both benchmarks. VocabTailor also exceeds 1 in InferAVUE, but only slightly, with a score of 1.02 on both benchmarks.
Depth pruning reaches a similar F1 of 0.96 on PAN2020, compared with standard inference, and gives a speed-up of at least $1.23\times$. In contrast, on AVShift, the depth pruning technique reduces F1 from 0.87 to 0.33. Wanda and SparseGPT produce much smaller speed changes, with ratios ($T$) of 1.01. These results show that pruning can reduce inference cost, but the quality effect depends strongly on the dataset. 
On the shorter CrossNews and GerAV benchmarks, token pruning achieves smaller speed-ups of 1.63$\times$ and 1.57$\times$, while retaining 99.1\% and 96.8\% of F1 (see Appendix \ref{app:benchmark-efficiency}).

\noindent\textbf{Input length changes both AV quality and inference efficiency.}
To analyze the effect of input length on efficiency and quality, we rerun inference efficiency experiments with Qwen3-4B \footnote{We choose a smaller model in this analysis, as we rerun multiple techniques 10 times on these long-input benchmarks.} while retaining the first 10\%, 20\%, $\ldots$, 100\% of each text.
Figure~\ref{fig:length-analysis} shows that standard-inference F1 increases as more text is retained. F1 on PAN2020 rises from about 0.83 to 0.95, while on AVShift F1 rises from about 0.69 to 0.84. Truncation therefore reduces both computation and useful authorship evidence. Token pruning benefits most from longer inputs: InferAVUE reaches about 1.6 near the middle of both datasets
while F1 remains close to standard inference. This indicates that token pruning becomes more useful when longer inputs are provided.
GPTQ's F1 remains close to standard inference on both benchmarks, but its InferAVUE is highest at short and intermediate lengths and moves toward 1 as more input is retained. VocabTailor's InferAVUE remains close to 1 across most lengths on both datasets. 
Our explanation is that longer inputs increase activation- and cache-related costs, which weight quantization does not directly reduce.
These results show that longer inputs mainly increase the benefit of token pruning, while the gains from GPTQ and vocabulary reduction remain small or decrease relative to standard inference. 
Overall, token pruning provides the largest latency reductions but sacrifices some F1, whereas GPTQ offers smaller efficiency gains with nearly unchanged F1. KV-cache quantization does not improve InferAVUE on either long-input benchmark at full input length.

\subsection{Quality and latency on the Pareto frontier}
\label{sec:pareto}

\noindent\textbf{The Pareto frontier identifies the best measured quality--latency trade-offs.}
Model selection often requires optimizing several objectives rather than a single score, and while TrainAVUE and InferAVUE summarize relative quality–efficiency trade-offs, the Pareto frontier identifies the best measured absolute quality–latency trade-offs without combining them into a single score \citep{Miettinen1998,Emmerich2018,Kang2024}. 
This is also relevant for efficient model selection, where a higher-quality model can require substantially more computation \citep{dehghani2022efficiencymisnomer,betello2025searchfitsallparetooptimal}.
Figure~\ref{fig:pareto_final} compares macro-F1 with inference latency. A method is Pareto-optimal if no other measured method has both higher F1 and lower latency. Moving to the right along the frontier gives higher F1 but also increases inference time. Low latency is important for AV methods that operate in user-facing or continuous settings, such as mobile keystroke biometrics and non-intrusive behavioral verification
\citep{stragapede2023typeformertransformersmobilekeystroke,
condrey2026detectingcognitivesignaturestyping}.

\noindent\textbf{Long-input benchmarks show a large latency gap before LLMs improve on non-LLM methods.} 
On PAN2020, the first LLM configuration above the best non-LLM method requires $7.4\times$ higher latency and adds only 0.03 F1. AVShift shows the same pattern: the first LLM improvement requires $9.3\times$ higher latency and adds 0.02 F1. Higher-F1 LLM points exist on both frontiers, but they require further increases in latency. Thus, the first quality gain from moving to an LLM is expensive on both long-input benchmarks.

\noindent\textbf{Short-input benchmarks show a smaller latency gap and larger quality gains.} 
On CrossNews, the first LLM configuration above the best non-LLM method requires $2.9\times$ higher latency. Moving further along the frontier provides about 0.10 additional F1. On GerAV, the corresponding latency increase is $1.8\times$, while the frontier provides about 0.11 additional F1. The transition from non-LLM methods to LLMs is therefore less costly on these two short-input benchmarks.
Across all four datasets, the pattern follows input length. PAN2020 and AVShift require $7.4$--$9.3\times$ more latency for a small initial F1 gain, whereas CrossNews and GerAV require only $1.8$--$2.9\times$ more latency and provide larger gains further along the frontier. This makes latency a more important model-selection constraint for long-document AV.

\section{Conclusion}

This paper addresses the trade-off between the computational cost of LLM-based AV methods and their quality. To this end, we conducted a comprehensive analysis of inference and training efficiency techniques for LLMs on four AV benchmarks. The analysis demonstrates that fine-tuned LLMs offer more favorable trade-offs on shorter texts, whereas non-LLM methods remain competitive on long documents. For training, no single efficiency technique consistently dominates across benchmarks, making the best choice dependent on the setting. For Inference, token pruning emerges as the most effective on our long-input benchmarks, nearly halving latency while preserving most of the predictive quality. Together, these findings suggest that efficient AV requires selecting both the model and the efficiency technique according to input characteristics, training setting, and computational constraints. Although our analysis focuses on AV, the proposed evaluation measures could also be applied to other tasks, where their usefulness is part of our future work.

\section*{Acknowledgements}
\label{sec:acknowledgements}
We gratefully acknowledge support from the German Federal Ministry of Research, Technology and Space (BMFTR) through the research grant ALiAS (13N17272 and 13N17273) in the security research program, and from the German Research Foundation (DFG) through the Heisenberg Grant EG 375/5-1 and the HistoBias project (“Analyzing Historical and Cross-Cultural Bias through the lens of NLP,” grant EG 375/12-1).

\section*{Limitations}

Our study has several limitations. First, our evaluation covers four authorship verification benchmarks in English and German, which limits the generalizability of our findings to other languages, domains, and writing styles. Second, all efficiency measurements are obtained on NVIDIA H100 GPUs under a fixed execution protocol. The observed latency and memory trade-offs may differ on other hardware, with different inference frameworks, or under alternative batching conditions. Third, computational constraints prevent an exhaustive exploration of model architectures, hyperparameters, and efficiency-technique combinations. We therefore use fixed configurations rather than extensive method-specific optimization. Moreover, our evaluation relies primarily on macro-F1, training time, and GPU memory, without directly measuring energy consumption or carbon emissions. TrainAVUE and InferAVUE also assign equal multiplicative weight to time and memory, whereas their relative importance may vary across deployment scenarios. Finally, potential exposure of benchmark texts during LLM pretraining cannot be ruled out. Such memorization could affect both zero-shot and fine-tuned LLMs, and poor zero-shot performance does not necessarily rule out this possibility. Our experiments also do not systematically assess robustness to adversarial rewriting or LLM-assisted text modification.

\section*{Broader Impact}

Our work contributes to the development of more computationally efficient authorship verification systems by identifying when improvements in predictive quality justify the additional resource requirements of LLMs. By systematically comparing LLM-based and non-LLM methods, we provide evidence that can support more informed model selection, particularly in resource-constrained environments. The proposed TrainAVUE and InferAVUE measures encourage evaluating predictive quality alongside actual computational costs rather than relying solely on model size or nominal compression. Our findings may help reduce unnecessary computation and improve the accessibility of authorship verification technologies. However, greater efficiency can also facilitate the large-scale deployment of authorship analysis, potentially increasing the capacity for automated monitoring and surveillance. The broader societal impact therefore depends not only on computational efficiency and predictive performance but also on the contexts in which these systems are deployed.

\section*{Ethical Considerations}

Authorship verification raises important ethical concerns regarding privacy, surveillance, and the consequences of incorrect predictions. Although such systems can support legitimate applications, including plagiarism detection and forensic investigations, they may also be used to identify anonymous writers or link texts to individuals without their consent. False-positive predictions are particularly concerning in high-stakes settings, where incorrect authorship judgments may lead to unjustified accusations or other adverse consequences. Furthermore, model performance may vary across languages, genres, writing styles, and demographic groups, potentially introducing unequal error rates that are not captured by aggregate macro-F1 scores. Our experiments evaluate predictive quality and computational efficiency on established benchmarks but do not establish the suitability of these methods for consequential real-world decisions. We therefore emphasize that authorship verification predictions should not be treated as definitive evidence of identity and that practical deployment requires appropriate privacy safeguards, fairness assessments, and human oversight. AI Usage was limited to writing of code only. 

\bibliography{custom}

\appendix

\section{\dataset{} Details}
\label{app:data}

\paragraph{Dataset composition.}
Table~\ref{tab:dataset-details} gives the language, domain, and pair
construction for each benchmark.

\begin{table*}[t]
\centering
\small
\resizebox{\linewidth}{!}{
\begin{tabular}{llllp{6.0cm}}
\toprule
\textbf{Dataset} & \textbf{Lang.} & \textbf{Domain}
& \textbf{Pair construction} & \textbf{Evaluation setting} \\
\midrule
PAN2020 \citep{kestemont2020pan}
& en & Fanfiction
& Texts from different fandoms
& Long-form cross-domain authorship verification. \\

CrossNews \citep{ma2025crossnews}
& en & News
& Two published articles
& Formal, professionally edited writing. \\

AVShift \citep{kiefer2026writingstyledriftsbenchmarking}
& de & Narrative
& Two narrative texts
& Distribution shift between training and test data. \\

GerAV \citep{kiefer2026gerav}
& de & Reddit
& Posts drawn from user profiles
& Short informal writing with spelling variation and slang. \\
\bottomrule
\end{tabular}}
\caption{Composition of the datasets in \dataset{}.}
\label{tab:dataset-details}
\end{table*}

\paragraph{Data allocation.}
AVShift and GerAV provide validation splits. PAN2020 and CrossNews do not;
methods requiring validation therefore use held-out training data.
Non-LLM systems are fitted on all training pairs per dataset. LLM
adaptation also uses all training pairs, and vocabulary-reduction methods use 2,000 training examples to construct their retained token sets. Test examples are not used for training, calibration, or method selection. For inference methods requiring calibration, adapted checkpoints use calibration examples from the corresponding dataset's training split. Base checkpoints use training examples.

\section{Prompt and Measurement Details}
\label{app:protocol}

\paragraph{Prompt.}
All LLMs use the same instruction:

\begin{quote}
\small
\ttfamily
Are the following two texts written by the same author?

Text A: \{text\_a\}

Text B: \{text\_b\}

Do not reason or explain and answer with Yes or No only.

Answer:
\end{quote}

\paragraph{Decision rule.}
For prompt $x$, the predicted label is

\begin{equation}
\hat{y}
=
\arg\max_{y\in\{\texttt{Yes},\texttt{No}\}}
p_\theta(y\mid x).
\end{equation}

No free-form response is generated.

\paragraph{Execution.}
Each (model, method, dataset) configuration runs as a separate job on one
NVIDIA H100. 

\paragraph{Statistical resolution.}
Macro-F1 is computed with scikit-learn
\citep{pedregosa2011sklearn}. Under the normal approximation used in our
analysis, the estimated standard error ranges from approximately 0.9 F1
points at 3,000 evaluated pairs to 0.4 points for the full PAN2020 test set.
We therefore interpret small differences in F1 cautiously. Accuracy is also
recorded to distinguish low F1 caused by class collapse from low accuracy.

\section{Model and Reference-System Details}
\label{app:models}

\paragraph{Non-LLM reference systems.}
We evaluate eleven non-LLM systems spanning statistical, stylometric, and neural approaches. Statistical methods include uniform random prediction, order-5 Prediction by Partial Matching (PPM) with logistic regression \citep{teahan2003ppm}, character 3--5-gram TF--IDF with cosine similarity (Char-cosine) or logistic regression (Char-LR), and word 1--2-gram TF--IDF with logistic regression (Word-LR). Stylometry-LR combines punctuation, character, length, lexical, and frequent-token features, while Feature-diff uses character n-gram differences \citep{weerasinghe2020featurediff}. Neural systems comprise multilingual MiniLM embeddings with cosine similarity (SBERT-cosine) or logistic regression (SBERT-LR) \citep{reimers-gurevych-2019-sentence}, a fine-tuned Siamese-BERT, and AdHominem, a hierarchical Siamese BiLSTM \citep{boenninghoff:2019}. The reported inference-time parameter counts are 5 (PPM), 739 (Stylometry-LR), 25,345 (Feature-diff), 100,001 (Char-cosine), 200,001 each (Char-LR and Word-LR), 117.7M each (SBERT-cosine and SBERT-LR), 117.8M (Siamese-BERT), and 1.74M (AdHominem). Exact configurations are specified in Appendix~\ref{app:hyperparameters}.


\section{Training-Efficiency Configurations}
\label{app:training}

We evaluate 18 training-efficiency techniques against full fine-tuning, yielding 19 configurations. The techniques target different sources of training cost. Parameter-efficient methods reduce the number of weights for which gradients and optimizer states must be maintained. Optimizer-efficient methods compress the states required to update model parameters, whereas selective-layer and compute-efficient methods reduce the operations performed during training. These approaches need not improve the same resource: reducing trainable parameters, for example, does not necessarily reduce wall-clock time because the frozen model must still participate in forward and backward computation. We therefore compare the methods using measured training time and memory rather than parameter count alone.

\paragraph{Low-rank adaptation.}
LoRA \citep{hu2022lora} freezes the pretrained weights and represents each trainable weight update as the product of two low-rank matrices. For a weight matrix $W$, the adapted transformation is $W+\Delta W$, where $\Delta W=BA$ and the rank of $BA$ is much smaller than the dimensions of $W$. Only $A$ and $B$ are optimized, reducing the number of trainable parameters and their associated optimizer states. QLoRA \citep{dettmers2023qlora} further reduces memory by storing the frozen pretrained weights in 4-bit NormalFloat (NF4) precision, using double quantization to compress quantization constants and higher-precision computation for matrix operations. The low-rank adapters remain trainable, while the quantized base weights are frozen. Unlike LoRA, QLoRA therefore targets both optimizer-state memory and the storage of pretrained weights, potentially introducing additional quantization and dequantization overhead.

\paragraph{Variants of low-rank adaptation.}
DoRA \citep{liu2024dora} separates a weight matrix into magnitude and direction. It learns the magnitude independently while adapting the direction through low-rank updates, allowing the two components to change differently during fine-tuning. This increases adaptation flexibility but introduces additional trainable parameters and computation compared with LoRA. rsLoRA \citep{kalajdzievski2023rslora} instead modifies the scaling of low-rank updates from the conventional $\alpha/r$ to $\alpha/\sqrt{r}$, aiming to maintain more stable update magnitudes as the adapter rank increases. PiSSA \citep{meng2024pissa} changes adapter initialization rather than the basic low-rank parameterization. It initializes the trainable factors from the principal singular components of the pretrained weight matrices, leaving the remaining components in the frozen base. This concentrates adaptation on directions that explain substantial variation in the original weights. AdaLoRA \citep{zhang2023adalora} treats adapter rank as a limited budget that can be distributed across weight matrices. It estimates the relative importance of rank components during training and reallocates capacity toward more important updates instead of using the same rank throughout the network.

\paragraph{Alternative adapter parameterizations.}
TinyLoRA \citep{morris2026learningreason13parameters} restricts adaptation to very small low-rank updates on selected attention projections. In our configuration, it uses rank 2 and updates only query and value projections, thereby reducing both the adapter size and the number of affected modules. LoHa and LoKr \citep{yeh2024lycoris} modify the factorization of the weight update. LoHa represents an update through the element-wise (Hadamard) product of two low-rank matrix products, increasing the expressive capacity of the update without training the full weight matrix. LoKr instead represents an update using Kronecker-product factors, exploiting the structure of the larger matrix to obtain a compact parameterization. Both methods differ from LoRA in the structure of the learned update rather than in which pretrained weights are frozen.

\paragraph{Shared projections and activation scaling.}
VeRA \citep{kopiczko2024vera} reduces trainable parameters by sharing randomly initialized, frozen low-rank projection matrices across adapted layers. Instead of learning separate projection matrices for each layer, it learns small layer-specific scaling vectors that modulate the shared projections. This reduces the number of optimized parameters, although the corresponding low-rank transformations must still be computed. IA$^3$ \citep{liu2022ia3} takes a different approach: rather than adding a weight update, it learns vectors that multiplicatively rescale selected internal activations. In our experiments, these vectors are applied to key, value, and feed-forward projections. Since only the scaling coefficients are learned, IA$^3$ requires substantially fewer trainable parameters than methods that construct matrix-valued updates.

\paragraph{Gradient projection and optimizer-state reduction.}
GaLore \citep{zhao:2024} reduces optimizer memory while retaining updates to the original weight matrices. It projects full-dimensional gradients into a lower-dimensional subspace, maintains optimizer states in that subspace, and maps the resulting updates back to the original parameter space. The projection subspace is refreshed periodically to avoid restricting optimization permanently to one fixed set of directions. Unlike LoRA, GaLore does not freeze the underlying weight matrices; its memory reduction comes primarily from compressed optimizer states. GaLore-8bit additionally stores optimizer moments in 8-bit precision, combining low-rank gradient projection with optimizer-state quantization. Both methods introduce projection operations whose computational overhead may offset part of the memory savings.

\paragraph{Structured optimizer scaling.}
APOLLO \citep{zhu:2024} also reduces the memory required by adaptive optimization but differs from GaLore in how the projected information is used. Rather than maintaining a full element-wise adaptive learning rate, APOLLO estimates channel-wise gradient scaling factors from a low-rank auxiliary space constructed using random projections. These factors are then applied to the original gradients, reducing the amount of optimizer state that must be stored. APOLLO-Mini further simplifies this mechanism by using a rank-1 auxiliary representation and tensor-wise rather than channel-wise scaling. The resulting optimizer states are smaller, although the coarser scaling may limit adaptation to differences between individual parameters. Our comparison therefore examines whether reduced optimizer-state memory compensates for changes in optimization quality and training time.

\paragraph{Selective layer training.}
LISA \citep{pan:2024} reduces training memory by updating only a subset of transformer layers at each optimization stage. Most decoder layers remain frozen temporarily, while the selected layers receive gradients and optimizer updates. The subset is resampled periodically, allowing different parts of the model to be adapted over training without maintaining optimizer states for all layers simultaneously. In our implementation, four decoder blocks are selected at a time, while the embeddings, final normalization layer, and language-model head remain trainable. LISA differs from adapter methods because it updates the original weights of selected layers rather than introducing low-rank matrices.

\paragraph{Contextual sparsity during training.}
SparseLoRA \citep{khaki:2025} combines low-rank adaptation with selective computation in the feed-forward network. It exploits the observation that not all MLP channels contribute equally for every input. Lightweight predictors estimate channel activity from the current hidden representations, allowing channels predicted to be less relevant to be skipped during computation. The predictors are based on low-rank SVD approximations, while LoRA provides the trainable weight updates. In our configuration, the sparsity schedule limits skipped MLP channels to at most 50\%. Unlike permanent weight pruning, contextual sparsity changes which computation is omitted according to the input. Its practical benefit depends on whether reduced MLP computation exceeds the overhead of estimating channel importance.

\paragraph{Fused training kernels.}
Liger \citep{hsu2025ligerkernelefficienttriton} targets implementation overhead rather than reducing the number of model parameters or tokens. It replaces selected training operations with fused kernels for RMSNorm, rotary positional embeddings (RoPE), SwiGLU, and cross-entropy. Fusion reduces intermediate tensor materialization and the number of separate GPU kernel launches, potentially lowering memory traffic and execution time. We combine these kernels with LoRA adaptation, so the trainable parameterization remains unchanged. This allows us to examine the benefit of more efficient execution separately from changes to adapter capacity.

\paragraph{Full fine-tuning reference.}
Full fine-tuning updates all model parameters and serves as the reference for training efficiency. In contrast to parameter-efficient approaches, it does not restrict updates to selected layers, low-rank subspaces, or scaling vectors. We use paged 8-bit AdamW and gradient checkpointing under the shared training protocol. All methods use fixed configurations across models and benchmarks; their exact ranks, learning rates, target modules, and optimization settings are specified in Appendix~\ref{app:hyperparameters}.


\section{Inference-Efficiency Configurations}
\label{app:inference}

We evaluate 17 inference-efficiency techniques from five categories: quantization, pruning, token reduction, vocabulary reduction, and KV-cache optimization. These methods reduce different components of inference cost. Weight quantization primarily targets parameter storage and memory bandwidth, pruning reduces model parameters or operations, and token pruning decreases sequence-dependent computation. Vocabulary and KV-cache methods instead target memory associated with token representations and intermediate attention states. Since nominal compression does not necessarily translate into lower latency or peak memory, we evaluate each method using measured resources and macro-F1.

\paragraph{Post-training weight quantization.}
GPTQ \citep{frantar2023gptq} compresses pretrained weights using approximate second-order information. It estimates how quantization errors affect layer outputs from calibration activations and compensates for these errors while progressively quantizing weights. This allows weights to be stored at low precision without retraining the model. AWQ \citep{lin2024awq} instead uses activation statistics to identify weight channels that are particularly important for preserving model outputs. It searches for channel-wise scaling factors that reduce quantization error in these channels before applying low-bit quantization. Both techniques use W4A16 precision in our experiments, with 4-bit weights and 16-bit activations. Their primary benefit is reduced weight storage and memory traffic; actual latency improvements depend on the availability and efficiency of quantized execution kernels.

\paragraph{Eight-bit quantization.}
Round-to-nearest quantization (RTN) maps weights to the nearest representable low-precision values without explicitly compensating for quantization errors using second-order information. Our W8A8 configuration uses per-output-channel 8-bit weight quantization and dynamic per-token activation quantization. FP8 represents weights and activations using 8-bit floating-point formats rather than integers, with scaling factors used to accommodate their numerical ranges. SmoothQuant \citep{xiao2023smoothquant} addresses the difficulty of quantizing activation outliers by applying mathematically equivalent scaling transformations that shift quantization difficulty from activations toward weights. We use smoothing strength 0.8 followed by GPTQ at W8A8. These methods reduce numerical precision without changing the model architecture, although quantization, dequantization, and scaling operations can introduce execution overhead.

\paragraph{Unstructured weight pruning.}
Wanda \citep{sun2023wanda} estimates weight importance from both weight magnitude and the magnitude of the corresponding input activations. Weights with low importance scores are removed, aiming to preserve connections that contribute most strongly to layer outputs. SparseGPT \citep{frantar2023sparsegpt} instead uses an approximate second-order reconstruction procedure to identify removable weights and compensate for the resulting error in the remaining weights. Both techniques target 50\% unstructured sparsity in every linear layer. Unlike structured pruning, unstructured pruning retains the original matrix dimensions and requires sparse execution kernels to realize substantial computational savings. Our implementation uses dense kernels for both methods; consequently, sparsity reduces the number of nonzero weights but does not directly reduce the dimensions of executed matrix operations.

\paragraph{Structured depth and width pruning.}
Depth pruning reduces model computation by removing complete transformer blocks. We rank decoder layers using OptiPFair \cite{optipfair2025} importance scores computed from calibration sequences and remove the lowest-scoring 20\%. The remaining layers preserve their original hidden dimensions, but fewer sequential transformations are performed. Width pruning instead reduces the intermediate dimensions of feed-forward layers. We rank MLP/GLU neurons using peak-to-peak weight magnitude and remove the lowest-scoring 20\%, reducing the dimensions of the corresponding weight matrices. Both methods produce smaller dense computations without requiring sparse kernels. However, unlike weight quantization, they remove parts of the learned computation entirely and may therefore cause substantial quality degradation.

\paragraph{Dynamic structured pruning.}
Probe Pruning \citep{le2025probepruning} selects computations dynamically rather than permanently removing a fixed set of weights. It first probes a subset of hidden representations to estimate which attention heads and feed-forward channels are important for the current input batch. The pruning decisions combine information from the probes with previously observed representations, allowing different batches to use different subsets of the model. The remaining channels are then used for the main inference computation. Our configuration preserves the first three decoder layers and prunes 22\% of attention heads and 44\% of MLP channels in subsequent layers, using momentum 0.9. This approach adapts computation to the input but introduces additional probing and selection overhead. Its effectiveness therefore depends on whether the omitted operations compensate for the cost of determining which components to retain.

\paragraph{Token pruning.}
Token pruning reduces the number of sequence positions processed by later transformer layers. Motivated by FastV \citep{chen2024fastv}, we process the complete input through the first eight decoder layers and retain only 50\% of prompt tokens thereafter. Unlike the original FastV procedure, which uses attention information to rank visual tokens, our text-based implementation ranks tokens by the $L_2$ norm of their residual-stream representations because our fused attention implementation does not materialize the required attention matrices. We always retain the first four and final 32 prompt tokens to preserve boundary and instruction-related information. By shortening the sequence processed in deeper layers, token pruning reduces attention and feed-forward computation without changing model weights. However, removing tokens may also discard stylistic evidence relevant to authorship verification, making the retained fraction an explicit quality--efficiency trade-off.

\paragraph{Vocabulary reduction.}
Vocab trim reduces memory associated with token embeddings and the language-model output head by retaining only vocabulary entries observed in a task-specific calibration corpus. We construct the retained vocabulary from 2,000 training prompts, preserving special tokens, chat-template tokens, and the \texttt{Yes}/\texttt{No} answer tokens. The corresponding input and output vocabulary matrices are reduced to the selected entries. VocabTailor \citep{zhang2025vocabtailor} instead exploits the asymmetry between input and output vocabulary requirements. Our configuration retains the complete input embedding in host memory while reducing the output head to the selected vocabulary. This preserves the ability to represent input tokens outside the reduced output vocabulary while lowering the GPU memory required for the output projection. Both methods target vocabulary-dependent memory, although their benefit depends on vocabulary size and the cost of accessing offloaded parameters.

\paragraph{KV-cache allocation.}
The key--value (KV) cache stores attention keys and values from previously processed positions so that they can be reused during subsequent decoding steps. Static caching preallocates cache memory for the maximum expected sequence length, avoiding repeated allocation or resizing during inference. This can reduce allocation overhead but may reserve memory that is not subsequently used. KV offloading instead transfers cached keys and values to host memory, reducing GPU memory requirements at the cost of data movement between CPU and GPU. These approaches change where and how cached states are stored without modifying the attention weights or the model's learned parameters.

\paragraph{KV-cache quantization.}
Quantized KV caching stores historical keys and values at reduced numerical precision rather than the model's original computation precision. Our configuration uses a Quanto 4-bit cache with group size 64 while keeping the most recent 128 tokens unquantized. This reduces the storage required by earlier cached representations but introduces quantization and dequantization operations when they are accessed. TurboQuant \citep{zandieh:2026} uses more specialized low-bit vector quantization to compress cached representations while controlling approximation error in attention computations. Its design uses transformations and quantization procedures intended to preserve information needed for attention-score estimation at low bit widths. Our evaluated configuration also retains the most recent 128 tokens at full precision. Both approaches trade cache-memory reduction against additional computation and possible numerical error.

\paragraph{Calibration and execution protocol.}
Methods requiring calibration use examples from the training split of the corresponding benchmark. One-shot quantization and pruning use 512 training pairs, with each text truncated to 1,024 tokens and the complete task prompt limited to 2,048 tokens. Depth pruning uses 128 calibration sequences of at most 512 tokens. The language-model head remains in 16-bit precision during one-shot quantization and pruning. Test examples are never used to determine quantization parameters, pruning decisions, or retained vocabularies. All methods are evaluated using the same authorship-verification decision rule and hardware protocol described in Appendix~\ref{app:hyperparameters}.


\section{Hyperparameters and Experimental Settings}
\label{app:hyperparameters}

This section specifies the experimental settings needed for reproduction. We use fixed method configurations rather than model- or dataset-specific hyperparameter searches. Unless stated otherwise, implementations use the defaults of PyTorch 2.12, Transformers 5, PEFT, TRL 1.8, and \texttt{llm-compressor}. We fix the random seed to 42 for data sampling, adapter initialization, calibration sampling, and non-LLM methods.

\paragraph{Model checkpoints.}
We use four Qwen3 models (\textit{Qwen/Qwen3-0.6B}, \textit{Qwen/Qwen3-4B}, \textit{Qwen/Qwen3-8B}, and \textit{Qwen/Qwen3-32B}), three Llama models (\textit{meta-llama/Llama-3.2-1B-Instruct}, \textit{meta-llama/Llama-3.2-3B-Instruct}, and \textit{meta-llama/Llama-3.1-8B-Instruct}), SauerkrautLM-8B (\textit{VAGOsolutions/Llama-3-SauerkrautLM-8b-Instruct}), and EuroLLM-9B and EuroLLM-22B (\textit{utter-project/EuroLLM-9B-Instruct-2512} and \textit{utter-project/EuroLLM-22B-Instruct-2512}). All models are loaded from their released Hugging Face checkpoints in bfloat16 unless modified by an efficiency technique.

\paragraph{Evaluation protocol.}
Each model--technique--dataset configuration runs as a separate job on one NVIDIA H100. We apply each model's chat template to the common AV prompt, disable Qwen3 thinking mode, and predict by comparing the log-probabilities of \texttt{Yes} and \texttt{No} at the answer position in a single forward pass. The two texts receive equal portions of the available context after reserving space for the prompt, an eight-token answer budget, and a 64-token chat-template margin. All checkpoints use the full test split. Inference uses left-padded batches of at most 16 pairs, halving the batch size after out-of-memory errors until the run fits. Latency is evaluation wall-clock time divided by the number of evaluated pairs, and inference memory is the peak allocated GPU memory across model loading and evaluation. Attention uses default PyTorch eager implementation. A total of 4500 GPU hours were used for these experiments. 

\paragraph{Fine-tuning protocol.}
The reported training setup uses all training pairs and 500 validation pairs, with one epoch. The effective batch size is eight (batch size two with four gradient-accumulation steps). The maximum sequence length is 8,192 tokens, of which 7,680 are reserved for the combined texts. Supervision is restricted to the \texttt{Yes}/\texttt{No} answer. Unless otherwise specified, we use AdamW with $(\beta_1,\beta_2)=(0.9,0.999)$, $\epsilon=10^{-8}$, weight decay 0.01, linear learning-rate decay without warmup, gradient clipping at 1.0, bfloat16 precision, and gradient checkpointing. Adapted weights are saved as merged bfloat16 checkpoints where applicable.

\paragraph{Low-rank adaptation.}
LoRA uses learning rate $2\times10^{-4}$, rank 16, $\alpha=32$, zero dropout, and seven projections per transformer block: \texttt{q/k/v/o\_proj} and \texttt{gate/up/down\_proj}. QLoRA uses the same adapters on frozen 4-bit NF4 weights with double quantization and bfloat16 computation; the trained weights are merged into bfloat16. DoRA uses weight decomposition with the LoRA settings, while rsLoRA uses scaling $\alpha/\sqrt{r}$. PiSSA initializes LoRA weights through a 16-iteration randomized SVD. AdaLoRA starts at rank 32, targets rank 16 with $\alpha=32$, and reallocates ranks every 20 steps from step 100 to 200. TinyLoRA uses rank 2, $\alpha=4$, and only \texttt{q\_proj} and \texttt{v\_proj}. LoHa and LoKr use rank 16, $\alpha=32$, zero rank and module dropout, and the same seven projections. All these techniques use a learning rate of $2\times10^{-4}$. VeRA instead uses rank-256 shared frozen projections on \texttt{q\_proj} and \texttt{v\_proj}, while IA$^3$ learns scaling vectors on \texttt{k\_proj}, \texttt{v\_proj}, and \texttt{down\_proj}; both use a learning rate of $10^{-3}$.

\paragraph{Optimizer-efficient training.}
GaLore and GaLore-8bit use a learning rate of $2\times10^{-5}$, rank-128 projections on the seven transformer projections, subspace refresh every 200 steps, and scale 0.25; GaLore-8bit additionally uses 8-bit optimizer moments. APOLLO uses the same learning rate, rank 128, projection refresh every 200 steps, channel-wise scaling, and scale 1.0. APOLLO-Mini instead uses rank 1, tensor-wise scaling, and scale 128. We use the non-layerwise GaLore and APOLLO implementations because their layerwise variants perform optimizer steps during backpropagation and are incompatible with the four-step gradient accumulation.

\paragraph{Selective and compute-efficient training.}
LISA uses a learning rate of $10^{-5}$ and updates four decoder blocks at a time, resampling them every 20 steps while keeping the embeddings, final normalization layer, and LM head trainable. SparseLoRA uses a learning rate of $2\times10^{-4}$, rank-8 SVD predictors of MLP activity, and a sparsity schedule that skips at most 50\% of MLP channels. Liger uses a learning rate of $2\times10^{-4}$ with LoRA and fused RMSNorm, RoPE, SwiGLU, and cross-entropy kernels. Full fine-tuning updates all weights using learning rate $10^{-5}$ and paged 8-bit AdamW.

\paragraph{Quantization settings.}
One-shot quantization and pruning use 512 training pairs, truncating each text to 1,024 tokens and the complete prompt to 2,048 tokens. The LM head remains in 16-bit precision. GPTQ uses symmetric 4-bit integer weights with group size 128 and 16-bit activations; AWQ uses the same bit width and group size. RTN applies per-output-channel 8-bit weight quantization and dynamic per-token 8-bit activation quantization with round-to-nearest rounding. FP8 uses per-output-channel floating-point weights and dynamic per-token FP8 activations. SmoothQuant applies smoothing strength 0.8 followed by GPTQ at W8A8.

\paragraph{Pruning settings.}
Wanda and SparseGPT impose 50\% unstructured sparsity on every linear layer. Depth pruning removes the lowest-scoring 20\% of decoder layers, using OptiPFair importance estimated from 128 calibration sequences of at most 512 tokens. Width pruning removes 20\% of MLP/GLU intermediate neurons according to peak-to-peak weight magnitude. Probe Pruning removes 22\% of attention heads and 44\% of MLP channels per layer, preserves the first three layers, and uses momentum 0.9. Token pruning retains the complete sequence through layer eight and subsequently selects 50\% of prompt tokens by residual-stream $L_2$ norm, always keeping the first four and final 32 prompt tokens.

\paragraph{Vocabulary and KV-cache settings.}
Vocab trim retains tokens occurring in 2,000 calibration prompts together with special, template, and answer tokens. VocabTailor uses the same output vocabulary but keeps the full input embedding in host memory. Static KV caching preallocates the full sequence length. Quantized KV caching uses a Quanto 4-bit cache with group size 64 and keeps the most recent 128 tokens unquantized, while KV offloading stores cache pages in host memory. TurboQuant uses low-bit key/value compression, retaining the most recent 128 tokens at full precision.

\paragraph{Non-LLM training and validation.}
Non-LLM methods use all pairs per benchmark, with 2,000 pairs held out for validation when no native validation split exists. Inputs are truncated to 10,000 characters. Threshold-based methods select the threshold maximizing validation macro-F1 over 201 quantiles of validation scores.

\paragraph{Statistical and stylometric baselines.}
Char-cosine uses case-preserving character 3--5-gram TF--IDF within word boundaries, 100,000 features, minimum document frequency of two, sublinear TF, and a validation-tuned cosine-similarity threshold. Char-LR uses the same vectorizer and logistic regression ($C=1$) on absolute feature differences $|a-b|$; Word-LR analogously uses word 1--2-gram TF--IDF. Stylometry-LR combines punctuation, character-class, length, lexical-richness, and 150 frequent-token features with logistic regression. Feature-diff uses character 1--3-gram TF--IDF differences with standardized log-loss SGD and regularization selected through a small randomized search. PPM uses order-5 character models on inputs truncated to 3,000 characters, followed by logistic regression trained on 2,000 pairs.

\paragraph{Neural baselines.}
SBERT-cosine uses \texttt{paraphrase-multilingual-MiniLM-L12-v2} with mean pooling, a 512-token limit, and a tuned cosine-similarity threshold. SBERT-LR uses the same encoder and logistic regression on $[|u-v|,u\odot v]$. Siamese-BERT uses MiniLM with a 256-dimensional tanh projection, trained for one epoch with AdamW (learning rate $2\times10^{-5}$, batch size eight) under a modified contrastive loss, processing at most four 256-token chunks per document. AdHominem is trained for five epochs with batch size 16, initial learning rate $2\times10^{-4}$, epoch-wise decay 0.96, and gradient clipping at 1.0; each document is limited to 50 sentences of 30 words and 15 characters per word.

\section{AVUE Definitions and Cost Analysis}
\label{app:avue}

\paragraph{Why parameter count is excluded.}
We tested whether parameter count, latency, and memory could receive weights
estimated from the experimental data by regressing log-quality on the three
log-cost variables. The regressions explain only 2--12\% of variance across
the four datasets. The bootstrap interval for the memory coefficient includes
zero on all four datasets, and the parameter coefficient is negative on two.
Parameter count and memory are also highly correlated: their log correlation
is 1.00 across the ten uncompressed checkpoints and 0.98 in the CrossNews
sweep. The cost coefficients are therefore not estimated reliably enough to
use as AVUE weights.
We consequently use measured latency and memory with equal exponents in the
geometric mean and report parameter count separately.

\paragraph{AVUE Metrics Validation.}
TrainAVUE and InferAVUE combine normalized time and memory
costs using an equally weighted geometric mean. To assess
whether our conclusions depend on this choice, we
generalize the cost term to
\begin{equation}
C_{\alpha} =
\left(\frac{t}{t_{\mathrm{ref}}}\right)^{\alpha}
\left(\frac{m}{m_{\mathrm{ref}}}\right)^{1-\alpha},
\end{equation}
where $\alpha$ controls the relative importance of time
and memory. We retain the original quality terms and
recompute both metrics for
$\alpha \in \{0, 0.25, 0.5, 0.75, 1\}$ using the
existing experimental measurements. Here, $\alpha=0$
represents memory-only cost, $\alpha=1$ represents
time-only cost, and $\alpha=0.5$ recovers the original
formulation.

\paragraph{Ranking robustness.}
The main findings are largely robust to the choice of
cost weights. For both training and inference efficiency,
rankings under moderate weightings
($0.25 \leq \alpha \leq 0.75$) exhibit Spearman
correlations of at least $0.95$ with the original
equal-weight ranking, with no method changing by more
than four positions. Liger consistently ranks among
the top two training methods, while LoRA and TinyLoRA
remain competitive across all weightings. Conversely,
PiSSA and the GaLore variants consistently occupy
the lowest training ranks. At inference, KV TurboQuant,
width pruning, depth pruning, and probe pruning remain
the four lowest-ranked methods, indicating that their
unfavorable trade-offs are not artifacts of the
equal-weight formulation.

The preferred methods nevertheless change when one
resource dominates. Under memory-only weighting,
QLoRA ranks first for training, reflecting its
substantial memory savings, whereas Liger ranks first
under time-only weighting. For inference, KV-cache
offloading and quantization are most attractive when
memory dominates, while token pruning becomes the
highest-ranked method when inference time receives
greater weight. Token pruning reduces mean inference
time to approximately $63\%$ of standard inference,
but offers comparatively limited memory savings.
In contrast, KV-cache offloading reduces measured
memory consumption to approximately $72\%$ of
standard inference at the expense of additional
execution time.
Overall, the sensitivity analysis shows that the
relative effectiveness of the strongest methods depends
on deployment constraints, but the broader distinction
between consistently effective and ineffective
techniques remains largely unchanged. Thus, the
equal-weight AVUE formulation provides a useful
balanced comparison, while alternative weightings
allow method selection to reflect application-specific
resource priorities.





\section{Training and Inference Methods Interact}
\label{sec:interaction-results}

\begin{figure*}[!ht]
    \centering
    \includegraphics[width=\linewidth]{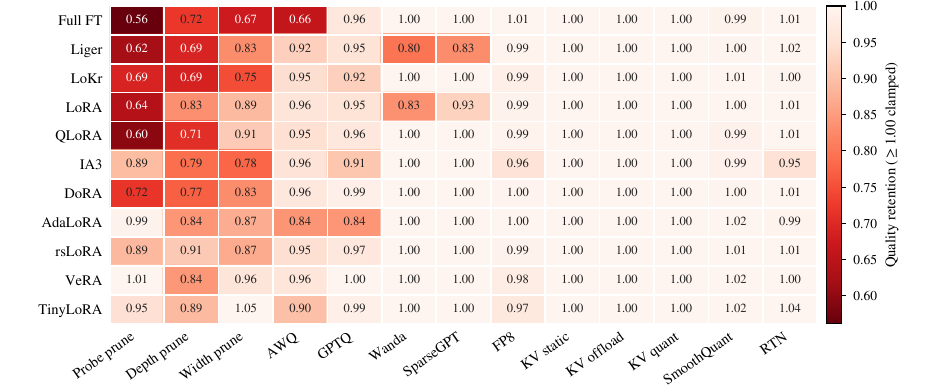}
    \caption{
    Quality retention on PAN2020 for combinations of training and inference
    methods. Each cell reports F1 after applying the inference method divided
    by F1 of the corresponding adapted checkpoint before inference
    optimization. The effect of several inference methods varies substantially
    across training methods.
    }
    \label{fig:interaction}
\end{figure*}

The previous sections evaluate training and inference methods separately.
This assumes that the effect of an inference method is approximately the same
regardless of how the checkpoint was adapted. Figure~\ref{fig:interaction}
shows that this assumption does not hold for several methods.
For AWQ, quality retention on PAN2020 is 0.958 after LoRA but only 0.660
after full fine-tuning, a difference of 29.8 points under the same
quantization procedure. The difference is also large in absolute performance:
the LoRA checkpoints change from F1 0.822 to 0.800, whereas the fully
fine-tuned checkpoints change from 0.803 to 0.503. Thus, AWQ preserves nearly
all of the LoRA result but removes much of the improvement obtained through
full fine-tuning.
Probe Pruning exhibits an even larger interaction. It retains 1.013 after
VeRA but only 0.562 after full fine-tuning, a difference of 45.1 points.
Importantly, this is not simply a difference between strong and weak
checkpoints: the relevant quantity is the change relative to each
checkpoint's own pre-pruning performance. The same pruning procedure can
therefore affect two adapted versions of the same base architecture very
differently.

\paragraph{The interaction is strongest for methods that modify model
structure or depend on model statistics.}
Across the 11 training methods in the PAN2020 sweep, quality retention varies
by at most 0.5 points for the standard KV-cache and vocabulary methods and by
3--9 points for 8-bit quantization. The range increases to 16--30 points for
4-bit quantization and unstructured pruning and to 22--45 points for
structural and dynamic pruning.
One possible explanation is that adaptation changes the weights and
activations used by some inference methods to decide what can be quantized or
removed. AWQ, for example, uses activation information when identifying
important channels, while Probe Pruning makes dynamic decisions from the
current hidden representations. A full fine-tune can alter these quantities
differently from a low-rank update. Our results are consistent with this
explanation, but we do not directly measure representation change and
therefore treat it as a hypothesis rather than a demonstrated mechanism.

\paragraph{The interaction can change which training method should be
selected.}
Before AWQ, full fine-tuning exceeds LoKr on PAN2020, with F1 0.803 versus
0.720. After applying AWQ, their F1 values are 0.503 and 0.657,
respectively. The ordering is therefore reversed by the inference method.
A training method selected solely from its uncompressed F1 can consequently
be inferior once the intended inference optimization is applied.
The result is not specific to the ordering observed on PAN2020. For LoRA and
Liger, which are evaluated with all 17 inference methods on all four
benchmarks, the ranking of inference methods on PAN2020 correlates with
AVShift ($\rho=0.96$), CrossNews ($\rho=0.92$), and GerAV ($\rho=0.81$).
The exact size of the interaction varies across datasets, but the relative
behavior of inference methods is broadly consistent. Training and inference
efficiency should therefore be evaluated as a combination when both are part
of the final system.

\section{Benchmark-Specific Efficiency Failure Modes}
\label{app:benchmark-efficiency}

Tables~\ref{tab:training-efficiency} and
\ref{tab:inference-efficiency} report the same measurements
separately for each benchmark. This breakdown is particularly useful because
\dataset{} varies strongly in document length while containing both English
and German benchmarks: PAN2020 and AVShift have median document lengths of
3,888 and 1,127 words, whereas CrossNews and GerAV have medians of 336 and
202 words, respectively. We refer to the former pair as the longer-document
benchmarks and the latter pair as the shorter-document benchmarks. Because
each group contains one English and one German dataset, a consistent
long--short difference cannot be explained by language alone. Nevertheless,
language, domain, length, and benchmark difficulty are not independently
controlled, so the analysis below is diagnostic rather than causal.

\begin{table*}[t]
\centering
\small
\resizebox{\textwidth}{!}{
\begin{tabular}{lrrrrrrrrrr}
\toprule
\textbf{Method} & \shortstack{\textbf{Params}\\\textbf{(M)}} & \shortstack{\textbf{Mem}\\\textbf{(GB)}} & \multicolumn{2}{c}{\shortstack{\textbf{PAN2020}\\\scriptsize en}} & \multicolumn{2}{c}{\shortstack{\textbf{CrossNews}\\\scriptsize en}} & \multicolumn{2}{c}{\shortstack{\textbf{AVShift}\\\scriptsize de}} & \multicolumn{2}{c}{\shortstack{\textbf{GerAV}\\\scriptsize de}} \\
\cmidrule(lr){4-5}\cmidrule(lr){6-7}\cmidrule(lr){8-9}\cmidrule(lr){10-11}
 &  &  & $T$ (h) & F1 & $T$ (h) & F1 & $T$ (h) & F1 & $T$ (h) & F1 \\
\midrule
Full FT & 8190.7 & 36.8 & 1.74 & 0.946 & 0.66 & 0.886 & 1.61 & 0.848 & 0.77 & 0.901 \\
\midrule
\multicolumn{11}{l}{\textit{Parameter-efficient methods}} \\
LoRA & 43.6 & 22.0 & 1.96 & 0.962 & 0.68 & 0.901 & 1.81 & 0.873 & 1.01 & 0.915 \\
QLoRA & 43.6 & \textbf{15.8} & 2.34 & 0.950 & 0.84 & \textbf{0.905} & 2.15 & 0.875 & 1.16 & 0.922 \\
DoRA & 45.0 & 24.2 & 3.36 & 0.933 & 1.49 & 0.894 & 3.09 & \textbf{0.878} & 1.66 & 0.920 \\
rsLoRA & 43.6 & 22.0 & 1.94 & 0.808 & 0.67 & 0.888 & 1.79 & 0.834 & 0.83 & 0.918 \\
PiSSA & 43.6 & 22.0 & 1.96 & 0.646 & 0.67 & 0.873 & 1.79 & 0.492 & 0.82 & 0.538 \\
AdaLoRA & 87.3 & 23.8 & 2.33 & 0.635 & 0.90 & 0.850 & 2.37 & 0.688 & 1.07 & 0.805 \\
TinyLoRA & 0.96 & 21.3 & 1.56 & 0.940 & 0.52 & 0.880 & 1.52 & 0.838 & 0.64 & 0.896 \\
LoHa & 87.3 & 22.7 & 2.63 & 0.912 & 1.13 & 0.864 & 2.42 & 0.738 & 1.27 & 0.848 \\
LoKr & 1.70 & 21.3 & 2.87 & 0.931 & 1.22 & 0.883 & 2.64 & 0.841 & 1.38 & 0.893 \\
VeRA & \textbf{0.20} & 21.3 & 1.56 & 0.618 & 0.54 & 0.737 & 1.46 & 0.663 & 0.67 & 0.760 \\
IA$^3$ & 0.52 & 21.3 & 1.58 & 0.873 & 0.54 & 0.847 & 1.47 & 0.780 & 0.66 & 0.868 \\
\midrule
\multicolumn{11}{l}{\textit{Optimizer-state methods}} \\
GaLore & 8190.7 & 42.4 & 2.09 & 0.605 & 0.99 & 0.758 & 1.93 & 0.660 & 1.11 & 0.762 \\
GaLore-8bit & 8190.7 & 39.7 & 2.09 & 0.623 & 0.99 & 0.768 & 1.95 & 0.673 & 1.12 & 0.775 \\
APOLLO & 8190.7 & 42.3 & 1.72 & 0.942 & 0.63 & 0.857 & 1.63 & 0.838 & 0.76 & 0.901 \\
APOLLO-Mini & 8190.7 & 41.3 & 1.73 & 0.893 & 0.63 & 0.896 & 1.64 & 0.861 & 1.09 & 0.906 \\
\midrule
\multicolumn{11}{l}{\textit{Selective and compute-efficient methods}} \\
LISA & 2016.4 & 32.6 & \textbf{1.49} & 0.748 & \textbf{0.50} & 0.845 & \textbf{1.43} & 0.745 & \textbf{0.62} & 0.848 \\
SparseLoRA & 43.6 & 22.0 & 1.96 & 0.903 & 0.73 & 0.863 & 1.84 & 0.848 & 0.91 & 0.911 \\
Liger & 43.6 & 20.3 & 1.72 & \textbf{0.963} & 0.59 & 0.899 & 1.59 & 0.862 & 0.76 & \textbf{0.925} \\
\bottomrule
\end{tabular}}

\caption{
Training efficiency on Qwen3-8B, per benchmark (language, median words per document). Params: trainable parameters (M); Mem: peak device memory; $T$: wall-clock training time. Peak memory is given once: it is the PAN2020 value, and AVShift and GerAV match it to within 0.1\,GB; on CrossNews it is 0.8--3.1\,GB lower. Best per column in bold (lowest for Params, Mem and $T$).
}
\label{tab:training-efficiency}
\end{table*}

\paragraph{Long documents amplify both training cost and training
instability.}
Across the 18 training methods with complete measurements on all four
benchmarks, mean training time is 1.94 hours on PAN2020 and AVShift versus
0.86 hours on CrossNews and GerAV, a 2.26$\times$ difference. The increased
cost itself is expected because longer examples require more token
computation. More surprisingly, the effect is not limited to runtime:
several training methods also lose substantially more F1 on the longer
benchmarks.

To separate this effect from differences in benchmark difficulty, we compare
each method with full fine-tuning on the same benchmark. For LoRA, QLoRA,
DoRA, TinyLoRA, LoKr, and Liger, the relative long--short difference is at
most 0.6 F1 points. In contrast, rsLoRA, PiSSA, AdaLoRA, VeRA, GaLore,
GaLore-8bit, and LISA incur an additional 8.5--16.9 F1-point deficit relative
to full fine-tuning on the two longer benchmarks. For example, AdaLoRA is
31.1 points below full fine-tuning on PAN2020 and 16.0 points below it on
AVShift, but only 3.6 and 9.6 points below on CrossNews and GerAV,
respectively. GaLore exhibits a similar pattern, falling 34.1 points behind
full fine-tuning on PAN2020 and 18.8 on AVShift, compared with 12.8 and
13.9 points on the shorter benchmarks.

This pattern is not explained simply by the number of trainable parameters.
TinyLoRA and LoKr update only 0.96M and 1.70M parameters, respectively, yet
their relative performance remains almost unchanged between the long- and
short-document groups. VeRA, AdaLoRA, and the optimizer-state methods are
substantially less stable despite updating similar or larger parameter sets.
For AV, reducing trainable parameters is therefore distinct from preserving
the ability to learn from long document pairs.

\begin{table*}[t]
\centering
\small
\resizebox{\textwidth}{!}{
\begin{tabular}{lrrrrrrrrrrrrrrrr}
\toprule
\textbf{Method} & \multicolumn{4}{c}{\shortstack{\textbf{PAN2020}\\\scriptsize en}} & \multicolumn{4}{c}{\shortstack{\textbf{CrossNews}\\\scriptsize en}} & \multicolumn{4}{c}{\shortstack{\textbf{AVShift}\\\scriptsize de}} & \multicolumn{4}{c}{\shortstack{\textbf{GerAV}\\\scriptsize de}} \\
\cmidrule(lr){2-5}\cmidrule(lr){6-9}\cmidrule(lr){10-13}\cmidrule(lr){14-17}
  & F1 & $Q$ & $T$ & $M$ & F1 & $Q$ & $T$ & $M$ & F1 & $Q$ & $T$ & $M$ & F1 & $Q$ & $T$ & $M$ \\
\midrule
Standard inference & 0.841 & 1.000 & 1.000 & 1.000 & \textbf{0.885} & 1.000 & 1.000 & 1.000 & \textbf{0.811} & 1.000 & 1.000 & 1.000 & \textbf{0.899} & 1.000 & 1.000 & 1.000 \\
\midrule
\multicolumn{17}{l}{\textit{Quantization}} \\
 GPTQ & 0.812 & 0.954 & 1.002 & 1.048 & 0.873 & 0.986 & 0.998 & 1.252 & 0.796 & 0.980 & 1.000 & 1.024 & 0.898 & 0.998 & 1.000 & 1.042 \\
 AWQ & 0.800 & 0.940 & 1.002 & 1.048 & 0.872 & 0.986 & 1.000 & 1.252 & 0.804 & 0.992 & 1.002 & 1.033 & 0.898 & 0.999 & 1.003 & 1.058 \\
 RTN & \textbf{0.848} & 1.012 & 0.807 & 1.042 & 0.884 & 0.999 & 0.582 & 1.082 & 0.811 & 1.000 & 0.855 & 1.002 & 0.897 & 0.997 & 0.740 & 1.064 \\
 FP8 & 0.836 & 0.993 & 0.785 & 1.033 & 0.883 & 0.998 & 0.555 & 1.082 & 0.807 & 0.995 & 0.835 & 1.025 & 0.898 & 0.999 & 0.710 & 1.034 \\
 SmoothQuant & 0.840 & 0.999 & 0.807 & 1.049 & 0.885 & 1.000 & 0.582 & 1.082 & 0.809 & 0.998 & 0.841 & 1.002 & 0.898 & 0.998 & 0.739 & 1.064 \\
\midrule
\multicolumn{17}{l}{\textit{Pruning}} \\

Wanda & 0.689 & 0.815 & 1.010 & 1.000 & 0.752 & 0.848 & 1.013 & 1.000 & 0.702 & 0.863 & 1.004 & 1.000 & 0.870 & 0.967 & 1.003 & 1.000 \\
SparseGPT & 0.737 & 0.877 & 1.009 & 1.000 & 0.844 & 0.953 & 1.011 & 1.000 & 0.742 & 0.908 & 1.004 & 1.000 & 0.884 & 0.983 & 1.003 & 1.000 \\
Depth pruning & 0.648 & 0.761 & 1.248 & 1.051 & 0.653 & 0.735 & 1.234 & 1.182 & 0.446 & 0.550 & 1.218 & 1.030 & 0.634 & 0.705 & 1.227 & 1.034 \\
Width pruning & 0.720 & 0.859 & 0.822 & 0.995 & 0.799 & 0.902 & 0.662 & 1.109 & 0.674 & 0.832 & 0.824 & 0.995 & 0.822 & 0.913 & 0.755 & 0.983 \\
Probe Pruning & 0.511 & 0.628 & 0.943 & 0.993 & 0.507 & 0.573 & 0.847 & 0.970 & 0.462 & 0.571 & 0.940 & 0.987 & 0.558 & 0.623 & 0.913 & 0.997 \\
\midrule
\multicolumn{17}{l}{\textit{Token reduction}} \\
 Token pruning & 0.826 & 0.984 & \textbf{1.766} & 1.057 & 0.867 & 0.980 & \textbf{1.516} & 1.138 & 0.784 & 0.968 & \textbf{1.644} & \textbf{1.061} & 0.882 & 0.980 & \textbf{1.568} & 1.056 \\
\midrule
\multicolumn{17}{l}{\textit{Vocabulary}} \\
 Vocab trim & 0.838 & 0.996 & 0.999 & 1.001 & 0.879 & 0.993 & 0.996 & 1.044 & 0.802 & 0.989 & 1.000 & 1.012 & 0.895 & 0.995 & 0.998 & 1.006 \\
 VocabTailor & 0.842 & 1.001 & 0.993 & 1.013 & 0.885 & 1.000 & 0.976 & 1.077 & 0.811 & 1.000 & 0.996 & 1.010 & 0.899 & 1.000 & 0.988 & 1.008 \\
\midrule
\multicolumn{17}{l}{\textit{KV Cache}} \\
KV static & 0.841 & 1.000 & 0.689 & 0.986 & 0.885 & 1.000 & 0.883 & 1.000 & 0.811 & 1.000 & 0.572 & 1.013 & 0.899 & 1.000 & 0.619 & 1.006 \\
 KV quantized & 0.841 & 1.000 & 0.974 & 1.044 & 0.885 & 1.000 & 0.935 & 1.205 & 0.811 & 1.000 & 0.895 & 1.044 & 0.899 & 1.000 & 0.910 & 1.080 \\
 KV offloaded & 0.841 & 1.000 & 0.954 & \textbf{1.107} & 0.885 & 1.000 & 0.892 & \textbf{1.319} & 0.811 & 1.000 & 0.848 & 1.034 & 0.899 & 1.000 & 0.818 & \textbf{1.147} \\
 KV TurboQuant & 0.766 & 0.912 & 0.721 & 0.907 & 0.768 & 0.864 & 0.557 & 0.721 & 0.710 & 0.873 & 0.898 & 1.001 & 0.807 & 0.894 & 0.706 & 0.928 \\
\bottomrule
\end{tabular}}

\caption{
Inference efficiency on task-adapted checkpoints, per benchmark (language, median words per document), averaged over runs. The checkpoints are the LoRA and Liger fine-tunes of all five models (10 per benchmark), the tuning methods run through the full inference suite on every benchmark, so each column group compares the same checkpoints. Standard inference is the unmodified checkpoint and defines $Q=S=M=1$; its F1 is the mean over those checkpoints. $Q$ denotes F1 retention, $T$ speed-up, and $M$ memory saving; values above 1 for $T$ and $M$ indicate lower latency and lower peak device memory. Best F1, $T$ and $M$ per benchmark in bold.
}
\label{tab:inference-efficiency}
\end{table*}

\paragraph{Longer inputs also expose compression-induced quality loss.}
A similar trend of more reduction can be observed in inference efficiency in time reduction. All efficiency techniques except KV cache and Pruning achieve more time reduction on the benchmarks with the longer texts (PAN2020 and AVShift) compared to (CrossNews and GerAV). The best inference efficiency technique, token reduction, systematically achieve higher speed reduction on the benchmarks with longer texts, 1.766 and 1.644 vs 1.516 and 1.568. Memory reduction of inference efficiency techniques is, however, dataset-specific. Among the four benchmarks, most efficiency techniques achieve the most notable memory reduction on CrossNews, reaching a relative gain of 0.319 for KV offloaded. 
Across the four benchmarks, GPTQ and AWQ retain 0.94 to 0.999 of F1, while reducing memory between 0.024 and 0.252. The rest quantization techniques (RTN, FP8, and SmoothQuant) achieve systematically less space and time reduction. The difference is larger for 50\% unstructured pruning: Wanda and SparseGPT retain 0.866 on the longer benchmarks but 0.938 on the shorter ones. Depth and width pruning
show the same tendency, retaining 0.9107 versus 0.814 on average. 

The most stable efficiency techniques in terms of variation across datasets are Vocab trim and Vocab tailor, though reduction in memory is best at CrossNews. 
Probe Pruning is an important exception. Its retention is approximately
0.60 in both groups, indicating a general failure rather than one induced
primarily by document length. 
Thus, poor aggregate pruning results arise
from at least two different failure modes: some methods degrade increasingly
on longer inputs, whereas others are poorly matched to AV across all four
benchmarks.

\paragraph{Methods that preserve the adapted weights are substantially more
stable.}
Token, vocabulary, and conventional KV-cache interventions show almost no
long--short quality gap. Token pruning retains 0.968--0.984 of baseline F1,
Vocab trim retains 0.989--0.996, VocabTailor preserves essentially all F1,
and the static, quantized, and offloaded KV-cache variants leave F1 unchanged
on every benchmark. In contrast to weight quantization and pruning, these
methods reduce computation or memory around the adapted model rather than
substantially perturbing its learned weights.

The resource benefit also depends on document length. Token pruning produces
a mean 1.766$\times$ speed-up on PAN2020 and AVShift, compared with
1.516$\times$ and 1.568 $\times$ on CrossNews and GerAV. This is consistent with token reduction
removing more downstream computation when the input is long. Weight
quantization shows the opposite pattern for peak memory: GPTQ and AWQ provide
about 1.04$\times$ memory saving on the longer benchmarks but
1.15$\times$ on the shorter ones. One plausible explanation is that model
weights constitute a larger fraction of peak memory for short inputs, whereas
activation- and sequence-dependent memory become more important as inputs
grow. We do not separately profile these memory components, so we treat this
as an explanation consistent with the measurements rather than a directly
measured mechanism. Eight-bit quantization provides another example of sequence-dependent
overhead. RTN, FP8, and SmoothQuant are slower than standard inference on
every benchmark, but their mean speed ratio is 0.822 on the longer benchmarks
versus 0.651 on the shorter ones. 

\paragraph{Other failures beyond length}
The benchmark breakdown also reveals method-specific differences between the
English and German datasets. PiSSA is the clearest training example. Relative
to full fine-tuning, its mean deficit is 15.7 F1 points on the two English
benchmarks but 36.0 points on the two German benchmarks. 
This pattern appears
in both length regimes: PiSSA reaches 0.646 on English PAN2020 versus 0.492
on German AVShift, and 0.873 on English CrossNews versus 0.538 on German
GerAV.

At inference time, depth pruning shows a similar language-linked pattern.
Its mean quality retention is 0.761 on PAN2020 and CrossNews but between 0.550
and 0.705 on AVShift and GerAV. Importantly, neither pattern constitutes evidence of a
general German-language penalty: the strongest methods remain
competitive on both languages, and several other efficiency methods do not
show the same ordering. Instead, these cases indicate that particular
efficiency interventions can interact with benchmark language or domain.
Since the four datasets differ in more than language, isolating the mechanism
would require a controlled multilingual dataset and is beyond the scope of
the present experiments.

\paragraph{Implication for efficient AV.}
Taken together, the per-benchmark results show that efficiency is not an
intrinsic property of a compression method. It depends on the workload to
which the method is applied. Long-document AV simultaneously increases
training cost and makes several weight- and optimization-level interventions
less reliable, while making token reduction more valuable. Similarly,
language-linked failures occur for individual techniques rather than across
the model class as a whole. This helps explain why methods that appear
competitive in aggregate can fail sharply on individual benchmarks and why
the strongest configurations in our experiments tend to combine robust
adaptation methods with inference interventions that leave the adapted
weights largely intact.

\section{Other model Results}

Tables \ref{tab:training-efficiency-qwen38b} - \ref{tab:training-efficiency-llama321b} present the training efficiency technique results for other models. Tables \ref{tab:inference-efficiency-qwen38b} - \ref{tab:inference-efficiency-sauerkrautlm8b-zeroshot} present the inference efficiency technique results for other models 

\begin{table*}[t]
\centering
\small
\resizebox{\textwidth}{!}{
\begin{tabular}{lrrrrrrrrrrrrrrrrrrrrr}
\toprule
 &  & \multicolumn{5}{c}{\textbf{AVShift}} & \multicolumn{5}{c}{\textbf{CrossNews}} & \multicolumn{5}{c}{\textbf{GerAV}} & \multicolumn{5}{c}{\textbf{PAN2020}} \\
\cmidrule(lr){3-7} \cmidrule(lr){8-12} \cmidrule(lr){13-17} \cmidrule(lr){18-22}
\textbf{Method} & \shortstack{\textbf{Params}\\\textbf{(M)}} & \textbf{F1} & $Q$ & $T$ & $M$ & \textbf{TrainAVUE} & \textbf{F1} & $Q$ & $T$ & $M$ & \textbf{TrainAVUE} & \textbf{F1} & $Q$ & $T$ & $M$ & \textbf{TrainAVUE} & \textbf{F1} & $Q$ & $T$ & $M$ & \textbf{TrainAVUE} \\
\midrule
Full FT & 8190.7 & 0.848 & 1.000 & 1.000 & 1.000 & 1.000 & 0.886 & 1.000 & 1.000 & 1.000 & 1.000 & 0.901 & 1.000 & 1.000 & 1.000 & 1.000 & 0.946 & 1.000 & 1.000 & 1.000 & 1.000 \\
\midrule
\multicolumn{22}{l}{\textit{Parameter-efficient methods}} \\
LoRA & 43.6 & 0.873 & 1.030 & 0.890 & 1.674 & 1.257 & 0.901 & 1.017 & 0.977 & 1.699 & 1.311 & 0.915 & 1.016 & 0.765 & 1.675 & 1.150 & 0.962 & 1.017 & 0.888 & 1.674 & 1.240 \\
QLoRA & 43.6 & 0.875 & 1.032 & 0.747 & \textbf{2.330} & 1.361 & 0.905 & 1.021 & 0.783 & \textbf{2.740} & \textbf{1.496} & 0.922 & 1.023 & 0.666 & \textbf{2.334} & 1.276 & 0.950 & 1.005 & 0.743 & \textbf{2.332} & 1.322 \\
DoRA & 45.0 & 0.878 & 1.035 & 0.520 & 1.521 & 0.920 & 0.894 & 1.009 & 0.445 & 1.698 & 0.877 & 0.920 & 1.022 & 0.466 & 1.522 & 0.860 & 0.933 & 0.986 & 0.517 & 1.520 & 0.874 \\
rsLoRA & 43.6 & 0.834 & 0.983 & 0.897 & 1.674 & 1.205 & 0.888 & 1.003 & 0.984 & 1.699 & 1.296 & 0.918 & 1.019 & 0.929 & 1.675 & 1.271 & 0.808 & 0.854 & 0.894 & 1.674 & 1.044 \\
PiSSA & 43.6 & 0.492 & 0.580 & 0.901 & 1.674 & 0.713 & 0.873 & 0.986 & 0.988 & 1.699 & 1.277 & 0.538 & 0.598 & 0.940 & 1.675 & 0.750 & 0.646 & 0.683 & 0.885 & 1.674 & 0.831 \\
AdaLoRA & 87.3 & 0.688 & 0.812 & 0.679 & 1.546 & 0.831 & 0.850 & 0.960 & 0.735 & 1.562 & 1.028 & 0.805 & 0.894 & 0.722 & 1.545 & 0.944 & 0.635 & 0.672 & 0.747 & 1.545 & 0.722 \\
TinyLoRA & 0.96 & 0.838 & 0.989 & 1.058 & 1.730 & 1.338 & 0.880 & 0.993 & 1.284 & 1.759 & 1.492 & 0.896 & 0.995 & 1.216 & 1.731 & \textbf{1.443} & 0.940 & 0.994 & 1.114 & 1.730 & \textbf{1.380} \\
LoHa & 87.3 & 0.738 & 0.870 & 0.664 & 1.620 & 0.903 & 0.864 & 0.975 & 0.585 & 1.642 & 0.955 & 0.848 & 0.942 & 0.609 & 1.621 & 0.935 & -- & -- & -- & -- & -- \\
LoKr & 1.70 & 0.841 & 0.992 & 0.608 & 1.729 & 1.017 & 0.883 & 0.997 & 0.544 & 1.758 & 0.975 & 0.893 & 0.992 & 0.561 & 1.730 & 0.977 & 0.931 & 0.984 & 0.606 & 1.729 & 1.007 \\
VeRA & \textbf{0.20} & 0.663 & 0.782 & 1.099 & 1.731 & 1.078 & 0.737 & 0.832 & 1.235 & 1.759 & 1.226 & 0.760 & 0.844 & 1.147 & 1.732 & 1.190 & 0.618 & 0.654 & 1.112 & 1.730 & 0.907 \\
IA$^3$ & 0.52 & 0.780 & 0.920 & 1.096 & 1.731 & 1.267 & 0.847 & 0.957 & 1.224 & 1.759 & 1.404 & 0.868 & 0.964 & 1.172 & 1.732 & 1.373 & 0.873 & 0.923 & 1.099 & 1.730 & 1.272 \\
\midrule
\multicolumn{22}{l}{\textit{Optimizer-state methods}} \\
GaLore & 8190.7 & 0.660 & 0.778 & 0.832 & 0.868 & 0.661 & 0.758 & 0.856 & 0.668 & 0.867 & 0.651 & 0.762 & 0.846 & 0.700 & 0.870 & 0.660 & 0.605 & 0.639 & 0.832 & 0.870 & 0.544 \\
GaLore-8bit & 8190.7 & 0.673 & 0.793 & 0.826 & 0.929 & 0.695 & 0.768 & 0.866 & 0.669 & 0.927 & 0.682 & 0.775 & 0.861 & 0.694 & 0.929 & 0.691 & 0.623 & 0.658 & 0.833 & 0.929 & 0.579 \\
APOLLO & 8190.7 & 0.838 & 0.988 & 0.990 & 0.868 & 0.916 & 0.857 & 0.968 & 1.048 & 0.867 & 0.922 & 0.901 & 1.000 & 1.019 & 0.870 & 0.942 & 0.942 & 0.996 & 1.011 & 0.870 & 0.934 \\
APOLLO-Mini & 8190.7 & 0.861 & 1.015 & 0.980 & 0.893 & 0.950 & 0.896 & 1.012 & 1.053 & 0.890 & 0.980 & 0.906 & 1.006 & 0.710 & 0.893 & 0.801 & 0.893 & 0.944 & 1.003 & 0.893 & 0.893 \\
\midrule
\multicolumn{22}{l}{\textit{Selective and compute-efficient methods}} \\
LISA & 2016.4 & 0.745 & 0.878 & \textbf{1.129} & 1.130 & 0.992 & 0.845 & 0.954 & \textbf{1.310} & 1.133 & 1.162 & 0.848 & 0.941 & \textbf{1.254} & 1.130 & 1.121 & 0.748 & 0.790 & \textbf{1.164} & 1.130 & 0.906 \\
SparseLoRA & 43.6 & 0.848 & 1.000 & 0.874 & 1.673 & 1.210 & 0.863 & 0.974 & 0.909 & 1.698 & 1.210 & 0.911 & 1.012 & 0.855 & 1.674 & 1.211 & 0.903 & 0.955 & 0.885 & 1.673 & 1.162 \\
Liger & 43.6 & 0.862 & 1.017 & 1.011 & 1.814 & \textbf{1.377} & 0.899 & 1.015 & 1.119 & 1.918 & 1.487 & 0.925 & 1.027 & 1.018 & 1.816 & 1.397 & 0.963 & 1.018 & 1.013 & 1.814 & \textbf{1.380} \\
\bottomrule
\end{tabular}}

\caption{
Training efficiency per benchmark on Qwen3-8B, under every training method on all four benchmarks. The full fine-tune (Full FT) is the reference and defines
$Q=S=M=\text{TrainAVUE}=1$ on each benchmark; every other method is measured
against it. $Q$ denotes F1 relative to Full FT, $T$ training speed-up (Full FT's
wall-clock time over the method's), and $M$ memory saving (Full FT's avg device
memory over the method's). Params: trainable
parameters (M). Where F1, $Q$, $T$, $M$ and TrainAVUE are all --, the checkpoint was not evaluated on that benchmark.
Best $T$, $M$ and TrainAVUE per benchmark, and lowest Params, in bold.
}
\label{tab:training-efficiency-qwen38b}
\end{table*}

\begin{table*}[t]
\centering
\small
\resizebox{\textwidth}{!}{
\begin{tabular}{lrrrrrrrrrrrrrrrrrrrrr}
\toprule
 &  & \multicolumn{5}{c}{\textbf{AVShift}} & \multicolumn{5}{c}{\textbf{CrossNews}} & \multicolumn{5}{c}{\textbf{GerAV}} & \multicolumn{5}{c}{\textbf{PAN2020}} \\
\cmidrule(lr){3-7} \cmidrule(lr){8-12} \cmidrule(lr){13-17} \cmidrule(lr){18-22}
\textbf{Method} & \shortstack{\textbf{Params}\\\textbf{(M)}} & \textbf{F1} & $Q$ & $T$ & $M$ & \textbf{TrainAVUE} & \textbf{F1} & $Q$ & $T$ & $M$ & \textbf{TrainAVUE} & \textbf{F1} & $Q$ & $T$ & $M$ & \textbf{TrainAVUE} & \textbf{F1} & $Q$ & $T$ & $M$ & \textbf{TrainAVUE} \\
\midrule
Full FT & 4022.5 & 0.823 & 1.000 & 1.000 & 1.000 & 1.000 & 0.892 & 1.000 & 1.000 & 1.000 & 1.000 & 0.893 & 1.000 & 1.000 & 1.000 & 1.000 & 0.925 & 1.000 & 1.000 & 1.000 & 1.000 \\
\midrule
\multicolumn{22}{l}{\textit{Parameter-efficient methods}} \\
LoRA & 33.0 & 0.861 & 1.046 & 0.841 & 1.599 & 1.213 & 0.900 & 1.009 & 0.902 & 1.626 & 1.221 & 0.918 & 1.029 & 1.764 & 1.604 & 1.731 & 0.951 & 1.028 & 0.862 & 1.598 & 1.206 \\
QLoRA & 33.0 & 0.853 & 1.037 & 0.712 & \textbf{2.177} & 1.291 & 0.900 & 1.009 & 0.709 & \textbf{2.697} & 1.395 & 0.911 & 1.021 & 1.433 & \textbf{2.185} & 1.806 & 0.932 & 1.007 & 0.704 & \textbf{2.175} & 1.246 \\
DoRA & 34.1 & 0.857 & 1.042 & 0.513 & 1.331 & 0.861 & 0.886 & 0.994 & 0.429 & 1.623 & 0.830 & 0.910 & 1.020 & 0.965 & 1.335 & 1.158 & 0.958 & 1.035 & 0.503 & 1.329 & 0.847 \\
rsLoRA & 33.0 & 0.831 & 1.010 & 0.868 & 1.599 & 1.189 & 0.882 & 0.989 & 0.909 & 1.626 & 1.202 & 0.906 & 1.015 & 1.769 & 1.604 & 1.709 & 0.866 & 0.936 & 0.862 & 1.598 & 1.098 \\
PiSSA & 33.0 & 0.494 & 0.600 & 0.869 & 1.599 & 0.707 & 0.639 & 0.716 & 0.906 & 1.626 & 0.869 & 0.523 & 0.586 & 1.770 & 1.604 & 0.988 & 0.355 & 0.384 & 0.864 & 1.598 & 0.451 \\
AdaLoRA & 66.1 & 0.677 & 0.823 & 0.704 & 1.430 & 0.826 & 0.830 & 0.931 & 0.586 & 1.444 & 0.856 & 0.821 & 0.920 & 1.310 & 1.431 & 1.260 & 0.582 & 0.628 & 0.699 & 1.430 & 0.628 \\
TinyLoRA & 0.74 & 0.835 & 1.015 & 0.929 & 1.675 & 1.267 & 0.886 & 0.993 & \textbf{1.204} & 1.707 & \textbf{1.424} & 0.883 & 0.989 & 2.283 & 1.681 & \textbf{1.938} & 0.906 & 0.979 & 1.105 & 1.674 & 1.332 \\
LoHa & 66.1 & 0.732 & 0.890 & 0.724 & 1.528 & 0.936 & 0.851 & 0.954 & 0.621 & 1.550 & 0.936 & 0.849 & 0.951 & 1.351 & 1.532 & 1.368 & -- & -- & -- & -- & -- \\
LoKr & 1.19 & 0.788 & 0.958 & 0.667 & 1.675 & 1.012 & 0.879 & 0.985 & 0.573 & 1.706 & 0.974 & 0.878 & 0.984 & 1.277 & 1.680 & 1.440 & 0.912 & 0.986 & 0.651 & 1.673 & 1.029 \\
VeRA & \textbf{0.20} & 0.636 & 0.773 & \textbf{1.043} & 1.676 & 1.023 & 0.728 & 0.816 & 1.014 & 1.708 & 1.074 & 0.782 & 0.876 & 2.204 & 1.681 & 1.687 & 0.563 & 0.608 & 1.045 & 1.674 & 0.804 \\
IA$^3$ & 0.42 & 0.748 & 0.909 & 0.946 & 1.629 & 1.129 & 0.839 & 0.940 & 1.131 & 1.708 & 1.307 & 0.855 & 0.957 & 1.942 & 1.635 & 1.706 & 0.764 & 0.826 & 1.054 & 1.628 & 1.082 \\
\midrule
\multicolumn{22}{l}{\textit{Optimizer-state methods}} \\
GaLore & 4022.5 & 0.620 & 0.753 & 0.758 & 0.895 & 0.620 & 0.689 & 0.772 & 0.832 & 0.892 & 0.665 & 0.726 & 0.814 & 1.454 & 0.896 & 0.929 & 0.513 & 0.555 & 0.864 & 0.896 & 0.488 \\
GaLore-8bit & 4022.5 & 0.642 & 0.780 & 0.901 & 0.942 & 0.719 & 0.713 & 0.799 & 0.809 & 0.940 & 0.697 & 0.754 & 0.845 & 1.723 & 0.943 & 1.077 & 0.510 & 0.552 & 0.926 & 0.942 & 0.515 \\
APOLLO & 4022.5 & 0.811 & 0.986 & 1.004 & 0.895 & 0.935 & 0.880 & 0.987 & 1.033 & 0.892 & 0.947 & 0.873 & 0.978 & 2.080 & 0.896 & 1.336 & 0.766 & 0.828 & 1.014 & 0.896 & 0.789 \\
APOLLO-Mini & 4022.5 & 0.830 & 1.009 & 0.997 & 0.934 & 0.973 & 0.885 & 0.992 & 1.021 & 0.932 & 0.968 & 0.899 & 1.007 & 2.117 & 0.934 & 1.415 & 0.908 & 0.981 & 1.026 & 0.934 & 0.960 \\
\midrule
\multicolumn{22}{l}{\textit{Selective and compute-efficient methods}} \\
LISA & 792.7 & 0.730 & 0.888 & 0.702 & 1.202 & 0.816 & 0.827 & 0.927 & 1.189 & 1.209 & 1.112 & 0.840 & 0.942 & \textbf{2.417} & 1.205 & 1.607 & 0.685 & 0.740 & \textbf{1.155} & 1.201 & 0.872 \\
SparseLoRA & 33.0 & 0.821 & 0.998 & 0.823 & 1.598 & 1.144 & 0.822 & 0.922 & 0.782 & 1.624 & 1.039 & 0.907 & 1.016 & 1.556 & 1.603 & 1.604 & 0.369 & 0.399 & 0.831 & 1.596 & 0.460 \\
Liger & 33.0 & 0.852 & 1.036 & 0.981 & 1.688 & \textbf{1.332} & 0.897 & 1.005 & 0.983 & 1.839 & 1.352 & 0.910 & 1.020 & 1.854 & 1.693 & 1.807 & 0.956 & 1.033 & 0.989 & 1.686 & \textbf{1.333} \\
\bottomrule
\end{tabular}}

\caption{
Training efficiency per benchmark on Qwen3-4B, under every training method on all four benchmarks. The full fine-tune (Full FT) is the reference and defines
$Q=S=M=\text{TrainAVUE}=1$ on each benchmark; every other method is measured
against it. $Q$ denotes F1 relative to Full FT, $T$ training speed-up (Full FT's
wall-clock time over the method's), and $M$ memory saving (Full FT's avg device
memory over the method's). Params: trainable
parameters (M). Where F1, $Q$, $T$, $M$ and TrainAVUE are all --, the checkpoint was not evaluated on that benchmark.
Best $T$, $M$ and TrainAVUE per benchmark, and lowest Params, in bold.
}
\label{tab:training-efficiency-qwen34b}
\end{table*}

\begin{table*}[t]
\centering
\small
\resizebox{\textwidth}{!}{
\begin{tabular}{lrrrrrrrrrrrrrrrrrrrrr}
\toprule
 &  & \multicolumn{5}{c}{\textbf{AVShift}} & \multicolumn{5}{c}{\textbf{CrossNews}} & \multicolumn{5}{c}{\textbf{GerAV}} & \multicolumn{5}{c}{\textbf{PAN2020}} \\
\cmidrule(lr){3-7} \cmidrule(lr){8-12} \cmidrule(lr){13-17} \cmidrule(lr){18-22}
\textbf{Method} & \shortstack{\textbf{Params}\\\textbf{(M)}} & \textbf{F1} & $Q$ & $T$ & $M$ & \textbf{TrainAVUE} & \textbf{F1} & $Q$ & $T$ & $M$ & \textbf{TrainAVUE} & \textbf{F1} & $Q$ & $T$ & $M$ & \textbf{TrainAVUE} & \textbf{F1} & $Q$ & $T$ & $M$ & \textbf{TrainAVUE} \\
\midrule
Full FT & 596.0 & 0.669 & 1.000 & 1.000 & 1.000 & 1.000 & 0.822 & 1.000 & 1.000 & 1.000 & 1.000 & 0.835 & 1.000 & 1.000 & 1.000 & 1.000 & 0.418 & 1.000 & 1.000 & 1.000 & 1.000 \\
\midrule
\multicolumn{22}{l}{\textit{Parameter-efficient methods}} \\
LoRA & 10.1 & 0.756 & 1.130 & 0.849 & 1.368 & 1.218 & 0.854 & 1.039 & 0.663 & 1.382 & 0.995 & 0.864 & 1.035 & 0.599 & 1.373 & 0.939 & 0.456 & 1.090 & 0.824 & 1.351 & 1.150 \\
QLoRA & 10.1 & 0.749 & 1.120 & 0.595 & 1.257 & 0.968 & 0.895 & 1.089 & 0.518 & 1.557 & 0.978 & 0.862 & 1.033 & 0.613 & 1.264 & 0.909 & 0.748 & 1.788 & 0.657 & 1.241 & 1.614 \\
DoRA & 10.4 & 0.772 & 1.154 & 0.531 & 1.121 & 0.891 & 0.853 & 1.037 & 0.426 & 1.380 & 0.795 & 0.878 & 1.052 & 0.312 & 1.126 & 0.624 & 0.546 & 1.304 & 0.494 & 1.107 & 0.965 \\
rsLoRA & 10.1 & 0.721 & 1.078 & 0.842 & 1.368 & 1.157 & 0.857 & 1.043 & 0.443 & 1.383 & 0.816 & 0.868 & 1.040 & 0.427 & 1.373 & 0.796 & 0.744 & 1.778 & 0.822 & 1.351 & 1.873 \\
PiSSA & 10.1 & 0.493 & 0.737 & 0.838 & 1.368 & 0.788 & 0.779 & 0.947 & 0.668 & 1.383 & 0.911 & 0.658 & 0.789 & 0.648 & 1.374 & 0.744 & 0.587 & 1.403 & 0.826 & 1.350 & 1.481 \\
AdaLoRA & 20.2 & 0.497 & 0.743 & 0.627 & 1.190 & 0.642 & 0.637 & 0.775 & 0.277 & 1.189 & 0.445 & 0.733 & 0.878 & 0.525 & 1.195 & 0.696 & 0.430 & 1.027 & 0.601 & 1.174 & 0.862 \\
TinyLoRA & 0.29 & 0.659 & 0.986 & 0.761 & 1.454 & 1.037 & 0.835 & 1.015 & 0.997 & 1.476 & \textbf{1.231} & 0.839 & 1.005 & 0.996 & 1.459 & \textbf{1.211} & 0.387 & 0.925 & 1.031 & 1.436 & 1.126 \\
LoHa & 20.2 & 0.581 & 0.868 & 0.725 & 1.290 & 0.840 & 0.771 & 0.938 & 0.546 & 1.298 & 0.790 & 0.809 & 0.969 & 0.410 & 1.295 & 0.706 & 0.431 & 1.029 & 0.811 & 1.274 & 1.047 \\
LoKr & 0.52 & 0.737 & 1.102 & 0.693 & 1.452 & 1.105 & 0.829 & 1.009 & 0.596 & 1.474 & 0.945 & 0.852 & 1.021 & 0.265 & 1.458 & 0.634 & 0.525 & 1.255 & 0.747 & 1.433 & 1.299 \\
VeRA & \textbf{0.10} & 0.485 & 0.725 & 0.956 & 1.454 & 0.855 & 0.631 & 0.767 & 0.918 & 1.476 & 0.893 & 0.718 & 0.860 & 0.501 & 1.459 & 0.735 & 0.381 & 0.909 & 0.951 & 1.436 & 1.063 \\
IA$^3$ & 0.14 & 0.584 & 0.873 & 0.826 & 1.455 & 0.957 & 0.772 & 0.939 & 1.036 & 1.477 & 1.162 & 0.802 & 0.961 & 0.553 & 1.461 & 0.864 & 0.418 & 0.998 & 0.967 & 1.435 & 1.176 \\
\midrule
\multicolumn{22}{l}{\textit{Optimizer-state methods}} \\
GaLore & 596.0 & 0.504 & 0.754 & 0.968 & 0.824 & 0.674 & 0.600 & 0.730 & 0.940 & 0.815 & 0.639 & 0.667 & 0.799 & 0.952 & 0.824 & 0.708 & 0.413 & 0.987 & 0.967 & 0.821 & 0.879 \\
GaLore-8bit & 596.0 & 0.513 & 0.768 & 0.689 & 0.898 & 0.604 & 0.620 & 0.754 & 0.759 & 0.891 & 0.620 & 0.688 & 0.824 & 0.922 & 0.897 & 0.749 & 0.441 & 1.054 & 0.948 & 0.895 & 0.971 \\
APOLLO & 596.0 & 0.741 & 1.107 & 0.933 & 0.824 & 0.971 & 0.856 & 1.041 & 0.990 & 0.815 & 0.935 & 0.847 & 1.015 & 0.990 & 0.824 & 0.917 & 0.399 & 0.954 & 0.986 & 0.821 & 0.859 \\
APOLLO-Mini & 596.0 & 0.696 & 1.041 & 0.767 & 0.871 & 0.851 & 0.834 & 1.014 & 0.990 & 0.864 & 0.937 & 0.838 & 1.004 & 0.589 & 0.871 & 0.720 & 0.607 & 1.451 & 0.974 & 0.869 & 1.335 \\
\midrule
\multicolumn{22}{l}{\textit{Selective and compute-efficient methods}} \\
LISA & 218.5 & 0.547 & 0.817 & \textbf{1.066} & 0.986 & 0.838 & 0.682 & 0.830 & \textbf{1.162} & 0.981 & 0.886 & 0.735 & 0.881 & \textbf{1.081} & 0.990 & 0.911 & 0.441 & 1.055 & \textbf{1.063} & 0.976 & 1.074 \\
SparseLoRA & 10.1 & 0.764 & 1.142 & 0.722 & 1.367 & 1.134 & 0.762 & 0.927 & 0.494 & 1.381 & 0.766 & 0.847 & 1.014 & 0.590 & 1.372 & 0.912 & 0.579 & 1.384 & 0.717 & 1.350 & 1.361 \\
Liger & 10.1 & 0.768 & 1.148 & 0.883 & \textbf{1.534} & \textbf{1.336} & 0.863 & 1.049 & 0.579 & \textbf{1.755} & 1.058 & 0.877 & 1.051 & 0.679 & \textbf{1.541} & 1.075 & 0.726 & 1.734 & 0.886 & \textbf{1.515} & \textbf{2.009} \\
\bottomrule
\end{tabular}}

\caption{
Training efficiency per benchmark on Qwen3-0.6B, under every training method on all four benchmarks. The full fine-tune (Full FT) is the reference and defines
$Q=S=M=\text{TrainAVUE}=1$ on each benchmark; every other method is measured
against it. $Q$ denotes F1 relative to Full FT, $T$ training speed-up (Full FT's
wall-clock time over the method's), and $M$ memory saving (Full FT's avg device
memory over the method's). Params: trainable
parameters (M).
Best $T$, $M$ and TrainAVUE per benchmark, and lowest Params, in bold.
}
\label{tab:training-efficiency-qwen306b}
\end{table*}

\begin{table*}[t]
\centering
\small
\resizebox{\textwidth}{!}{
\begin{tabular}{lrrrrrrrrrrrrrrrrrrrrr}
\toprule
 &  & \multicolumn{5}{c}{\textbf{AVShift}} & \multicolumn{5}{c}{\textbf{CrossNews}} & \multicolumn{5}{c}{\textbf{GerAV}} & \multicolumn{5}{c}{\textbf{PAN2020}} \\
\cmidrule(lr){3-7} \cmidrule(lr){8-12} \cmidrule(lr){13-17} \cmidrule(lr){18-22}
\textbf{Method} & \shortstack{\textbf{Params}\\\textbf{(M)}} & \textbf{F1} & $Q$ & $T$ & $M$ & \textbf{TrainAVUE} & \textbf{F1} & $Q$ & $T$ & $M$ & \textbf{TrainAVUE} & \textbf{F1} & $Q$ & $T$ & $M$ & \textbf{TrainAVUE} & \textbf{F1} & $Q$ & $T$ & $M$ & \textbf{TrainAVUE} \\
\midrule
Full FT & 3212.7 & 0.768 & 1.000 & 1.000 & 1.000 & 1.000 & 0.881 & 1.000 & 1.000 & 1.000 & 1.000 & 0.873 & 1.000 & 1.000 & 1.000 & 1.000 & 0.899 & 1.000 & 1.000 & 1.000 & 1.000 \\
\midrule
\multicolumn{22}{l}{\textit{Parameter-efficient methods}} \\
LoRA & 24.3 & 0.816 & 1.062 & 0.839 & 1.562 & 1.216 & 0.883 & 1.002 & 0.890 & 1.587 & 1.191 & 0.906 & 1.038 & 0.844 & 1.562 & 1.192 & 0.932 & 1.036 & 0.827 & 1.560 & 1.177 \\
QLoRA & 24.3 & 0.827 & 1.076 & 0.682 & \textbf{2.010} & 1.260 & 0.868 & 0.984 & 0.687 & \textbf{2.516} & 1.294 & 0.908 & 1.040 & 0.683 & \textbf{2.010} & 1.218 & 0.923 & 1.026 & 0.667 & \textbf{2.008} & 1.187 \\
DoRA & 25.1 & 0.832 & 1.083 & 0.487 & 1.321 & 0.869 & 0.888 & 1.008 & 0.412 & 1.585 & 0.815 & 0.907 & 1.039 & 0.459 & 1.321 & 0.809 & 0.913 & 1.016 & 0.472 & 1.319 & 0.801 \\
rsLoRA & 24.3 & 0.744 & 0.968 & 0.846 & 1.562 & 1.113 & 0.885 & 1.004 & 0.890 & 1.587 & 1.193 & 0.905 & 1.037 & 0.852 & 1.562 & 1.196 & 0.355 & 0.395 & 0.832 & 1.560 & 0.450 \\
PiSSA & 24.3 & 0.504 & 0.656 & 0.845 & 1.562 & 0.754 & 0.593 & 0.673 & 0.888 & 1.587 & 0.799 & 0.542 & 0.621 & 0.840 & 1.562 & 0.711 & 0.457 & 0.508 & 0.832 & 1.560 & 0.579 \\
AdaLoRA & 48.6 & 0.650 & 0.846 & 0.675 & 1.423 & 0.829 & 0.875 & 0.993 & 0.605 & 1.437 & 0.925 & 0.820 & 0.939 & 0.621 & 1.423 & 0.882 & 0.443 & 0.493 & 0.659 & 1.421 & 0.477 \\
TinyLoRA & 0.57 & 0.758 & 0.987 & 1.080 & 1.626 & 1.308 & 0.871 & 0.988 & 1.195 & 1.654 & \textbf{1.389} & 0.858 & 0.983 & 1.125 & 1.625 & \textbf{1.329} & 0.746 & 0.829 & 1.083 & 1.624 & 1.100 \\
LoHa & 48.6 & 0.687 & 0.895 & 0.683 & 1.502 & 0.906 & 0.866 & 0.983 & 0.582 & 1.523 & 0.925 & 0.844 & 0.966 & 0.626 & 1.502 & 0.937 & 0.547 & 0.608 & 0.665 & 1.500 & 0.607 \\
LoKr & 0.93 & 0.737 & 0.960 & 0.618 & 1.624 & 0.962 & 0.858 & 0.973 & 0.537 & 1.653 & 0.917 & 0.859 & 0.984 & 0.588 & 1.624 & 0.961 & 0.819 & 0.911 & 0.605 & 1.622 & 0.902 \\
VeRA & \textbf{0.13} & 0.547 & 0.712 & 1.044 & 1.626 & 0.928 & 0.785 & 0.891 & 1.153 & 1.654 & 1.230 & 0.710 & 0.814 & 1.074 & 1.626 & 1.075 & 0.426 & 0.474 & 1.042 & 1.624 & 0.617 \\
IA$^3$ & 0.29 & 0.669 & 0.871 & 1.049 & 1.626 & 1.138 & 0.854 & 0.969 & 1.143 & 1.655 & 1.333 & 0.844 & 0.967 & 1.099 & 1.626 & 1.293 & 0.444 & 0.494 & 1.048 & 1.625 & 0.644 \\
\midrule
\multicolumn{22}{l}{\textit{Optimizer-state methods}} \\
GaLore & 3212.7 & 0.519 & 0.676 & 0.853 & 0.889 & 0.588 & 0.719 & 0.816 & 0.716 & 0.885 & 0.650 & 0.664 & 0.761 & 0.773 & 0.889 & 0.631 & 0.400 & 0.444 & 0.854 & 0.888 & 0.387 \\
GaLore-8bit & 3212.7 & 0.532 & 0.692 & 0.856 & 0.939 & 0.620 & 0.738 & 0.838 & 0.704 & 0.937 & 0.680 & 0.679 & 0.778 & 0.712 & 0.939 & 0.636 & 0.404 & 0.450 & 0.858 & 0.939 & 0.404 \\
APOLLO & 3212.7 & 0.640 & 0.834 & 1.014 & 0.888 & 0.791 & 0.845 & 0.959 & 1.038 & 0.885 & 0.919 & 0.800 & 0.916 & 1.030 & 0.889 & 0.876 & 0.449 & 0.499 & 0.992 & 0.888 & 0.469 \\
APOLLO-Mini & 3212.7 & 0.688 & 0.895 & 1.015 & 0.920 & 0.865 & 0.885 & 1.004 & 1.044 & 0.917 & 0.982 & 0.845 & 0.967 & 0.970 & 0.919 & 0.914 & 0.864 & 0.961 & 0.927 & 0.920 & 0.887 \\
\midrule
\multicolumn{22}{l}{\textit{Selective and compute-efficient methods}} \\
LISA & 796.7 & 0.671 & 0.874 & \textbf{1.142} & 1.114 & 0.986 & 0.862 & 0.978 & \textbf{1.249} & 1.117 & 1.155 & 0.820 & 0.939 & \textbf{1.194} & 1.114 & 1.083 & 0.408 & 0.454 & \textbf{1.149} & 1.113 & 0.514 \\
SparseLoRA & 24.3 & 0.777 & 1.012 & 0.818 & 1.561 & 1.143 & 0.860 & 0.975 & 0.762 & 1.586 & 1.072 & 0.897 & 1.028 & 0.706 & 1.561 & 1.079 & 0.877 & 0.975 & 0.802 & 1.559 & 1.091 \\
Liger & 24.3 & 0.832 & 1.083 & 0.918 & 1.681 & \textbf{1.345} & 0.894 & 1.014 & 0.991 & 1.874 & 1.382 & 0.903 & 1.035 & 0.893 & 1.681 & 1.268 & 0.907 & 1.009 & 0.968 & 1.679 & \textbf{1.287} \\
\bottomrule
\end{tabular}}

\caption{
Training efficiency per benchmark on Llama-3.2-3B, under every training method on all four benchmarks. The full fine-tune (Full FT) is the reference and defines
$Q=S=M=\text{TrainAVUE}=1$ on each benchmark; every other method is measured
against it. $Q$ denotes F1 relative to Full FT, $T$ training speed-up (Full FT's
wall-clock time over the method's), and $M$ memory saving (Full FT's avg device
memory over the method's). Params: trainable
parameters (M).
Best $T$, $M$ and TrainAVUE per benchmark, and lowest Params, in bold.
}
\label{tab:training-efficiency-llama323b}
\end{table*}

\begin{table*}[t]
\centering
\small
\resizebox{\textwidth}{!}{
\begin{tabular}{lrrrrrrrrrrrrrrrrrrrrr}
\toprule
 &  & \multicolumn{5}{c}{\textbf{AVShift}} & \multicolumn{5}{c}{\textbf{CrossNews}} & \multicolumn{5}{c}{\textbf{GerAV}} & \multicolumn{5}{c}{\textbf{PAN2020}} \\
\cmidrule(lr){3-7} \cmidrule(lr){8-12} \cmidrule(lr){13-17} \cmidrule(lr){18-22}
\textbf{Method} & \shortstack{\textbf{Params}\\\textbf{(M)}} & \textbf{F1} & $Q$ & $T$ & $M$ & \textbf{TrainAVUE} & \textbf{F1} & $Q$ & $T$ & $M$ & \textbf{TrainAVUE} & \textbf{F1} & $Q$ & $T$ & $M$ & \textbf{TrainAVUE} & \textbf{F1} & $Q$ & $T$ & $M$ & \textbf{TrainAVUE} \\
\midrule
Full FT & 1235.8 & 0.581 & 1.000 & 1.000 & 1.000 & 1.000 & 0.846 & 1.000 & 1.000 & 1.000 & 1.000 & 0.854 & 1.000 & 1.000 & 1.000 & 1.000 & 0.827 & 1.000 & 1.000 & 1.000 & 1.000 \\
\midrule
\multicolumn{22}{l}{\textit{Parameter-efficient methods}} \\
LoRA & 11.3 & 0.701 & 1.205 & 0.824 & 1.313 & 1.254 & 0.888 & 1.050 & 0.845 & 1.482 & 1.175 & 0.891 & 1.044 & 0.809 & 1.315 & 1.077 & 0.810 & 0.979 & 0.796 & 1.312 & \textbf{1.001} \\
QLoRA & 11.3 & 0.722 & 1.242 & 0.664 & 1.153 & 1.086 & 0.813 & 0.961 & 0.251 & \textbf{1.894} & 0.663 & 0.863 & 1.011 & 0.648 & 1.154 & 0.874 & 0.646 & 0.781 & 0.635 & 1.152 & 0.668 \\
DoRA & 11.6 & 0.751 & 1.291 & 0.379 & 0.888 & 0.749 & 0.868 & 1.026 & 0.413 & 1.359 & 0.768 & 0.883 & 1.035 & 0.377 & 0.889 & 0.599 & 0.786 & 0.950 & 0.447 & 0.887 & 0.598 \\
rsLoRA & 11.3 & 0.511 & 0.879 & 0.828 & 1.314 & 0.917 & 0.864 & 1.021 & 0.850 & 1.482 & 1.146 & 0.854 & 1.001 & 0.805 & 1.315 & 1.030 & 0.740 & 0.895 & 0.814 & 1.312 & 0.925 \\
PiSSA & 11.3 & 0.456 & 0.784 & 0.829 & 1.313 & 0.818 & 0.603 & 0.712 & 0.839 & 1.482 & 0.795 & 0.527 & 0.618 & 0.806 & 1.315 & 0.636 & 0.571 & 0.690 & 0.816 & 1.312 & 0.714 \\
AdaLoRA & 22.5 & 0.546 & 0.939 & 0.633 & 1.182 & 0.813 & 0.698 & 0.825 & 0.563 & 1.344 & 0.717 & 0.604 & 0.708 & 0.598 & 1.184 & 0.595 & 0.375 & 0.453 & 0.613 & 1.181 & 0.386 \\
TinyLoRA & 0.21 & 0.516 & 0.887 & 1.077 & \textbf{1.524} & 1.136 & 0.790 & 0.934 & 1.101 & 1.545 & \textbf{1.218} & 0.781 & 0.915 & 1.055 & \textbf{1.525} & \textbf{1.161} & 0.406 & 0.491 & \textbf{1.096} & \textbf{1.522} & 0.634 \\
LoHa & 22.5 & 0.521 & 0.897 & 0.721 & 1.337 & 0.880 & 0.770 & 0.910 & 0.619 & 1.423 & 0.854 & 0.735 & 0.861 & 0.238 & 1.338 & 0.486 & 0.378 & 0.457 & 0.703 & 1.335 & 0.443 \\
LoKr & 0.41 & 0.584 & 1.005 & 0.666 & 1.325 & 0.944 & 0.797 & 0.942 & 0.579 & 1.544 & 0.890 & 0.790 & 0.925 & 0.658 & 1.327 & 0.865 & 0.415 & 0.502 & 0.639 & 1.324 & 0.461 \\
VeRA & \textbf{0.05} & 0.543 & 0.934 & 1.036 & \textbf{1.524} & 1.173 & 0.534 & 0.631 & 1.137 & 1.544 & 0.836 & 0.564 & 0.660 & 0.843 & \textbf{1.525} & 0.748 & 0.383 & 0.463 & 1.045 & 1.521 & 0.584 \\
IA$^3$ & 0.15 & 0.520 & 0.895 & 0.997 & 1.184 & 0.972 & 0.785 & 0.928 & 1.081 & 1.545 & 1.199 & 0.737 & 0.863 & 1.020 & 1.186 & 0.950 & 0.389 & 0.470 & 1.013 & 1.184 & 0.515 \\
\midrule
\multicolumn{22}{l}{\textit{Optimizer-state methods}} \\
GaLore & 1235.8 & 0.537 & 0.924 & 0.932 & 0.847 & 0.821 & 0.538 & 0.636 & 0.864 & 0.843 & 0.543 & 0.579 & 0.678 & 0.890 & 0.847 & 0.589 & 0.366 & 0.442 & 0.825 & 0.847 & 0.370 \\
GaLore-8bit & 1235.8 & 0.536 & 0.923 & 0.920 & 0.915 & 0.847 & 0.552 & 0.653 & 0.832 & 0.912 & 0.569 & 0.579 & 0.679 & 0.879 & 0.916 & 0.609 & 0.365 & 0.441 & 0.918 & 0.915 & 0.404 \\
APOLLO & 1235.8 & 0.543 & 0.934 & 0.957 & 0.847 & 0.841 & 0.759 & 0.897 & 1.026 & 0.842 & 0.834 & 0.649 & 0.760 & 0.822 & 0.848 & 0.635 & 0.462 & 0.559 & 1.027 & 0.847 & 0.521 \\
APOLLO-Mini & 1235.8 & 0.524 & 0.901 & 1.020 & 0.879 & 0.853 & 0.815 & 0.963 & 1.034 & 0.875 & 0.916 & 0.771 & 0.903 & 1.007 & 0.878 & 0.849 & 0.559 & 0.675 & 0.920 & 0.879 & 0.607 \\
\midrule
\multicolumn{22}{l}{\textit{Selective and compute-efficient methods}} \\
LISA & 506.0 & 0.544 & 0.935 & \textbf{1.109} & 0.934 & 0.952 & 0.802 & 0.948 & \textbf{1.178} & 0.931 & 0.993 & 0.765 & 0.897 & \textbf{1.108} & 0.934 & 0.912 & 0.477 & 0.577 & 1.073 & 0.933 & 0.577 \\
SparseLoRA & 11.3 & 0.403 & 0.694 & 0.587 & 1.312 & 0.609 & 0.827 & 0.978 & 0.654 & 1.481 & 0.962 & 0.802 & 0.940 & 0.697 & 1.314 & 0.899 & 0.655 & 0.792 & 0.730 & 1.283 & 0.766 \\
Liger & 11.3 & 0.791 & 1.361 & 0.894 & 1.313 & \textbf{1.475} & 0.871 & 1.029 & 0.779 & 1.797 & \textbf{1.218} & 0.883 & 1.034 & 0.771 & 1.315 & 1.041 & 0.747 & 0.903 & 0.883 & 1.311 & 0.972 \\
\bottomrule
\end{tabular}}

\caption{
Training efficiency per benchmark on Llama-3.2-1B, under every training method on all four benchmarks. The full fine-tune (Full FT) is the reference and defines
$Q=S=M=\text{TrainAVUE}=1$ on each benchmark; every other method is measured
against it. $Q$ denotes F1 relative to Full FT, $T$ training speed-up (Full FT's
wall-clock time over the method's), and $M$ memory saving (Full FT's avg device
memory over the method's).Values above 1 mean the method
beats full fine-tuning once its training cost is counted. Params: trainable
parameters (M).
Best $T$, $M$ and TrainAVUE per benchmark, and lowest Params, in bold.
}
\label{tab:training-efficiency-llama321b}
\end{table*}

\begin{table*}[t]
\centering
\small
\resizebox{\textwidth}{!}{
\begin{tabular}{llrrrrrrrrrrrrrrrrrrrr}
\toprule
 &  & \multicolumn{5}{c}{\textbf{AVShift}} & \multicolumn{5}{c}{\textbf{CrossNews}} & \multicolumn{5}{c}{\textbf{GerAV}} & \multicolumn{5}{c}{\textbf{PAN2020}} \\
\cmidrule(lr){3-7} \cmidrule(lr){8-12} \cmidrule(lr){13-17} \cmidrule(lr){18-22}
\textbf{Type} & \textbf{Method} & \textbf{F1} & $Q$ & $T$ & $M$ & \textbf{InferAVUE} & \textbf{F1} & $Q$ & $T$ & $M$ & \textbf{InferAVUE} & \textbf{F1} & $Q$ & $T$ & $M$ & \textbf{InferAVUE} & \textbf{F1} & $Q$ & $T$ & $M$ & \textbf{InferAVUE} \\
\midrule
Reference & Standard inference & 0.873 & 1.000 & 1.000 & 1.000 & 1.000 & 0.901 & 1.000 & 1.000 & 1.000 & 1.000 & 0.915 & 1.000 & 1.000 & 1.000 & 1.000 & 0.962 & 1.000 & 1.000 & 1.000 & 1.000 \\
\midrule
\multirow{5}{*}{Quantization} & GPTQ & 0.872 & 0.998 & 1.002 & \textbf{1.113} & 1.054 & 0.902 & 1.001 & 1.003 & \textbf{1.335} & 1.158 & 0.915 & 1.000 & 1.014 & \textbf{1.152} & 1.081 & 0.965 & 1.003 & 1.003 & \textbf{1.083} & 1.045 \\
 & AWQ & 0.859 & 0.983 & 1.002 & \textbf{1.113} & 1.038 & 0.899 & 0.998 & 1.002 & \textbf{1.335} & 1.154 & 0.918 & 1.003 & 1.014 & \textbf{1.152} & 1.084 & 0.952 & 0.989 & 1.002 & \textbf{1.083} & 1.031 \\
 & RTN & 0.867 & 0.993 & 0.952 & 1.024 & 0.981 & 0.897 & 0.996 & 0.614 & 1.154 & 0.838 & 0.918 & 1.003 & 0.733 & 1.087 & 0.895 & 0.952 & 0.989 & 0.795 & 1.034 & 0.897 \\
 & FP8 & 0.869 & 0.995 & 0.919 & 1.054 & 0.980 & 0.900 & 0.999 & 0.585 & 1.154 & 0.820 & 0.914 & 0.999 & 0.705 & 1.087 & 0.874 & 0.957 & 0.995 & 0.768 & 1.034 & 0.887 \\
 & SmoothQuant & 0.871 & 0.997 & 0.953 & 1.024 & 0.985 & 0.899 & 0.998 & 0.614 & 1.154 & 0.840 & 0.918 & 1.004 & 0.732 & 1.087 & 0.896 & 0.959 & 0.997 & 0.795 & 1.034 & 0.904 \\
\midrule
\multirow{5}{*}{Pruning} & Wanda & 0.761 & 0.871 & 1.007 & 1.000 & 0.874 & 0.886 & 0.983 & 1.014 & 1.000 & 0.990 & 0.915 & 1.000 & 1.000 & 1.000 & 1.000 & 0.903 & 0.939 & 1.012 & 1.000 & 0.945 \\
 & SparseGPT & 0.871 & 0.997 & 1.007 & 1.000 & 1.001 & 0.887 & 0.984 & 1.016 & 1.000 & 0.992 & 0.915 & 1.000 & 0.999 & 1.000 & 1.000 & 0.917 & 0.953 & 1.012 & 1.000 & 0.959 \\
 & Depth pruning & 0.334 & 0.382 & 1.232 & 1.071 & 0.439 & 0.872 & 0.967 & 1.237 & 1.183 & 1.170 & 0.393 & 0.429 & 1.193 & 0.947 & 0.456 & 0.963 & 1.001 & 1.235 & 1.054 & 1.142 \\
 & Width pruning & 0.757 & 0.867 & 0.636 & 0.959 & 0.677 & 0.886 & 0.983 & 0.419 & 1.134 & 0.678 & 0.891 & 0.974 & 0.516 & 0.937 & 0.677 & 0.564 & 0.586 & 0.618 & 0.960 & 0.451 \\
 & Probe Pruning & 0.344 & 0.394 & 0.944 & 0.977 & 0.378 & 0.515 & 0.571 & 0.866 & 0.982 & 0.527 & 0.472 & 0.515 & 0.898 & 0.935 & 0.472 & 0.363 & 0.377 & 0.940 & 0.967 & 0.360 \\
\midrule
Token reduction & Token pruning & 0.837 & 0.958 & \textbf{1.923} & 1.013 & \textbf{1.337} & 0.893 & 0.991 & \textbf{1.625} & 1.085 & \textbf{1.316} & 0.886 & 0.968 & \textbf{1.568} & 0.950 & \textbf{1.181} & 0.946 & 0.983 & \textbf{1.897} & 0.958 & \textbf{1.325} \\
\midrule
\multirow{2}{*}{Vocabulary} & Vocab trim & 0.869 & 0.995 & 0.997 & 1.045 & 1.016 & 0.893 & 0.991 & 0.997 & 1.094 & 1.034 & 0.911 & 0.996 & 0.988 & 0.989 & 0.984 & 0.963 & 1.001 & 0.996 & 0.966 & 0.982 \\
 & VocabTailor & 0.873 & 1.000 & 0.992 & 1.048 & 1.020 & 0.901 & 1.000 & 0.983 & 1.116 & 1.047 & 0.915 & 1.000 & 0.980 & 0.992 & 0.986 & 0.963 & 1.001 & 0.994 & 1.047 & 1.021 \\
\midrule
\multirow{4}{*}{KV cache} & KV static & 0.873 & 1.000 & 0.619 & 1.000 & 0.787 & 0.901 & 1.000 & 0.928 & 1.000 & 0.963 & 0.915 & 1.000 & 0.649 & 1.028 & 0.817 & 0.962 & 1.000 & 0.724 & 0.931 & 0.821 \\
 & KV quantized & 0.873 & 1.000 & 0.973 & 1.009 & 0.991 & 0.901 & 1.000 & 0.958 & 1.087 & 1.020 & 0.915 & 1.000 & 0.927 & 1.020 & 0.973 & 0.962 & 1.000 & 0.982 & 0.954 & 0.968 \\
 & KV offloaded & 0.874 & 1.001 & 0.886 & 0.978 & 0.931 & 0.901 & 1.000 & 0.941 & 1.121 & 1.027 & 0.915 & 1.000 & 0.773 & 0.950 & 0.857 & 0.962 & 1.000 & 0.978 & 0.958 & 0.968 \\
 & KV TurboQuant & 0.817 & 0.935 & 1.032 & 0.963 & 0.933 & 0.895 & 0.993 & 0.652 & 0.843 & 0.736 & 0.910 & 0.994 & 0.828 & 0.917 & 0.866 & 0.894 & 0.929 & 0.783 & 0.910 & 0.784 \\
\bottomrule
\end{tabular}}

\caption{
Inference efficiency per benchmark on the Qwen3-8B LoRA fine-tune, evaluated under every inference method on all four benchmarks.
Standard inference is the unmodified checkpoint and defines
$Q=S=M=\text{InferAVUE}=1$ on each benchmark; every other method is measured
against it. $Q$ denotes F1 retention, $T$ speed-up, and $M$ memory saving.
Values above 1 for $T$ and $M$ indicate lower latency and lower device memory,
respectively. 
Best $T$, $M$ and InferAVUE per benchmark in bold.
}
\label{tab:inference-efficiency-qwen38b}
\end{table*}

\begin{table*}[t]
\centering
\small
\resizebox{\textwidth}{!}{
\begin{tabular}{llrrrrrrrrrrrrrrrrrrrr}
\toprule
 &  & \multicolumn{5}{c}{\textbf{AVShift}} & \multicolumn{5}{c}{\textbf{CrossNews}} & \multicolumn{5}{c}{\textbf{GerAV}} & \multicolumn{5}{c}{\textbf{PAN2020}} \\
\cmidrule(lr){3-7} \cmidrule(lr){8-12} \cmidrule(lr){13-17} \cmidrule(lr){18-22}
\textbf{Type} & \textbf{Method} & \textbf{F1} & $Q$ & $T$ & $M$ & \textbf{InferAVUE} & \textbf{F1} & $Q$ & $T$ & $M$ & \textbf{InferAVUE} & \textbf{F1} & $Q$ & $T$ & $M$ & \textbf{InferAVUE} & \textbf{F1} & $Q$ & $T$ & $M$ & \textbf{InferAVUE} \\
\midrule
Reference & Standard inference & 0.861 & 1.000 & 1.000 & 1.000 & 1.000 & 0.900 & 1.000 & 1.000 & 1.000 & 1.000 & 0.918 & 1.000 & 1.000 & 1.000 & 1.000 & 0.951 & 1.000 & 1.000 & 1.000 & 1.000 \\
\midrule
\multirow{5}{*}{Quantization} & GPTQ & 0.847 & 0.984 & 0.990 & 0.943 & 0.950 & 0.898 & 0.998 & 1.000 & \textbf{1.298} & 1.137 & 0.913 & 0.994 & 1.002 & 1.065 & 1.027 & 0.947 & 0.996 & 1.003 & 1.063 & 1.028 \\
 & AWQ & 0.838 & 0.974 & 1.001 & \textbf{1.063} & 1.004 & 0.903 & 1.003 & 1.002 & \textbf{1.298} & 1.144 & 0.920 & 1.002 & 1.002 & 1.065 & 1.034 & 0.950 & 0.999 & 1.002 & 1.063 & 1.030 \\
 & RTN & 0.849 & 0.987 & 0.836 & 0.937 & 0.874 & 0.900 & 1.000 & 0.609 & 1.116 & 0.824 & 0.913 & 0.994 & 0.743 & 1.078 & 0.890 & 0.947 & 0.996 & 0.820 & 1.106 & 0.949 \\
 & FP8 & 0.856 & 0.995 & 0.816 & 0.949 & 0.875 & 0.902 & 1.002 & 0.581 & 1.116 & 0.807 & 0.917 & 0.999 & 0.709 & 0.994 & 0.838 & 0.954 & 1.003 & 0.799 & 1.139 & 0.956 \\
 & SmoothQuant & 0.859 & 0.998 & 0.835 & 0.937 & 0.883 & 0.902 & 1.002 & 0.608 & 1.116 & 0.826 & 0.911 & 0.992 & 0.743 & 1.078 & 0.888 & 0.943 & 0.992 & 0.823 & \textbf{1.178} & 0.977 \\
\midrule
\multirow{5}{*}{Pruning} & Wanda & 0.861 & 1.000 & 0.998 & 1.000 & 0.999 & 0.886 & 0.985 & 1.016 & 1.000 & 0.992 & 0.918 & 1.000 & 1.000 & 1.000 & 1.000 & 0.822 & 0.864 & 1.035 & 1.000 & 0.879 \\
 & SparseGPT & 0.861 & 1.000 & 0.993 & 1.000 & 0.996 & 0.901 & 1.002 & 1.013 & 1.000 & 1.008 & 0.918 & 1.000 & 1.001 & 1.000 & 1.000 & 0.942 & 0.990 & 1.036 & 1.000 & 1.008 \\
 & Depth pruning & 0.379 & 0.440 & 1.235 & 1.019 & 0.494 & 0.849 & 0.944 & 1.236 & 1.191 & 1.145 & 0.740 & 0.806 & 1.242 & \textbf{1.105} & 0.944 & 0.945 & 0.994 & 1.245 & 1.044 & 1.134 \\
 & Width pruning & 0.805 & 0.935 & 0.751 & 0.924 & 0.779 & 0.905 & 1.006 & 0.499 & 1.122 & 0.753 & 0.868 & 0.945 & 0.638 & 0.964 & 0.740 & 0.920 & 0.967 & 0.740 & 0.985 & 0.826 \\
 & Probe Pruning & 0.347 & 0.403 & 0.935 & 0.893 & 0.369 & 0.337 & 0.375 & 0.849 & 0.975 & 0.341 & 0.333 & 0.362 & 0.921 & 1.067 & 0.359 & 0.385 & 0.405 & 0.940 & 1.000 & 0.393 \\
\midrule
Token reduction & Token pruning & 0.812 & 0.944 & \textbf{1.696} & 0.948 & \textbf{1.197} & 0.856 & 0.951 & \textbf{1.643} & 1.138 & \textbf{1.300} & 0.885 & 0.964 & \textbf{1.647} & 1.059 & \textbf{1.273} & 0.924 & 0.972 & \textbf{1.972} & 1.076 & \textbf{1.415} \\
\midrule
\multirow{2}{*}{Vocabulary} & Vocab trim & 0.853 & 0.991 & 0.997 & 1.000 & 0.989 & 0.893 & 0.993 & 1.000 & 1.027 & 1.007 & 0.914 & 0.995 & 1.000 & 1.014 & 1.002 & 0.951 & 1.000 & 0.999 & 0.984 & 0.991 \\
 & VocabTailor & 0.861 & 1.000 & 0.994 & 1.002 & 0.998 & 0.900 & 1.000 & 0.979 & 1.049 & 1.013 & 0.918 & 1.000 & 0.993 & 1.016 & 1.005 & 0.951 & 1.000 & 0.995 & 0.988 & 0.991 \\
\midrule
\multirow{4}{*}{KV cache} & KV static & 0.861 & 1.000 & 0.598 & 1.000 & 0.773 & 0.900 & 1.000 & 0.910 & 1.000 & 0.954 & 0.918 & 1.000 & 0.621 & 1.000 & 0.788 & 0.951 & 1.000 & 0.695 & 1.000 & 0.834 \\
 & KV quantized & 0.862 & 1.002 & 0.894 & 0.948 & 0.922 & 0.900 & 1.000 & 0.948 & 1.163 & 1.050 & 0.919 & 1.001 & 0.854 & 1.057 & 0.951 & 0.952 & 1.001 & 0.970 & 0.976 & 0.973 \\
 & KV offloaded & 0.863 & 1.003 & 0.738 & 0.993 & 0.858 & 0.900 & 1.000 & 0.917 & 1.234 & 1.064 & 0.918 & 1.000 & 0.759 & 1.059 & 0.897 & 0.952 & 1.001 & 0.978 & 1.076 & 1.027 \\
 & KV TurboQuant & 0.735 & 0.853 & 1.032 & 0.964 & 0.851 & 0.848 & 0.942 & 0.583 & 0.740 & 0.619 & 0.897 & 0.977 & 0.780 & 0.862 & 0.801 & 0.841 & 0.885 & 0.754 & 0.890 & 0.725 \\
\bottomrule
\end{tabular}}

\caption{
Inference efficiency per benchmark on the Qwen3-4B LoRA fine-tune, evaluated under every inference method on all four benchmarks.
Standard inference is the unmodified checkpoint and defines
$Q=S=M=\text{InferAVUE}=1$ on each benchmark; every other method is measured
against it. $Q$ denotes F1 retention, $T$ speed-up, and $M$ memory saving.
Values above 1 for $T$ and $M$ indicate lower latency and lower device memory,
respectively. 
Best $T$, $M$ and InferAVUE per benchmark in bold.
}
\label{tab:inference-efficiency-qwen34b}
\end{table*}

\begin{table*}[t]
\centering
\small
\resizebox{\textwidth}{!}{
\begin{tabular}{llrrrrrrrrrrrrrrrrrrrr}
\toprule
 &  & \multicolumn{5}{c}{\textbf{AVShift}} & \multicolumn{5}{c}{\textbf{CrossNews}} & \multicolumn{5}{c}{\textbf{GerAV}} & \multicolumn{5}{c}{\textbf{PAN2020}} \\
\cmidrule(lr){3-7} \cmidrule(lr){8-12} \cmidrule(lr){13-17} \cmidrule(lr){18-22}
\textbf{Type} & \textbf{Method} & \textbf{F1} & $Q$ & $T$ & $M$ & \textbf{InferAVUE} & \textbf{F1} & $Q$ & $T$ & $M$ & \textbf{InferAVUE} & \textbf{F1} & $Q$ & $T$ & $M$ & \textbf{InferAVUE} & \textbf{F1} & $Q$ & $T$ & $M$ & \textbf{InferAVUE} \\
\midrule
Reference & Standard inference & 0.756 & 1.000 & 1.000 & 1.000 & 1.000 & 0.854 & 1.000 & 1.000 & 1.000 & 1.000 & 0.864 & 1.000 & 1.000 & 1.000 & 1.000 & 0.456 & 1.000 & 1.000 & 1.000 & 1.000 \\
\midrule
\multirow{5}{*}{Quantization} & GPTQ & 0.716 & 0.948 & 1.000 & 1.007 & 0.951 & 0.802 & 0.939 & 0.993 & 1.104 & 0.983 & 0.866 & 1.002 & 1.000 & 1.008 & 1.006 & 0.373 & 0.818 & 1.000 & 1.007 & 0.821 \\
 & AWQ & 0.761 & 1.007 & 1.001 & 1.007 & 1.011 & 0.786 & 0.920 & 0.993 & 1.104 & 0.964 & 0.874 & 1.012 & 1.000 & 1.008 & 1.015 & 0.373 & 0.818 & 0.999 & 1.007 & 0.821 \\
 & RTN & 0.770 & 1.018 & 0.857 & 1.005 & 0.945 & 0.860 & 1.007 & 0.573 & 1.009 & 0.765 & 0.863 & 0.999 & 0.771 & 1.005 & 0.879 & 0.475 & 1.041 & 0.837 & 0.987 & 0.946 \\
 & FP8 & 0.749 & 0.991 & 0.848 & 1.092 & 0.954 & 0.857 & 1.003 & 0.554 & 1.009 & 0.750 & 0.863 & 0.998 & 0.750 & 1.005 & 0.867 & 0.441 & 0.967 & 0.821 & 0.987 & 0.870 \\
 & SmoothQuant & 0.762 & 1.009 & 0.858 & 1.005 & 0.937 & 0.857 & 1.002 & 0.575 & 1.009 & 0.764 & 0.864 & 1.000 & 0.770 & 1.005 & 0.880 & 0.459 & 1.006 & 0.838 & 0.987 & 0.915 \\
\midrule
\multirow{5}{*}{Pruning} & Wanda & 0.756 & 1.000 & 1.001 & 1.000 & 1.001 & 0.597 & 0.699 & 1.000 & 1.000 & 0.699 & 0.864 & 1.000 & 1.002 & 1.000 & 1.001 & 0.465 & 1.020 & 0.994 & 1.000 & 1.017 \\
 & SparseGPT & 0.756 & 1.000 & 1.001 & 1.000 & 1.000 & 0.875 & 1.025 & 1.000 & 1.000 & 1.025 & 0.864 & 1.000 & 1.000 & 1.000 & 1.000 & 0.525 & 1.151 & 0.993 & 1.000 & 1.147 \\
 & Depth pruning & 0.334 & 0.441 & 1.171 & 1.032 & 0.485 & 0.340 & 0.398 & 1.231 & 1.199 & 0.483 & 0.445 & 0.515 & 1.240 & 1.051 & 0.588 & 0.359 & 0.786 & 1.267 & 1.085 & 0.922 \\
 & Width pruning & 0.702 & 0.929 & 0.973 & 1.002 & 0.917 & 0.783 & 0.916 & 0.908 & 1.033 & 0.888 & 0.768 & 0.889 & 0.954 & 1.003 & 0.870 & 0.407 & 0.892 & 0.972 & 1.002 & 0.880 \\
 & Probe Pruning & 0.418 & 0.553 & 0.955 & 1.000 & 0.541 & 0.346 & 0.405 & 0.837 & 0.973 & 0.366 & 0.500 & 0.578 & 0.926 & 1.000 & 0.556 & 0.414 & 0.907 & 0.949 & 1.000 & 0.884 \\
\midrule
Token reduction & Token pruning & 0.742 & 0.982 & \textbf{1.423} & 1.131 & \textbf{1.246} & 0.832 & 0.973 & \textbf{1.505} & 1.292 & \textbf{1.358} & 0.846 & 0.979 & \textbf{1.751} & 1.139 & \textbf{1.383} & 0.466 & 1.021 & \textbf{1.800} & 1.173 & \textbf{1.484} \\
\midrule
\multirow{2}{*}{Vocabulary} & Vocab trim & 0.742 & 0.982 & 0.990 & 1.005 & 0.979 & 0.849 & 0.994 & 0.993 & 1.037 & 1.009 & 0.863 & 0.999 & 1.000 & 1.006 & 1.002 & 0.453 & 0.994 & 1.000 & 1.004 & 0.996 \\
 & VocabTailor & 0.756 & 1.000 & 0.996 & 1.006 & 1.001 & 0.852 & 0.997 & 0.980 & 1.068 & 1.020 & 0.864 & 1.000 & 0.992 & 1.007 & 0.999 & 0.456 & 1.000 & 0.995 & 1.005 & 1.000 \\
\midrule
\multirow{4}{*}{KV cache} & KV static & 0.756 & 1.000 & 0.587 & 1.000 & 0.766 & 0.854 & 1.000 & 0.832 & 1.000 & 0.912 & 0.864 & 1.000 & 0.597 & 1.000 & 0.772 & 0.456 & 1.000 & 0.670 & 1.000 & 0.818 \\
 & KV quantized & 0.755 & 0.999 & 0.749 & 1.134 & 0.921 & 0.854 & 1.000 & 0.882 & 1.545 & 1.167 & 0.864 & 1.000 & 0.947 & 1.142 & 1.040 & 0.456 & 1.000 & 0.956 & 1.177 & 1.061 \\
 & KV offloaded & 0.755 & 0.999 & 0.719 & \textbf{1.143} & 0.906 & 0.854 & 1.000 & 0.780 & \textbf{1.920} & 1.224 & 0.864 & 1.000 & 0.795 & \textbf{1.350} & 1.036 & 0.456 & 1.000 & 0.895 & \textbf{1.384} & 1.113 \\
 & KV TurboQuant & 0.437 & 0.578 & 0.684 & 0.994 & 0.477 & 0.358 & 0.418 & 0.367 & 0.457 & 0.171 & 0.442 & 0.512 & 0.561 & 0.911 & 0.366 & 0.441 & 0.967 & 0.586 & 1.027 & 0.750 \\
\bottomrule
\end{tabular}}

\caption{
Inference efficiency per benchmark on the Qwen3-0.6B LoRA fine-tune, evaluated under every inference method on all four benchmarks.
Standard inference is the unmodified checkpoint and defines
$Q=S=M=\text{InferAVUE}=1$ on each benchmark; every other method is measured
against it. $Q$ denotes F1 retention, $T$ speed-up, and $M$ memory saving.
Values above 1 for $T$ and $M$ indicate lower latency and lower device memory,
respectively.
Best $T$, $M$ and InferAVUE per benchmark in bold.
}
\label{tab:inference-efficiency-qwen306b}
\end{table*}

\begin{table*}[t]
\centering
\small
\resizebox{\textwidth}{!}{
\begin{tabular}{llrrrrrrrrrrrrrrrrrrrr}
\toprule
 &  & \multicolumn{5}{c}{\textbf{AVShift}} & \multicolumn{5}{c}{\textbf{CrossNews}} & \multicolumn{5}{c}{\textbf{GerAV}} & \multicolumn{5}{c}{\textbf{PAN2020}} \\
\cmidrule(lr){3-7} \cmidrule(lr){8-12} \cmidrule(lr){13-17} \cmidrule(lr){18-22}
\textbf{Type} & \textbf{Method} & \textbf{F1} & $Q$ & $T$ & $M$ & \textbf{InferAVUE} & \textbf{F1} & $Q$ & $T$ & $M$ & \textbf{InferAVUE} & \textbf{F1} & $Q$ & $T$ & $M$ & \textbf{InferAVUE} & \textbf{F1} & $Q$ & $T$ & $M$ & \textbf{InferAVUE} \\
\midrule
Reference & Standard inference & 0.816 & 1.000 & 1.000 & 1.000 & 1.000 & 0.883 & 1.000 & 1.000 & 1.000 & 1.000 & 0.906 & 1.000 & 1.000 & 1.000 & 1.000 & 0.932 & 1.000 & 1.000 & 1.000 & 1.000 \\
\midrule
\multirow{5}{*}{Quantization} & GPTQ & 0.811 & 0.993 & 1.003 & 1.043 & 1.016 & 0.879 & 0.995 & 1.000 & \textbf{1.297} & 1.133 & 0.907 & 1.001 & 1.000 & 1.045 & 1.024 & 0.921 & 0.989 & 1.003 & \textbf{1.053} & 1.016 \\
 & AWQ & 0.806 & 0.987 & 1.003 & 1.043 & 1.010 & 0.865 & 0.979 & 1.003 & \textbf{1.297} & 1.117 & 0.903 & 0.997 & 1.001 & 1.045 & 1.020 & 0.890 & 0.955 & 1.004 & \textbf{1.053} & 0.982 \\
 & RTN & 0.809 & 0.991 & 0.808 & 1.043 & 0.910 & 0.884 & 1.001 & 0.566 & 1.119 & 0.796 & 0.909 & 1.003 & 0.723 & 1.138 & 0.910 & 0.928 & 0.996 & 0.778 & 1.035 & 0.894 \\
 & FP8 & 0.811 & 0.993 & 0.786 & 1.029 & 0.894 & 0.880 & 0.997 & 0.538 & 1.119 & 0.773 & 0.908 & 1.002 & 0.682 & 1.047 & 0.847 & 0.926 & 0.994 & 0.756 & 0.983 & 0.857 \\
 & SmoothQuant & 0.807 & 0.989 & 0.808 & 1.043 & 0.908 & 0.880 & 0.997 & 0.566 & 1.119 & 0.793 & 0.909 & 1.004 & 0.723 & 1.138 & 0.910 & 0.933 & 1.002 & 0.780 & 1.035 & 0.900 \\
\midrule
\multirow{5}{*}{Pruning} & Wanda & 0.661 & 0.811 & 1.008 & 1.000 & 0.814 & 0.816 & 0.924 & 1.017 & 1.000 & 0.932 & 0.821 & 0.906 & 1.006 & 1.000 & 0.909 & 0.774 & 0.831 & 1.012 & 1.000 & 0.836 \\
 & SparseGPT & 0.775 & 0.950 & 1.007 & 1.000 & 0.954 & 0.840 & 0.952 & 1.007 & 1.000 & 0.955 & 0.881 & 0.972 & 1.008 & 1.000 & 0.976 & 0.810 & 0.870 & 1.012 & 1.000 & 0.875 \\
 & Depth pruning & 0.356 & 0.436 & 1.224 & 1.020 & 0.487 & 0.473 & 0.536 & 1.260 & 1.206 & 0.661 & 0.829 & 0.915 & 1.236 & 1.026 & 1.030 & 0.372 & 0.399 & 1.268 & 1.030 & 0.456 \\
 & Width pruning & 0.410 & 0.503 & 0.885 & 1.017 & 0.477 & 0.820 & 0.928 & 0.723 & 1.122 & 0.836 & 0.794 & 0.876 & 0.810 & 1.002 & 0.790 & 0.921 & 0.988 & 0.876 & 1.021 & 0.934 \\
 & Probe Pruning & 0.604 & 0.740 & 0.948 & 1.000 & 0.721 & 0.648 & 0.733 & 0.852 & 0.976 & 0.669 & 0.780 & 0.861 & 0.900 & 0.985 & 0.811 & 0.829 & 0.890 & 0.943 & 1.000 & 0.864 \\
\midrule
Token reduction & Token pruning & 0.789 & 0.967 & \textbf{1.767} & \textbf{1.215} & \textbf{1.417} & 0.866 & 0.981 & \textbf{1.531} & 1.122 & \textbf{1.285} & 0.903 & 0.996 & \textbf{1.494} & 1.054 & \textbf{1.250} & 0.907 & 0.974 & \textbf{1.764} & 1.000 & \textbf{1.293} \\
\midrule
\multirow{2}{*}{Vocabulary} & Vocab trim & 0.801 & 0.982 & 1.012 & 1.002 & 0.989 & 0.875 & 0.991 & 0.997 & 1.024 & 1.001 & 0.905 & 0.999 & 0.999 & 1.012 & 1.004 & 0.928 & 0.996 & 1.001 & 1.009 & 1.001 \\
 & VocabTailor & 0.816 & 1.000 & 1.005 & 1.005 & 1.005 & 0.883 & 1.000 & 0.974 & 1.058 & 1.015 & 0.906 & 1.000 & 0.988 & 1.014 & 1.001 & 0.932 & 1.000 & 0.992 & 1.014 & 1.003 \\
\midrule
\multirow{4}{*}{KV cache} & KV static & 0.816 & 1.000 & 0.548 & 1.000 & 0.740 & 0.883 & 1.000 & 0.909 & 1.000 & 0.953 & 0.906 & 1.000 & 0.627 & 1.000 & 0.792 & 0.932 & 1.000 & 0.694 & 1.000 & 0.833 \\
 & KV quantized & 0.816 & 1.000 & 0.916 & 1.063 & 0.987 & 0.883 & 1.000 & 0.938 & 1.142 & 1.035 & 0.906 & 1.000 & 0.844 & 1.056 & 0.944 & 0.932 & 1.000 & 0.976 & 0.994 & 0.985 \\
 & KV offloaded & 0.816 & 1.000 & 0.950 & 0.990 & 0.970 & 0.883 & 1.000 & 0.898 & 1.200 & 1.038 & 0.906 & 1.000 & 0.797 & \textbf{1.204} & 0.979 & 0.932 & 1.000 & 0.934 & 0.951 & 0.942 \\
 & KV TurboQuant & 0.799 & 0.979 & 0.911 & 1.032 & 0.949 & 0.868 & 0.982 & 0.541 & 0.743 & 0.623 & 0.898 & 0.991 & 0.652 & 1.016 & 0.806 & 0.921 & 0.988 & 0.693 & 0.833 & 0.751 \\
\bottomrule
\end{tabular}}

\caption{
Inference efficiency per benchmark on the Llama-3.2-3B LoRA fine-tune, evaluated under every inference method on all four benchmarks.
Standard inference is the unmodified checkpoint and defines
$Q=S=M=\text{InferAVUE}=1$ on each benchmark; every other method is measured
against it. $Q$ denotes F1 retention, $T$ speed-up, and $M$ memory saving.
Values above 1 for $T$ and $M$ indicate lower latency and lower device memory,
respectively.
Best $T$, $M$ and InferAVUE per benchmark in bold.
}
\label{tab:inference-efficiency-llama323b}
\end{table*}

\begin{table*}[t]
\centering
\small
\resizebox{\textwidth}{!}{
\begin{tabular}{llrrrrrrrrrrrrrrrrrrrr}
\toprule
 &  & \multicolumn{5}{c}{\textbf{AVShift}} & \multicolumn{5}{c}{\textbf{CrossNews}} & \multicolumn{5}{c}{\textbf{GerAV}} & \multicolumn{5}{c}{\textbf{PAN2020}} \\
\cmidrule(lr){3-7} \cmidrule(lr){8-12} \cmidrule(lr){13-17} \cmidrule(lr){18-22}
\textbf{Type} & \textbf{Method} & \textbf{F1} & $Q$ & $T$ & $M$ & \textbf{InferAVUE} & \textbf{F1} & $Q$ & $T$ & $M$ & \textbf{InferAVUE} & \textbf{F1} & $Q$ & $T$ & $M$ & \textbf{InferAVUE} & \textbf{F1} & $Q$ & $T$ & $M$ & \textbf{InferAVUE} \\
\midrule
Reference & Standard inference & 0.701 & 1.000 & 1.000 & 1.000 & 1.000 & 0.888 & 1.000 & 1.000 & 1.000 & 1.000 & 0.891 & 1.000 & 1.000 & 1.000 & 1.000 & 0.810 & 1.000 & 1.000 & 1.000 & 1.000 \\
\midrule
\multirow{5}{*}{Quantization} & GPTQ & 0.686 & 0.980 & 1.000 & 1.016 & 0.987 & 0.878 & 0.989 & 1.000 & \textbf{1.228} & 1.096 & 0.888 & 0.997 & 1.001 & 1.019 & 1.007 & 0.784 & 0.967 & 1.001 & 1.017 & 0.976 \\
 & AWQ & 0.727 & 1.037 & 1.000 & 1.016 & 1.046 & 0.886 & 0.998 & 1.000 & \textbf{1.228} & 1.105 & 0.890 & 0.999 & 1.000 & 1.019 & 1.008 & 0.834 & 1.029 & 1.001 & 1.017 & 1.038 \\
 & RTN & 0.707 & 1.010 & 0.822 & 1.000 & 0.916 & 0.887 & 0.999 & 0.547 & 1.010 & 0.743 & 0.891 & 1.000 & 0.731 & 1.013 & 0.861 & 0.820 & 1.012 & 0.799 & 1.012 & 0.910 \\
 & FP8 & 0.693 & 0.989 & 0.803 & 1.000 & 0.886 & 0.881 & 0.992 & 0.522 & 1.010 & 0.721 & 0.888 & 0.997 & 0.706 & 1.013 & 0.843 & 0.814 & 1.004 & 0.778 & 1.012 & 0.891 \\
 & SmoothQuant & 0.694 & 0.991 & 0.822 & 1.000 & 0.898 & 0.889 & 1.001 & 0.547 & 1.010 & 0.744 & 0.891 & 1.000 & 0.730 & 1.013 & 0.860 & 0.820 & 1.012 & 0.800 & 1.012 & 0.911 \\
\midrule
\multirow{5}{*}{Pruning} & Wanda & 0.412 & 0.589 & 1.003 & 1.000 & 0.590 & 0.634 & 0.714 & 1.016 & 1.000 & 0.719 & 0.811 & 0.910 & 1.005 & 1.000 & 0.912 & 0.419 & 0.517 & 1.006 & 1.000 & 0.519 \\
 & SparseGPT & 0.352 & 0.502 & 1.003 & 1.000 & 0.503 & 0.789 & 0.888 & 1.016 & 1.000 & 0.895 & 0.815 & 0.914 & 1.006 & 1.000 & 0.917 & 0.539 & 0.665 & 1.006 & 1.000 & 0.667 \\
 & Depth pruning & 0.394 & 0.562 & 1.220 & 1.008 & 0.623 & 0.743 & 0.836 & 1.206 & 1.132 & 0.977 & 0.879 & 0.987 & 1.220 & 1.043 & 1.114 & 0.793 & 0.979 & 1.224 & 1.041 & 1.105 \\
 & Width pruning & 0.599 & 0.855 & 0.875 & \textbf{1.075} & 0.830 & 0.606 & 0.682 & 0.754 & 1.135 & 0.631 & 0.791 & 0.887 & 0.853 & 1.008 & 0.823 & 0.820 & 1.013 & 0.901 & 1.008 & 0.965 \\
 & Probe Pruning & 0.341 & 0.487 & 0.913 & 1.067 & 0.480 & 0.706 & 0.795 & 0.832 & 0.945 & 0.705 & 0.796 & 0.893 & 0.919 & 1.000 & 0.856 & 0.503 & 0.621 & 0.942 & 1.000 & 0.603 \\
\midrule
Token reduction & Token pruning & 0.706 & 1.007 & \textbf{1.403} & 1.000 & \textbf{1.193} & 0.892 & 1.004 & \textbf{1.277} & 1.054 & \textbf{1.165} & 0.888 & 0.997 & \textbf{1.379} & 1.080 & \textbf{1.217} & 0.838 & 1.035 & \textbf{1.400} & 1.077 & \textbf{1.271} \\
\midrule
\multirow{2}{*}{Vocabulary} & Vocab trim & 0.696 & 0.994 & 0.997 & 1.008 & 0.997 & 0.881 & 0.992 & 0.992 & 1.038 & 1.007 & 0.886 & 0.994 & 1.001 & 1.010 & 0.999 & 0.812 & 1.002 & 0.999 & 1.006 & 1.004 \\
 & VocabTailor & 0.701 & 1.000 & 0.989 & 1.009 & 0.999 & 0.888 & 1.000 & 0.963 & 1.094 & 1.026 & 0.891 & 1.000 & 0.986 & 1.012 & 0.999 & 0.813 & 1.004 & 0.990 & 1.009 & 1.003 \\
\midrule
\multirow{4}{*}{KV cache} & KV static & 0.701 & 1.000 & 0.506 & 1.067 & 0.735 & 0.888 & 1.000 & 0.838 & 1.000 & 0.915 & 0.891 & 1.000 & 0.594 & 1.000 & 0.771 & 0.810 & 1.000 & 0.666 & 1.000 & 0.816 \\
 & KV quantized & 0.701 & 1.000 & 0.947 & 1.064 & 1.004 & 0.888 & 1.000 & 0.956 & 1.091 & 1.021 & 0.891 & 1.000 & 0.979 & 1.125 & 1.049 & 0.810 & 1.000 & 0.985 & 1.120 & 1.050 \\
 & KV offloaded & 0.701 & 1.000 & 0.944 & 1.067 & 1.004 & 0.888 & 1.000 & 0.928 & 1.122 & 1.020 & 0.891 & 1.000 & 0.954 & \textbf{1.174} & 1.058 & 0.810 & 1.000 & 0.981 & \textbf{1.167} & 1.070 \\
 & KV TurboQuant & 0.732 & 1.045 & 0.840 & 1.052 & 0.982 & 0.869 & 0.978 & 0.642 & 0.824 & 0.711 & 0.873 & 0.980 & 0.727 & 0.933 & 0.807 & 0.829 & 1.023 & 0.789 & 0.878 & 0.852 \\
\bottomrule
\end{tabular}}

\caption{
Inference efficiency per benchmark on the Llama-3.2-1B LoRA fine-tune, evaluated under every inference method on all four benchmarks.
Standard inference is the unmodified checkpoint and defines
$Q=S=M=\text{InferAVUE}=1$ on each benchmark; every other method is measured
against it. $Q$ denotes F1 retention, $T$ speed-up, and $M$ memory saving.
Values above 1 for $T$ and $M$ indicate lower latency and lower device memory,
respectively.
Best $T$, $M$ and InferAVUE per benchmark in bold.
}
\label{tab:inference-efficiency-llama321b}
\end{table*}

\begin{table*}[t]
\centering
\small
\resizebox{\textwidth}{!}{
\begin{tabular}{llrrrrrrrrrrrrrrrrrrrr}
\toprule
 &  & \multicolumn{5}{c}{\textbf{AVShift}} & \multicolumn{5}{c}{\textbf{CrossNews}} & \multicolumn{5}{c}{\textbf{GerAV}} & \multicolumn{5}{c}{\textbf{PAN2020}} \\
\cmidrule(lr){3-7} \cmidrule(lr){8-12} \cmidrule(lr){13-17} \cmidrule(lr){18-22}
\textbf{Type} & \textbf{Method} & \textbf{F1} & $Q$ & $T$ & $M$ & \textbf{InferAVUE} & \textbf{F1} & $Q$ & $T$ & $M$ & \textbf{InferAVUE} & \textbf{F1} & $Q$ & $T$ & $M$ & \textbf{InferAVUE} & \textbf{F1} & $Q$ & $T$ & $M$ & \textbf{InferAVUE} \\
\midrule
Reference & Standard inference & 0.702 & 1.000 & 1.000 & 1.000 & 1.000 & 0.621 & 1.000 & 1.000 & 1.000 & 1.000 & 0.815 & 1.000 & 1.000 & 1.000 & 1.000 & 0.593 & 1.000 & 1.000 & 1.000 & 1.000 \\
\midrule
\multirow{5}{*}{Quantization} & GPTQ & 0.706 & 1.006 & 1.933 & \textbf{1.513} & \textbf{1.721} & 0.634 & 1.020 & 1.296 & \textbf{1.462} & \textbf{1.404} & -- & -- & -- & -- & -- & 0.622 & 1.049 & 1.204 & \textbf{1.513} & \textbf{1.415} \\
 & AWQ & 0.684 & 0.974 & \textbf{1.937} & 1.511 & 1.667 & 0.631 & 1.015 & 1.300 & \textbf{1.462} & 1.400 & -- & -- & -- & -- & -- & 0.556 & 0.937 & 1.209 & \textbf{1.513} & 1.268 \\
 & RTN & -- & -- & -- & -- & -- & -- & -- & -- & -- & -- & -- & -- & -- & -- & -- & 0.568 & 0.958 & 0.774 & 1.283 & 0.955 \\
 & FP8 & -- & -- & -- & -- & -- & -- & -- & -- & -- & -- & -- & -- & -- & -- & -- & 0.585 & 0.987 & 0.744 & 1.284 & 0.965 \\
 & SmoothQuant & -- & -- & -- & -- & -- & -- & -- & -- & -- & -- & -- & -- & -- & -- & -- & 0.584 & 0.986 & 0.782 & 1.283 & 0.988 \\
\midrule
\multirow{5}{*}{Pruning} & Wanda & 0.661 & 0.941 & 0.917 & 1.015 & 0.908 & 0.660 & 1.062 & 0.917 & 1.000 & 1.017 & 0.790 & 0.970 & 1.000 & 0.999 & 0.969 & 0.577 & 0.973 & 0.526 & 0.994 & 0.703 \\
 & SparseGPT & 0.690 & 0.983 & 0.897 & 1.015 & 0.938 & 0.701 & 1.128 & 0.912 & 1.000 & 1.077 & 0.805 & 0.987 & 0.983 & 0.999 & 0.978 & 0.545 & 0.919 & 0.519 & 0.994 & 0.660 \\
 & Depth pruning & 0.508 & 0.724 & 1.034 & 1.107 & 0.775 & 0.486 & 0.782 & 1.235 & 1.228 & 0.964 & 0.455 & 0.558 & 0.795 & \textbf{1.121} & 0.527 & 0.494 & 0.834 & 0.888 & 1.117 & 0.831 \\
 & Width pruning & -- & -- & -- & -- & -- & -- & -- & -- & -- & -- & -- & -- & -- & -- & -- & -- & -- & -- & -- & -- \\
 & Probe Pruning & 0.511 & 0.728 & 1.433 & 1.012 & 0.876 & 0.574 & 0.923 & 0.850 & 0.989 & 0.846 & 0.549 & 0.673 & 0.810 & 0.999 & 0.606 & 0.427 & 0.721 & 0.960 & 1.001 & 0.707 \\
\midrule
Token reduction & Token pruning & 0.565 & 0.805 & 1.766 & 1.021 & 1.081 & 0.605 & 0.974 & \textbf{1.797} & 1.045 & 1.335 & 0.571 & 0.700 & \textbf{1.181} & 1.010 & 0.764 & 0.571 & 0.962 & \textbf{1.510} & 0.995 & 1.180 \\
\midrule
\multirow{2}{*}{Vocabulary} & Vocab trim & 0.709 & 1.009 & 1.130 & 1.042 & 1.095 & 0.644 & 1.037 & 0.991 & 1.031 & 1.048 & 0.814 & 0.999 & 0.975 & 1.006 & 0.989 & 0.589 & 0.994 & 0.718 & 1.028 & 0.854 \\
 & VocabTailor & 0.702 & 1.000 & 1.118 & 1.044 & 1.080 & 0.621 & 1.000 & 0.987 & 1.038 & 1.012 & 0.815 & 1.000 & 0.983 & 1.014 & \textbf{0.998} & 0.593 & 1.000 & 0.709 & 1.024 & 0.852 \\
\midrule
\multirow{4}{*}{KV cache} & KV static & -- & -- & -- & -- & -- & -- & -- & -- & -- & -- & -- & -- & -- & -- & -- & 0.594 & 1.002 & 1.150 & 0.991 & 1.070 \\
 & KV quantized & -- & -- & -- & -- & -- & -- & -- & -- & -- & -- & -- & -- & -- & -- & -- & 0.594 & 1.002 & 1.137 & 1.006 & 1.072 \\
 & KV offloaded & -- & -- & -- & -- & -- & -- & -- & -- & -- & -- & -- & -- & -- & -- & -- & -- & -- & -- & -- & -- \\
 & KV TurboQuant & 0.713 & 1.015 & 1.295 & 1.000 & 1.155 & 0.706 & 1.136 & 0.713 & 0.935 & 0.928 & 0.797 & 0.977 & 0.802 & 1.002 & 0.876 & 0.533 & 0.899 & 0.806 & 0.991 & 0.803 \\
\bottomrule
\end{tabular}}

\caption{
Inference efficiency per benchmark on Qwen3-32B zero-shot (not fine-tuned), evaluated under every inference method on all four benchmarks.
Standard inference is the unmodified checkpoint and defines
$Q=S=M=\text{InferAVUE}=1$ on each benchmark; every other method is measured
against it. $Q$ denotes F1 retention, $T$ speed-up, and $M$ memory saving.
Values above 1 for $T$ and $M$ indicate lower latency and lower device memory,
respectively. Where F1, $Q$, $T$ and $M$ are all --, the model could not complete inference with that method on that benchmark.
Best $T$, $M$ and InferAVUE per benchmark in bold.
}
\label{tab:inference-efficiency-qwen332b-zeroshot}
\end{table*}

\begin{table*}[t]
\centering
\small
\resizebox{\textwidth}{!}{
\begin{tabular}{llrrrrrrrrrrrrrrrrrrrr}
\toprule
 &  & \multicolumn{5}{c}{\textbf{AVShift}} & \multicolumn{5}{c}{\textbf{CrossNews}} & \multicolumn{5}{c}{\textbf{GerAV}} & \multicolumn{5}{c}{\textbf{PAN2020}} \\
\cmidrule(lr){3-7} \cmidrule(lr){8-12} \cmidrule(lr){13-17} \cmidrule(lr){18-22}
\textbf{Type} & \textbf{Method} & \textbf{F1} & $Q$ & $T$ & $M$ & \textbf{InferAVUE} & \textbf{F1} & $Q$ & $T$ & $M$ & \textbf{InferAVUE} & \textbf{F1} & $Q$ & $T$ & $M$ & \textbf{InferAVUE} & \textbf{F1} & $Q$ & $T$ & $M$ & \textbf{InferAVUE} \\
\midrule
Reference & Standard inference & 0.339 & 1.000 & 1.000 & 1.000 & 1.000 & 0.338 & 1.000 & 1.000 & 1.000 & 1.000 & 0.391 & 1.000 & 1.000 & 1.000 & 1.000 & 0.313 & 1.000 & 1.000 & 1.000 & 1.000 \\
\midrule
\multirow{5}{*}{Quantization} & GPTQ & 0.338 & 0.999 & 0.770 & 1.367 & 1.026 & 0.334 & 0.988 & 0.917 & \textbf{1.432} & 1.133 & 0.400 & 1.024 & 1.183 & \textbf{1.350} & \textbf{1.294} & 0.313 & 0.999 & 1.002 & 1.400 & 1.184 \\
 & AWQ & 0.344 & 1.016 & 0.756 & \textbf{1.391} & 1.043 & 0.336 & 0.994 & 0.910 & \textbf{1.432} & 1.135 & 0.395 & 1.009 & 1.170 & \textbf{1.350} & 1.268 & 0.313 & 0.999 & 0.993 & \textbf{1.421} & 1.187 \\
 & RTN & 0.335 & 0.989 & 0.616 & 1.173 & 0.841 & 0.350 & 1.036 & 0.603 & 1.227 & 0.890 & 0.355 & 0.908 & 0.753 & 1.169 & 0.852 & 0.313 & 1.000 & 0.817 & 1.195 & 0.988 \\
 & FP8 & 0.338 & 0.998 & 0.595 & 1.198 & 0.843 & 0.335 & 0.991 & 0.568 & 1.227 & 0.827 & 0.389 & 0.995 & 0.728 & 1.165 & 0.917 & 0.313 & 1.000 & 0.795 & 1.187 & 0.971 \\
 & SmoothQuant & 0.344 & 1.017 & 0.607 & 1.173 & 0.859 & 0.376 & 1.111 & 0.597 & 1.227 & 0.950 & 0.375 & 0.960 & 0.750 & 1.169 & 0.899 & 0.328 & 1.047 & 0.807 & 1.195 & 1.028 \\
\midrule
\multirow{5}{*}{Pruning} & Wanda & 0.484 & 1.430 & 0.769 & 1.000 & \textbf{1.254} & 0.364 & 1.076 & 0.924 & 1.000 & 1.034 & 0.386 & 0.986 & 1.170 & 0.963 & 1.047 & 0.352 & 1.124 & 1.001 & 1.000 & 1.125 \\
 & SparseGPT & 0.337 & 0.996 & \textbf{0.782} & 1.000 & 0.881 & 0.369 & 1.091 & 0.931 & 1.000 & 1.053 & 0.374 & 0.957 & \textbf{1.188} & 0.963 & 1.023 & 0.314 & 1.003 & 1.018 & 1.000 & 1.012 \\
 & Depth pruning & -- & -- & -- & -- & -- & 0.496 & 1.466 & \textbf{1.157} & 1.222 & \textbf{1.743} & -- & -- & -- & -- & -- & 0.495 & 1.581 & 1.719 & 1.085 & 2.158 \\
 & Width pruning & -- & -- & -- & -- & -- & -- & -- & -- & -- & -- & -- & -- & -- & -- & -- & 0.494 & 1.578 & 1.374 & 1.043 & 1.890 \\
 & Probe Pruning & -- & -- & -- & -- & -- & -- & -- & -- & -- & -- & -- & -- & -- & -- & -- & 0.500 & 1.596 & 1.970 & 1.005 & \textbf{2.245} \\
\midrule
Token reduction & Token pruning & -- & -- & -- & -- & -- & -- & -- & -- & -- & -- & -- & -- & -- & -- & -- & -- & -- & -- & -- & -- \\
\midrule
\multirow{2}{*}{Vocabulary} & Vocab trim & 0.339 & 1.001 & 0.742 & 1.039 & 0.879 & 0.337 & 0.997 & 0.909 & 1.047 & 0.973 & 0.380 & 0.973 & 1.158 & 1.000 & 1.046 & 0.313 & 1.000 & 0.979 & 1.032 & 1.005 \\
 & VocabTailor & 0.339 & 1.002 & 0.741 & 1.044 & 0.881 & 0.340 & 1.004 & 0.904 & 1.056 & 0.981 & 0.392 & 1.002 & 0.820 & 1.000 & 0.907 & 0.313 & 1.000 & 0.985 & 1.049 & 1.016 \\
\midrule
\multirow{4}{*}{KV cache} & KV static & -- & -- & -- & -- & -- & -- & -- & -- & -- & -- & -- & -- & -- & -- & -- & 0.313 & 1.000 & \textbf{2.218} & 0.988 & 1.481 \\
 & KV quantized & -- & -- & -- & -- & -- & -- & -- & -- & -- & -- & -- & -- & -- & -- & -- & 0.313 & 1.000 & 0.982 & 1.040 & 1.011 \\
 & KV offloaded & -- & -- & -- & -- & -- & -- & -- & -- & -- & -- & -- & -- & -- & -- & -- & 0.313 & 1.000 & 2.100 & 1.031 & 1.471 \\
 & KV TurboQuant & 0.336 & 0.992 & 0.762 & 0.970 & 0.853 & 0.336 & 0.994 & 0.648 & 0.910 & 0.763 & 0.375 & 0.959 & 0.933 & 0.965 & 0.910 & 0.313 & 1.000 & 0.859 & 0.993 & 0.923 \\
\bottomrule
\end{tabular}}

\caption{
Inference efficiency per benchmark on EuroLLM-22B zero-shot (not fine-tuned), evaluated under every inference method on all four benchmarks.
Standard inference is the unmodified checkpoint and defines
$Q=S=M=\text{InferAVUE}=1$ on each benchmark; every other method is measured
against it. $Q$ denotes F1 retention, $T$ speed-up, and $M$ memory saving.
Values above 1 for $T$ and $M$ indicate lower latency and lower device memory,
respectively. Where F1, $Q$, $T$ and $M$ are all --, the model could not complete inference with that method on that benchmark.
Best $T$, $M$ and InferAVUE per benchmark in bold.
}
\label{tab:inference-efficiency-eurollm22b-zeroshot}
\end{table*}

\begin{table*}[t]
\centering
\small
\resizebox{\textwidth}{!}{
\begin{tabular}{llrrrrrrrrrrrrrrrrrrrr}
\toprule
 &  & \multicolumn{5}{c}{\textbf{AVShift}} & \multicolumn{5}{c}{\textbf{CrossNews}} & \multicolumn{5}{c}{\textbf{GerAV}} & \multicolumn{5}{c}{\textbf{PAN2020}} \\
\cmidrule(lr){3-7} \cmidrule(lr){8-12} \cmidrule(lr){13-17} \cmidrule(lr){18-22}
\textbf{Type} & \textbf{Method} & \textbf{F1} & $Q$ & $T$ & $M$ & \textbf{InferAVUE} & \textbf{F1} & $Q$ & $T$ & $M$ & \textbf{InferAVUE} & \textbf{F1} & $Q$ & $T$ & $M$ & \textbf{InferAVUE} & \textbf{F1} & $Q$ & $T$ & $M$ & \textbf{InferAVUE} \\
\midrule
Reference & Standard inference & 0.359 & 1.000 & 1.000 & 1.000 & 1.000 & 0.339 & 1.000 & 1.000 & 1.000 & 1.000 & 0.362 & 1.000 & 1.000 & 1.000 & 1.000 & 0.318 & 1.000 & 1.000 & 1.000 & 1.000 \\
\midrule
\multirow{5}{*}{Quantization} & GPTQ & -- & -- & -- & -- & -- & -- & -- & -- & -- & -- & -- & -- & -- & -- & -- & 0.431 & 1.358 & 1.782 & 1.072 & 1.877 \\
 & AWQ & -- & -- & -- & -- & -- & -- & -- & -- & -- & -- & -- & -- & -- & -- & -- & 0.446 & 1.406 & 1.750 & 1.072 & \textbf{1.926} \\
 & RTN & -- & -- & -- & -- & -- & -- & -- & -- & -- & -- & -- & -- & -- & -- & -- & 0.395 & 1.244 & 1.043 & 1.046 & 1.299 \\
 & FP8 & -- & -- & -- & -- & -- & -- & -- & -- & -- & -- & -- & -- & -- & -- & -- & 0.389 & 1.225 & 0.978 & 1.007 & 1.215 \\
 & SmoothQuant & -- & -- & -- & -- & -- & -- & -- & -- & -- & -- & -- & -- & -- & -- & -- & 0.352 & 1.108 & 1.054 & 1.046 & 1.163 \\
\midrule
\multirow{5}{*}{Pruning} & Wanda & 0.510 & 1.418 & 0.358 & 1.019 & 0.856 & 0.551 & 1.628 & 0.697 & 0.999 & 1.358 & 0.543 & 1.500 & 0.676 & 1.025 & 1.248 & 0.471 & 1.483 & 0.730 & 1.049 & 1.298 \\
 & SparseGPT & 0.511 & 1.422 & 0.352 & 1.019 & 0.851 & 0.439 & 1.296 & 0.686 & 0.999 & 1.073 & 0.524 & 1.447 & 0.663 & 1.025 & 1.193 & 0.510 & 1.608 & 0.717 & 1.049 & 1.394 \\
 & Depth pruning & 0.333 & 0.927 & 0.583 & \textbf{1.071} & 0.733 & 0.333 & 0.984 & 0.915 & \textbf{1.186} & 1.025 & 0.333 & 0.920 & 0.699 & \textbf{1.068} & 0.795 & 0.313 & 0.987 & 1.171 & 1.041 & 1.089 \\
 & Width pruning & 0.342 & 0.952 & 0.232 & 0.982 & 0.455 & 0.334 & 0.986 & 0.281 & 1.137 & 0.557 & 0.369 & 1.020 & 0.247 & 1.057 & 0.522 & 0.400 & 1.259 & 0.526 & 0.972 & 0.900 \\
 & Probe Pruning & 0.364 & 1.014 & 0.440 & 0.990 & 0.669 & 0.504 & 1.490 & 0.626 & 0.982 & 1.168 & 0.464 & 1.281 & 0.665 & 1.036 & 1.063 & 0.362 & 1.142 & 0.924 & 0.982 & 1.088 \\
\midrule
Token reduction & Token pruning & 0.493 & 1.371 & \textbf{0.825} & 1.052 & \textbf{1.278} & 0.487 & 1.439 & \textbf{1.185} & 1.087 & \textbf{1.633} & 0.517 & 1.428 & \textbf{0.984} & 1.009 & \textbf{1.423} & 0.372 & 1.171 & \textbf{1.910} & 1.091 & 1.691 \\
\midrule
\multirow{2}{*}{Vocabulary} & Vocab trim & 0.355 & 0.986 & 0.479 & 1.042 & 0.697 & 0.337 & 0.996 & 0.736 & 1.071 & 0.884 & 0.358 & 0.987 & 0.765 & 1.041 & 0.881 & 0.317 & 0.997 & 1.002 & 0.984 & 0.990 \\
 & VocabTailor & 0.359 & 0.998 & 0.474 & 1.046 & 0.703 & 0.338 & 0.999 & 0.729 & 1.085 & 0.888 & 0.360 & 0.993 & 0.756 & 1.045 & 0.883 & 0.317 & 1.000 & 0.991 & 0.988 & 0.989 \\
\midrule
\multirow{4}{*}{KV cache} & KV static & -- & -- & -- & -- & -- & -- & -- & -- & -- & -- & -- & -- & -- & -- & -- & 0.318 & 1.000 & 0.503 & 1.000 & 0.709 \\
 & KV quantized & -- & -- & -- & -- & -- & -- & -- & -- & -- & -- & -- & -- & -- & -- & -- & 0.317 & 0.998 & 0.949 & 1.137 & 1.037 \\
 & KV offloaded & -- & -- & -- & -- & -- & -- & -- & -- & -- & -- & -- & -- & -- & -- & -- & 0.318 & 1.001 & 1.605 & \textbf{1.161} & 1.367 \\
 & KV TurboQuant & 0.363 & 1.010 & 0.360 & 0.980 & 0.600 & 0.338 & 0.998 & 0.432 & 0.835 & 0.599 & 0.378 & 1.042 & 0.491 & 1.044 & 0.747 & 0.317 & 0.997 & 0.582 & 0.976 & 0.751 \\
\bottomrule
\end{tabular}}

\caption{
Inference efficiency per benchmark on EuroLLM-9B zero-shot (not fine-tuned), evaluated under every inference method on all four benchmarks.
Standard inference is the unmodified checkpoint and defines
$Q=S=M=\text{InferAVUE}=1$ on each benchmark; every other method is measured
against it. $Q$ denotes F1 retention, $T$ speed-up, and $M$ memory saving.
Values above 1 for $T$ and $M$ indicate lower latency and lower device memory,
respectively. Values above 1 mean the method pays off. Where F1, $Q$, $T$ and $M$ are all --, the model could not complete inference with that method on that benchmark.
Best $T$, $M$ and InferAVUE per benchmark in bold.
}
\label{tab:inference-efficiency-eurollm9b-zeroshot}
\end{table*}

\begin{table*}[t]
\centering
\small
\resizebox{\textwidth}{!}{
\begin{tabular}{llrrrrrrrrrrrrrrrrrrrr}
\toprule
 &  & \multicolumn{5}{c}{\textbf{AVShift}} & \multicolumn{5}{c}{\textbf{CrossNews}} & \multicolumn{5}{c}{\textbf{GerAV}} & \multicolumn{5}{c}{\textbf{PAN2020}} \\
\cmidrule(lr){3-7} \cmidrule(lr){8-12} \cmidrule(lr){13-17} \cmidrule(lr){18-22}
\textbf{Type} & \textbf{Method} & \textbf{F1} & $Q$ & $T$ & $M$ & \textbf{InferAVUE} & \textbf{F1} & $Q$ & $T$ & $M$ & \textbf{InferAVUE} & \textbf{F1} & $Q$ & $T$ & $M$ & \textbf{InferAVUE} & \textbf{F1} & $Q$ & $T$ & $M$ & \textbf{InferAVUE} \\
\midrule
Reference & Standard inference & 0.571 & 1.000 & 1.000 & 1.000 & 1.000 & 0.382 & 1.000 & 1.000 & 1.000 & 1.000 & 0.636 & 1.000 & 1.000 & 1.000 & 1.000 & 0.524 & 1.000 & 1.000 & 1.000 & 1.000 \\
\midrule
\multirow{5}{*}{Quantization} & GPTQ & -- & -- & -- & -- & -- & -- & -- & -- & -- & -- & -- & -- & -- & -- & -- & 0.495 & 0.944 & 1.684 & 1.093 & \textbf{1.281} \\
 & AWQ & 0.517 & 0.906 & 0.725 & 0.992 & 0.768 & 0.365 & 0.957 & 0.941 & \textbf{1.356} & 1.082 & 0.635 & 0.998 & 0.865 & 1.080 & 0.965 & 0.495 & 0.945 & 0.732 & \textbf{1.149} & 0.867 \\
 & RTN & 0.568 & 0.994 & 0.688 & \textbf{1.087} & 0.860 & 0.403 & 1.056 & 0.570 & 1.161 & 0.859 & 0.642 & 1.010 & 0.578 & 1.110 & 0.809 & 0.518 & 0.988 & 0.577 & 0.986 & 0.745 \\
 & FP8 & 0.558 & 0.977 & 0.667 & \textbf{1.087} & 0.833 & 0.391 & 1.025 & 0.539 & 1.161 & 0.811 & 0.630 & 0.990 & 0.554 & \textbf{1.154} & 0.792 & 0.538 & 1.026 & 0.559 & 1.008 & 0.771 \\
 & SmoothQuant & 0.558 & 0.978 & 0.682 & \textbf{1.087} & 0.843 & 0.384 & 1.006 & 0.564 & 1.161 & 0.815 & 0.642 & 1.010 & 0.572 & 1.096 & 0.800 & 0.527 & 1.006 & 0.570 & 0.986 & 0.754 \\
\midrule
\multirow{5}{*}{Pruning} & Wanda & 0.550 & 0.964 & 0.739 & 0.908 & 0.790 & 0.632 & 1.657 & 0.952 & 1.000 & 1.616 & 0.548 & 0.863 & 0.867 & 0.974 & 0.793 & 0.366 & 0.698 & 0.739 & 1.032 & 0.609 \\
 & SparseGPT & 0.409 & 0.717 & 0.748 & 0.908 & 0.591 & 0.365 & 0.957 & 0.960 & 1.000 & 0.938 & 0.563 & 0.885 & 0.878 & 0.974 & 0.819 & 0.484 & 0.925 & 0.747 & 1.032 & 0.811 \\
 & Depth pruning & 0.365 & 0.640 & 1.220 & 1.054 & 0.725 & 0.633 & 1.659 & 1.235 & 1.178 & \textbf{2.001} & 0.428 & 0.672 & 1.149 & 1.054 & 0.740 & 0.366 & 0.698 & 1.222 & 1.053 & 0.792 \\
 & Width pruning & 0.521 & 0.913 & 0.509 & 1.010 & 0.654 & 0.487 & 1.276 & 0.375 & 1.146 & 0.836 & 0.509 & 0.801 & 0.418 & 0.925 & 0.498 & 0.321 & 0.612 & 0.495 & 1.046 & 0.440 \\
 & Probe Pruning & 0.525 & 0.920 & 0.933 & 0.947 & 0.865 & 0.534 & 1.401 & 0.863 & 0.980 & 1.289 & 0.488 & 0.768 & 0.866 & 0.970 & 0.704 & 0.336 & 0.641 & 0.914 & 0.954 & 0.599 \\
\midrule
Token reduction & Token pruning & 0.533 & 0.934 & \textbf{1.758} & 1.000 & \textbf{1.239} & 0.592 & 1.552 & \textbf{1.519} & 1.070 & 1.978 & 0.602 & 0.947 & \textbf{1.218} & 1.092 & \textbf{1.092} & 0.387 & 0.738 & \textbf{1.733} & 1.000 & 0.971 \\
\midrule
\multirow{2}{*}{Vocabulary} & Vocab trim & 0.568 & 0.995 & 0.996 & 0.991 & 0.989 & 0.393 & 1.030 & 1.017 & 1.073 & 1.076 & 0.632 & 0.993 & 0.996 & 1.012 & 0.997 & 0.516 & 0.985 & 1.002 & 1.030 & 1.001 \\
 & VocabTailor & 0.571 & 1.000 & 0.983 & 0.994 & 0.989 & 0.382 & 1.000 & 0.993 & 1.097 & 1.043 & 0.636 & 1.000 & 0.979 & 1.016 & 0.997 & 0.522 & 0.996 & 0.990 & 1.036 & 1.009 \\
\midrule
\multirow{4}{*}{KV cache} & KV static & -- & -- & -- & -- & -- & -- & -- & -- & -- & -- & -- & -- & -- & -- & -- & 0.524 & 1.000 & 1.606 & 0.924 & 1.219 \\
 & KV quantized & -- & -- & -- & -- & -- & -- & -- & -- & -- & -- & -- & -- & -- & -- & -- & 0.524 & 1.000 & 0.972 & 1.000 & 0.986 \\
 & KV offloaded & -- & -- & -- & -- & -- & -- & -- & -- & -- & -- & -- & -- & -- & -- & -- & -- & -- & -- & -- & -- \\
 & KV TurboQuant & 0.533 & 0.935 & 0.776 & 0.997 & 0.822 & 0.443 & 1.160 & 0.611 & 0.870 & 0.846 & 0.619 & 0.973 & 0.872 & 1.004 & 0.911 & 0.520 & 0.993 & 0.748 & 0.931 & 0.829 \\
\bottomrule
\end{tabular}}

\caption{
Inference efficiency per benchmark on Llama-3.1-8B zero-shot (not fine-tuned), evaluated under every inference method on all four benchmarks.
Standard inference is the unmodified checkpoint and defines
$Q=S=M=\text{InferAVUE}=1$ on each benchmark; every other method is measured
against it. $Q$ denotes F1 retention, $T$ speed-up, and $M$ memory saving.
Values above 1 for $T$ and $M$ indicate lower latency and lower device memory,
respectively. Where F1, $Q$, $T$ and $M$ are all --, the model could not complete inference with that method on that benchmark.
Best $T$, $M$ and InferAVUE per benchmark in bold.
}
\label{tab:inference-efficiency-llama318b-zeroshot}
\end{table*}

\begin{table*}[t]
\centering
\small
\resizebox{\textwidth}{!}{
\begin{tabular}{llrrrrrrrrrrrrrrrrrrrr}
\toprule
 &  & \multicolumn{5}{c}{\textbf{AVShift}} & \multicolumn{5}{c}{\textbf{CrossNews}} & \multicolumn{5}{c}{\textbf{GerAV}} & \multicolumn{5}{c}{\textbf{PAN2020}} \\
\cmidrule(lr){3-7} \cmidrule(lr){8-12} \cmidrule(lr){13-17} \cmidrule(lr){18-22}
\textbf{Type} & \textbf{Method} & \textbf{F1} & $Q$ & $T$ & $M$ & \textbf{InferAVUE} & \textbf{F1} & $Q$ & $T$ & $M$ & \textbf{InferAVUE} & \textbf{F1} & $Q$ & $T$ & $M$ & \textbf{InferAVUE} & \textbf{F1} & $Q$ & $T$ & $M$ & \textbf{InferAVUE} \\
\midrule
Reference & Standard inference & 0.399 & 1.000 & 1.000 & 1.000 & 1.000 & 0.380 & 1.000 & 1.000 & 1.000 & 1.000 & 0.548 & 1.000 & 1.000 & 1.000 & 1.000 & 0.463 & 1.000 & 1.000 & 1.000 & 1.000 \\
\midrule
\multirow{5}{*}{Quantization} & GPTQ & 0.452 & 1.134 & 1.743 & 1.208 & 1.645 & 0.417 & 1.097 & 1.310 & \textbf{1.360} & 1.464 & 0.588 & 1.072 & 1.648 & 1.208 & 1.512 & 0.510 & 1.102 & 1.531 & 1.208 & 1.498 \\
 & AWQ & 0.442 & 1.108 & 1.762 & 1.208 & 1.616 & 0.367 & 0.966 & 1.316 & \textbf{1.360} & 1.293 & 0.529 & 0.964 & 1.659 & 1.208 & 1.364 & 0.473 & 1.023 & 1.551 & 1.208 & 1.400 \\
 & RTN & 0.413 & 1.036 & 0.955 & 1.009 & 1.017 & 0.397 & 1.045 & 0.683 & 1.164 & 0.932 & 0.573 & 1.044 & 0.849 & 1.009 & 0.966 & 0.476 & 1.028 & 0.910 & 1.009 & 0.985 \\
 & FP8 & 0.392 & 0.982 & 0.898 & 1.009 & 0.935 & 0.381 & 1.001 & 0.644 & 1.164 & 0.867 & 0.555 & 1.012 & 0.796 & 1.009 & 0.907 & 0.456 & 0.984 & 0.860 & 1.009 & 0.917 \\
 & SmoothQuant & 0.384 & 0.961 & 0.953 & 1.009 & 0.943 & 0.373 & 0.982 & 0.683 & 1.164 & 0.875 & 0.537 & 0.980 & 0.848 & 1.009 & 0.906 & 0.444 & 0.959 & 0.908 & 1.009 & 0.918 \\
\midrule
\multirow{5}{*}{Pruning} & Wanda & 0.479 & 1.202 & 0.765 & 1.000 & 1.052 & 0.343 & 0.903 & 0.950 & 1.000 & 0.880 & 0.468 & 0.854 & 0.824 & 1.000 & 0.775 & 0.425 & 0.919 & 0.778 & 1.000 & 0.811 \\
 & SparseGPT & 0.378 & 0.947 & 0.769 & 1.000 & 0.830 & 0.365 & 0.959 & 0.954 & 1.000 & 0.937 & 0.507 & 0.924 & 0.829 & 1.000 & 0.842 & 0.453 & 0.980 & 0.783 & 1.000 & 0.867 \\
 & Depth pruning & 0.531 & 1.331 & 2.109 & 1.169 & 2.090 & 0.438 & 1.151 & 1.578 & 1.180 & 1.571 & 0.645 & 1.177 & 1.992 & 1.169 & 1.795 & 0.475 & 1.027 & 1.852 & 1.169 & 1.511 \\
 & Width pruning & 0.513 & 1.286 & 0.567 & 1.135 & 1.032 & 0.578 & 1.520 & 0.413 & 1.148 & 1.046 & 0.560 & 1.020 & 0.488 & 1.135 & 0.759 & 0.316 & 0.683 & 0.577 & 1.135 & 0.552 \\
 & Probe Pruning & 0.446 & 1.118 & 1.435 & 0.961 & 1.313 & 0.462 & 1.216 & 1.062 & 0.982 & 1.241 & 0.494 & 0.901 & 1.317 & 0.961 & 1.014 & 0.357 & 0.771 & 1.302 & 0.961 & 0.863 \\
\midrule
Token reduction & Token pruning & 0.508 & 1.274 & \textbf{2.636} & 1.254 & \textbf{2.315} & 0.518 & 1.361 & \textbf{1.947} & 1.071 & \textbf{1.966} & 0.569 & 1.037 & \textbf{2.468} & 1.254 & \textbf{1.824} & 0.458 & 0.990 & \textbf{2.520} & 1.254 & \textbf{1.759} \\
\midrule
\multirow{2}{*}{Vocabulary} & Vocab trim & 0.398 & 0.998 & 1.766 & 1.075 & 1.375 & 0.383 & 1.007 & 1.323 & 1.075 & 1.201 & 0.545 & 0.993 & 1.663 & 1.075 & 1.328 & 0.458 & 0.990 & 1.554 & 1.067 & 1.274 \\
 & VocabTailor & 0.399 & 1.000 & 1.006 & 1.062 & 1.034 & 0.380 & 1.000 & 0.994 & 1.097 & 1.044 & 0.548 & 1.000 & 1.007 & 1.063 & 1.034 & 0.463 & 1.000 & 1.005 & 1.058 & 1.031 \\
\midrule
\multirow{4}{*}{KV cache} & KV static & 0.399 & 1.000 & 1.050 & 1.000 & 1.025 & 0.380 & 1.000 & 0.942 & 1.000 & 0.970 & 0.548 & 1.000 & 0.890 & 1.000 & 0.943 & 0.463 & 1.000 & 0.925 & 1.000 & 0.962 \\
 & KV quantized & 0.399 & 1.000 & 0.971 & 1.229 & 1.092 & 0.380 & 1.000 & 0.938 & 1.069 & 1.002 & 0.548 & 1.000 & 0.967 & 1.229 & 1.090 & 0.463 & 1.000 & 0.972 & 1.229 & 1.093 \\
 & KV offloaded & 0.399 & 1.000 & 0.966 & \textbf{1.335} & 1.135 & 0.380 & 1.000 & 0.943 & 1.096 & 1.017 & 0.548 & 1.000 & 0.955 & \textbf{1.335} & 1.129 & 0.463 & 1.000 & 0.968 & \textbf{1.335} & 1.137 \\
 & KV TurboQuant & 0.396 & 0.992 & 0.537 & 0.693 & 0.605 & 0.371 & 0.976 & 0.599 & 0.872 & 0.706 & 0.558 & 1.017 & 0.541 & 0.693 & 0.622 & 0.479 & 1.035 & 0.553 & 0.693 & 0.641 \\
\bottomrule
\end{tabular}}

\caption{
Inference efficiency per benchmark on SauerkrautLM-8B zero-shot (not fine-tuned), evaluated under every inference method on all four benchmarks.
Standard inference is the unmodified checkpoint and defines
$Q=S=M=\text{InferAVUE}=1$ on each benchmark; every other method is measured
against it. $Q$ denotes F1 retention, $T$ speed-up, and $M$ memory saving.
Values above 1 for $T$ and $M$ indicate lower latency and lower device memory,
respectively. 
Best $T$, $M$ and InferAVUE per benchmark in bold.
}
\label{tab:inference-efficiency-sauerkrautlm8b-zeroshot}
\end{table*}

\end{document}